\documentclass[10pt,twocolumn,letterpaper]{article}

\usepackage[pagenumbers]{wacv}%

\usepackage{multirow}%
\usepackage{float}%
\usepackage{microtype}%
\usepackage{algorithm}%
\usepackage{algpseudocode}%
\algtext*{EndFor}
\algtext*{EndIf}
\algtext*{EndWhile}

\usepackage{titletoc}%

\definecolor{wacvblue}{rgb}{0.21,0.49,0.74}
\usepackage[pagebackref,breaklinks,colorlinks,allcolors=wacvblue]{hyperref}

\def\wacvPaperID{*****}%
\def\confName{WACV}
\def\confYear{2027}

\title{COCO-HITL: Benchmarking Multi-Label Annotation Workflows and Iterative Learning under Instance-Dependent Noise}

\author{%
Micha\l{} Choi\'nski\textsuperscript{1,2} \quad
Marc Oliu\textsuperscript{1} \quad
Arnau Barrera\textsuperscript{1} \quad
Albert Clap\'es\textsuperscript{1} \quad
Sergio Escalera\textsuperscript{1}\\[2pt]
\textsuperscript{1}University of Barcelona, Barcelona, Spain \quad
\textsuperscript{2}Restb.ai, Barcelona, Spain\\
{\tt\small michal@restb.ai, \{marc.oliu, arnau.barrera, aclapes, sescalera\}@ub.edu}
}

\begin{document}
\maketitle

\begin{abstract}
Human-in-the-loop (HITL) annotation workflows underpin large-scale dataset construction, evolving datasets through repeated cycles of progressive labeling and correction. Yet existing noisy-label benchmarks are largely static, single-round snapshots, leaving this dynamic process—how a model and its training set co-evolve as labels are progressively added and corrected—largely unbenchmarked. This limits research on real-world HITL systems where models evolve alongside continuously improving datasets. We present COCO-HITL, a framework for simulating multi-label annotation workflows with error correction, in which every image carries aligned clean, noisy, and corrected labels at each round. To model more realistic noise, we introduce four empirically motivated error mechanisms—semantic similarity-based confusion, contextual hallucination, multi-factor instance-dependent omission, and predictive-confidence factors—that correlate injected errors with intrinsic visual, spatial, and semantic object properties. We release several benchmark datasets spanning noise severity levels (low, moderate, high), iteration schedules, and multiple rounds of labeling and correction. Baseline experiments in multi-label image classification show how this structured, instance-dependent noise interacts with iterative training and diverges from unstructured random noise, and ablations over the correction policy and error-generating mechanisms characterize how each shapes label quality and error persistence over iterations. COCO-HITL thus supports two complementary uses: benchmarking HITL process design—detection, flagging, and correction policies—via its configurable framework, and benchmarking iterative learning, such as warm-starting and noise-robust retraining, on its released datasets.

\end{abstract}
\section{Introduction}
\label{sec:intro}

Machine learning benchmarks traditionally assume static datasets with clean or randomly corrupted labels, whereas real-world Human-in-the-Loop (HITL) production systems evolve through cycles of annotation, model retraining, error correction, and new data acquisition, with instance- and feature-dependent error patterns~\cite{monarch2021human}. This disconnect limits our ability to rigorously assess methods designed for such settings, and is compounded by two barriers to public research: production HITL datasets are proprietary---built through costly multi-round annotation and quality control, and withheld for competitive, privacy, and intellectual-property reasons---and, even if released, would capture only a single realized trajectory through the space of process designs, precluding systematic study of how alternative process-design choices (e.g.\ the data-collection and sampling strategy, the correction policy, or the retraining schedule) affect label-quality evolution and downstream performance.

Different HITL architectures---varying in annotation budget, correction strategy, active-learning criteria~\cite{settles2009active,wu2020multilabel,liao2021goodpracticesefficientlyannotating}, and retraining schedule---yield substantially different quality trajectories and training dynamics. Rigorous evaluation therefore requires benchmarks capturing both realistic error patterns and iterative workflow dynamics; without them, claims about training methods for production HITL systems remain empirically ungrounded.

The annotation errors themselves are equally intricate, arising from multiple interacting factors: instance characteristics (e.g. location, size, occlusion, or composition) affecting annotation difficulty~\cite{lin2014microsoft,wei2022learningnoisylabelsrevisited,peng2024humanannotatedlabelnoiseimpact}, semantic similarity causing class confusion~\cite{russakovsky2015imagenetlargescalevisual}, contextual biases and annotator experience~\cite{bar2004visual}, ambiguous guidelines, process design choices (e.g. peer review, voting mechanisms, or quality control), and/or interface design~\cite{kovashka2016crowdsourcing,sheng2008getanother}. Current benchmarks typically inject noise through either uniform random label corruption~\cite{rolnick2018deeplearningrobustmassive} or class-dependent noise models that assume constant error rates within each class~\cite{natarajan2013learning,patrini2017making}, both ignoring empirical findings that human errors exhibit strong instance-dependent and feature-dependent patterns where annotation difficulty varies systematically with object characteristics~\cite{wei2022learningnoisylabelsrevisited,wan2024survey}.

We address these issues by introducing COCO-HITL, a HITL framework and a suite of pre-generated benchmark datasets produced by it and tailored to evaluating iterative HITL scenarios. COCO-HITL is based on the MS COCO dataset~\cite{lin2014microsoft}, one of the most widely adopted benchmarks for object detection. We adopt multi-label image classification because natural images typically contain objects from several classes at once, so a multi-label formulation reflects the real annotation target far more faithfully than the single-label constraint of multi-class classification. By simulating dynamic annotation pipelines over public source data, COCO-HITL lets researchers isolate individual process parameters and compare configurations without the cost of repeated real-world annotation campaigns.

Our contributions are:
\begin{itemize}
    \item \textbf{A mathematical framework} modeling human annotation errors through four empirically-grounded mechanisms: semantic similarity-based confusion, contextual hallucination, multi-factor instance-dependent omission, and predictive confidence factors derived from model uncertainty.
    \item \textbf{The COCO-HITL benchmark}, a family of released dataset variants---concrete instantiations of our framework---spanning multiple progressive iterations, noise severity levels (low, moderate, and high), and iteration schedules. Clean labels, noisy labels, reference-corrected labels, and comprehensive error metadata are provided for every image and iteration.
    \item \textbf{Baseline experiments} demonstrating controlled evaluation of noise-robust training under realistic, iterative annotation conditions.
    \item \textbf{Evidence that structured noise matters}: we show that the framework's instance-dependent noise affects iterative training and correction fundamentally differently from random label noise of matched intensity, validating realistic error modeling as a distinct evaluation regime (Section~\ref{sec:struct_rand}).
\end{itemize}
\section{Related Work}
\label{sec:related}

\paragraph{Learning with Realistic Label Noise.}
Deep neural networks exhibit remarkable robustness to uniform random label noise~\cite{rolnick2018deeplearningrobustmassive}. To better reflect reality, class-conditional noise models~\cite{patrini2017making, hendrycks2018using}---where mislabeling probabilities are fixed between specific classes---and static real-world datasets~\cite{xiao2015clothing1M, li2017webvision, jiang2020beyond, sun2021webly} capture web-crawled inaccuracies, yet methods optimized for these settings need not transfer to human annotation workflows, whose errors are complex and instance-dependent~\cite{wan2024survey}. Empirical studies confirm this: Wei et al.~\cite{wei2022learningnoisylabelsrevisited} show with CIFAR-10N/100N that real human errors are statistically instance-dependent rather than merely class-dependent, causing networks to memorize them more readily than synthetic noise; Peng et al.~\cite{peng2024humanannotatedlabelnoiseimpact} find that human mistakes correlate strongly with model errors on difficult samples, making a model's confidence an informative signal of annotation difficulty; and Liu et al.~\cite{liu2025humanai} show that these human error patterns, while systematic, are not fully captured by model confidence, retaining their own consistent perceptual structure. This structure is also visible at the annotator level, where Pandey et al.~\cite{Pandey_2022} model memory decay and attention-related ``slips'' and classical reliability models estimate worker-specific error rates via confusion matrices~\cite{dawid1979maximum}, with Liao et al.~\cite{liao2021goodpracticesefficientlyannotating} showing that such structured worker models yield more realistic simulations than uniform noise. Together, these findings indicate that human errors cannot be fully modeled by stochastic noise, class-conditional transitions, or model difficulty alone. This motivates the evaluation framework we propose, which combines multiple empirically-grounded error mechanisms and supports controlled ablations of their individual contributions.

\paragraph{Human-in-the-Loop and Active Learning.}
Beyond the \emph{form} of the noise, production systems add a \emph{process} dimension: models evolve through progressive annotation rounds, model-guided auditing, and systematic error correction~\cite{monarch2021human}. Active learning strategically selects which samples to annotate next~\cite{settles2009active}; in multi-label settings this is harder because an example's informativeness depends on correlations among co-occurring labels rather than on a single label, so acquisition must reason over label dependencies~\cite{wu2020multilabel}. These works, however, analyze individual components in isolation; none provides a reusable benchmark for evaluating learning methods across multi-round dataset evolution with controlled correction dynamics, leaving claims about training methods for HITL systems empirically unsubstantiated. COCO-HITL fills this gap, providing infrastructure o assess methods across iterations of data accumulation and correction.

\begin{figure*}[t]
\centering
\includegraphics[width=0.95\linewidth]{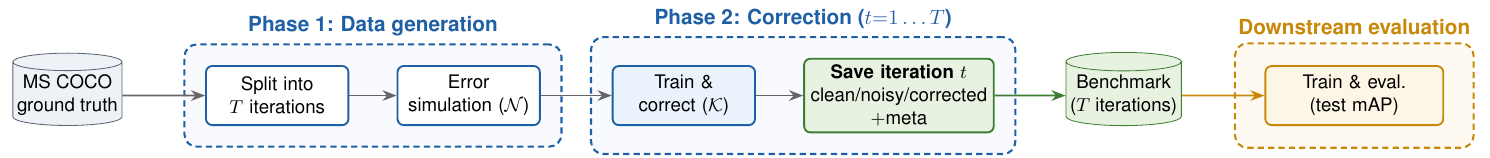}
\caption{The COCO-HITL pipeline: offline data generation (Phase~1) and an iterative correction loop (Phase~2) produce a benchmark used for downstream evaluation.}
\label{fig:pipeline}
\end{figure*}

\paragraph{Benchmarks for Robustness and Multi-Label Challenges.}
Existing noisy-label resources have significantly advanced robustness evaluation by introducing real-world human errors, yet they largely remain static, single-round datasets for single-label classification~\cite{wei2022learningnoisylabelsrevisited}. Multi-label image classification introduces unique challenges, as annotation difficulty is governed by complex label correlations, varying object scales, and severe occlusions \cite{lin2014microsoft}—factors that are often absent in datasets like CIFAR-N. Most closely related in spirit, Kimhi et al.~\cite{kimhi2025noisy} introduce COCO-N, Cityscapes-N, and VIPER-N for instance segmentation, whose parametric engine perturbs mask geometry and corrupts labels by deleting or class-flipping each instance with fixed, per-instance probabilities (class flips restricted to the same supercategory), scaled only by three discrete severity tiers. Their categorical noise is thus \emph{instance-agnostic}: miss and confusion probabilities are fixed regardless of an object's visual and spatial properties, and confusions follow a coarse supercategory grouping rather than graded semantic similarity. COCO-HITL instead makes these categorical error probabilities \emph{feature-dependent}, driving the chance of missing or confusing a label by three factor families---instance-level visual/spatial properties, inter-class semantic similarity, and a model-estimated difficulty signal---and additionally introduces co-occurrence--driven hallucinations, all evolving through iterative accumulation and correction rather than a single static pass. In short, COCO-HITL is distinguished by iterative workflows with progressive accumulation and correction, explicit per-factor error metadata, and a multi-label formulation with label-correlation and omission dynamics.

\section{The COCO-HITL Framework}
\label{sec:framework}

COCO-HITL simulates how a multi-label dataset is progressively annotated and corrected over repeated rounds. It couples three components, which also structure this section: a formal environment that separates each image's ground truth from the labels it is assigned; a noise model that injects plausible, instance-dependent errors through several interacting mechanisms; and an iterative correction loop that repeatedly flags and revises labels as the corpus grows. The framework operates on any detection-style source whose per-object annotations project to image-level multi-label targets, and records, for every image and iteration, the aligned clean, noisy, and corrected labels with a full decomposition of the underlying error factors. Its sampler, noise model, and correction policy are components with configurable parameters; the specific instantiation we release is given in Section~\ref{sec:datasets}. Because every source image has known ground truth, the whole sampling-and-noise schedule can be precomputed, giving exact control over what is sampled and injected. Figure~\ref{fig:pipeline} illustrates this pipeline: an offline data-generation phase (Phase~1) that fixes the $T$-iteration schedule and injects the noise, followed by the iterative correction loop (Phase~2, $t{=}1\ldots T$).

\subsection{Problem Setup and Notation}
\label{sec:setup}

Let $\mathcal{I}$ be the set of available images and $\mathcal{C}=\{1,\dots,K\}$ the label space. Each image is a pair $(x,\mathcal{O}(x))$ of pixels $x$ and its annotated object instances $\mathcal{O}(x)$; for an instance $o\in\mathcal{O}(x)$, $c(o)$ and $a_{\text{norm}}(o)$ denote, respectively, its class and box area normalized by the image area. Projecting these instances to the image level gives the \emph{clean} multi-label target $y^{\ast}(x)\in\{0,1\}^{K}$, with $y^{\ast}_k(x){=}1$ exactly when some instance of class $k$ is present, and $\mathcal{L}(x)=\{k:y^{\ast}_k(x){=}1\}$ the present-class set. In practice the assigned labels form a \emph{noisy} multi-label vector $\tilde{y}(x)\in\{0,1\}^{K}$ rather than the clean target; it is precisely the instance-level geometry (object sizes, positions, and mutual overlaps) that renders the induced label noise instance-dependent. A test set $\mathcal{I}_{\text{test}}\subset\mathcal{I}$ is fixed once; the remainder forms the annotation pool $\mathcal{I}_{\text{pool}}$.

The workflow runs for $T$ iterations. At iteration $t$ a sampler draws a disjoint batch $\mathcal{S}_t\subseteq\mathcal{I}_{\text{pool}}$ of size $n_t$ from an acquisition distribution $\pi_t$ (e.g.\ uniform, or biased toward rare or hard classes) over the still-unlabeled pool, giving the revealed corpus $\mathcal{D}_t=\bigcup_{\tau\le t}\mathcal{S}_\tau$. A \emph{noise model} $\mathcal{N}$ maps an image's object annotations to a noisy label vector, $\tilde{y}(x)=\mathcal{N}\big(\mathcal{O}(x);\theta\big)$, for each newly revealed $x\in \mathcal{S}_t$, where $\theta$ collects all noise parameters---the base rates, factor weights, and thresholds (e.g.\ $\tau_n,\tau_p,\kappa$) specified in Sec.~\ref{sec:error_mechanisms}. A \emph{correction operator} $\mathcal{K}$ then revisits the entire revealed corpus, \emph{flags} the label positions it judges most likely wrong, and resolves each toward its true value under a \emph{review-fidelity} $r(x,c)\in[0,1]$---the probability that a flagged label is set correctly---producing the corrected labeling $\hat{y}^{(t)}=\mathcal{K}\big(\mathcal{D}_t,\tilde{y};\phi\big)$; we write $\hat{y}^{(t)}(x)$ for its restriction to image $x$. The flagging rule, its budget, and the fidelity $r$ constitute the correction policy $\phi$. For every image and iteration the benchmark stores the triple $\big(y^{\ast},\tilde{y},\hat{y}^{(t)}\big)$ with per-error metadata; we call any dataset instantiated from a configuration $(\pi,\theta,\phi)$ a \emph{COCO-HITL benchmark dataset}.

\subsection{Error Modeling}
\label{sec:error_mechanisms}

The noise model $\mathcal{N}$ produces three error types---\textbf{miss} (false negatives), \textbf{hallucination} (false positives), and \textbf{semantic confusion} (a present label replaced by a similar one)---shaped by instance-level visual, spatial, and semantic factors together with a shared \emph{predictive-confidence} signal. Because that signal feeds two of the three mechanisms (misses and hallucinations), we introduce it first and then detail the mechanisms in turn---beginning with omission, the predominant error in multi-label annotation, where every present class must be actively found and missing labels are pervasive~\cite{durand2019learning,cole2021multi}---before combining them into a single per-image procedure. The per-class miss and hallucination probabilities each define an independent Bernoulli trial---misses over present classes $c\in \mathcal{L}(x)$ and hallucinations over currently-absent classes; semantic confusion, by contrast, is a single coupled label swap applied at most once per image (detailed below). Full per-factor formulas are in supplementary (Sec.~\ref{app:math}).

\noindent\textbf{Predictive confidence factors.} This shared signal comes from a per-iteration \emph{predictive confidence model} (or \emph{difficulty model}) $M_t$---a multi-label classifier fit to \emph{ground-truth} labels under a leave-one-iteration-out scheme ($M_t$ is trained on all other iterations, $\bigcup_{\tau\neq t}\mathcal{S}_\tau$), so its predictions are out-of-fold rather than memorized. Its per-class sigmoid output $\sigma_{M_t}(c)\in[0,1]$, the \emph{confidence score}, is a difficulty proxy: high confidence for an absent class, or low confidence for a present one, marks an ambiguous case. These models shape \emph{only} the injected noise during offline generation---they are never part of the HITL training/correction loop, never seen by any benchmarked model, and discarded once labels are fixed. The score enters the two applicable mechanisms symmetrically: low confidence ($\sigma_{M_t}(c) < \tau_n$) raises the \emph{miss} probability (Eq.~\ref{eq:miss}); high confidence ($\sigma_{M_t}(c) > \tau_p$) raises the \emph{hallucination} probability (Eq.~\ref{eq:hallucination}), reflecting that human errors are instance-dependent and correlate with model predictions~\cite{peng2024humanannotatedlabelnoiseimpact,wei2022learningnoisylabelsrevisited}.

\noindent\textbf{Instance-dependent omission (miss).} False negatives correlate with visual difficulty. For each object instance $o$ we form an \emph{additive} per-instance miss probability from six normalized difficulty terms $f_1,\dots,f_6\in[0,1]$---each growing with a source of difficulty (smaller or more peripheral objects, heavier occlusion, busier scenes, rarer classes, frame truncation)---weighted by absolute increments $w_i$ and offset by the base rate $\gamma_m$, with the sum capped at $p_{\max}$:
\begin{equation}
P_{\text{miss}}(o \mid x) = \min\!\Big(\gamma_m + \textstyle\sum_{i=1}^{6} w_i\, f_i(o, x),\ p_{\max}\Big).
\label{eq:miss_obj}
\end{equation}
A class is missed only if \emph{all} its instances are missed, so per-instance probabilities aggregate multiplicatively: each instance is an independent chance for the annotator to notice the class, so more instances of a class sharply lower its miss probability. The class-level low-confidence term is then added and the result capped:
\begin{equation}
\label{eq:miss}
\begin{aligned}
P_{\text{miss}}(c \mid x) = \min\!\Big(& \textstyle\prod_{o:\,c(o)=c}\! P_{\text{miss}}(o \mid x) \\
& {} + w_n\big[\tfrac{\tau_n-\sigma_{M_t}(c)}{\tau_n}\big]_+,\ p_{\max}\Big)
\end{aligned}
\end{equation}
the multiplicative \emph{visual/spatial} aggregation (first line) plus an additive \emph{low-confidence} term, again capped at the same $p_{\max}$, where $w_n,\tau_n$ are the weight and threshold of the confidence term on the difficulty-model score $\sigma_{M_t}(c)$; and $[\cdot]_+{=}\max(0,\cdot)$.

\noindent\textbf{Contextual hallucination bias.} Annotators add spurious labels for absent classes, biased toward objects that frequently co-occur with the present scene~\cite{bar2004visual} or that the difficulty model predicts with high confidence. For a currently-absent class $c$ (i.e.\ one not present after step~(i) below) the hallucination probability is the sum of a base rate, a contextual co-occurrence term, and a predictive-confidence term:
\begin{equation}
\label{eq:hallucination}
\begin{aligned}
P_{\text{hall}}(c \mid x) = {} & \gamma_h + \beta w_h\! \max_{c' \in \mathcal{L}(x)}\! \big[\text{CoOccur}(c', c) - \tau_c\big]_+ \\
& {} + w_p\big[\tfrac{\sigma_{M_t}(c) - \tau_p}{1 - \tau_p}\big]_+
\end{aligned}
\end{equation}
where $\gamma_h$ is the base rate; $w_h$ and $\tau_c$ are the weight and threshold of the co-occurrence term, with $\text{CoOccur}(i,j) = P(j \mid i \text{ present})$ the empirical co-occurrence rate estimated from COCO; and $w_p$ and $\tau_p$ are the weight and threshold applied to the predictive-confidence signal $\sigma_{M_t}$.

\noindent\textbf{Semantic confusion bias.} Human annotators systematically confuse semantically similar classes~\cite{russakovsky2015imagenetlargescalevisual}: a present label is replaced by a similar absent one with probability
\begin{equation}
P_{\text{conf}}(c \rightarrow c' \mid x) = \kappa \cdot \max\!\big(0,\ \mathrm{sim}(c, c') - \tau_s\big)
\label{eq:confusion}
\end{equation}
where $\mathrm{sim}(c,c')$ is the semantic similarity between the two class names (Word2Vec embeddings~\cite{mikolov2013efficient}), $\tau_s$ a similarity threshold below which classes are never confused, and $\kappa$ a confusion-strength coefficient.

\noindent\textbf{Error composition.} For a given image the mechanisms are applied in a fixed order with a single exclusivity rule. \textit{(i)}~Misses are drawn first, independently per present class. \textit{(ii)}~At most one \emph{semantic confusion} may then fire, acting on a class still present after step~(i): that class is swapped for a semantically similar absent one, and its removed true label is additionally recorded as a miss. \textit{(iii)}~The additive false-positive mechanisms---contextual and predictive-confidence hallucination---run \emph{only if no confusion fired in the image}, each independently adding classes drawn from those absent \emph{after} step~(i). Confusion and hallucination are made mutually exclusive because confusion is itself a coupled remove-and-add ``slip'' standing in for a single mislabeling event; letting independent hallucinations pile onto the same image would confound two distinct false-positive sources and blur per-image error attribution. 

\subsection{Correction}
\label{sec:correction}

After each new batch is annotated, a \emph{correction operator} $\mathcal{K}$ revisits the \emph{entire} revealed corpus $\mathcal{D}_t$ to repair injected errors. It scores every image--class position by how anomalous its assigned label looks against evidence aggregated across the corpus, flags the most anomalous positions under a bounded review budget, and hands each flagged position to a simulated reviewer who resets it toward the ground truth with review-fidelity $r$. Because $\mathcal{K}$ is re-applied over the growing, progressively cleaner corpus at every iteration, labels injected in early high-noise rounds are repeatedly re-examined as evidence accumulates---the defining dynamic of the iterative HITL process.

\subsection{Generated Data and Evaluation}

\noindent\textbf{Error metadata.} Beyond the clean/noisy/corrected label triple, every injected error is tagged with its type (confusion/hallucination/miss), its contributing factors, computed probabilities, and affected classes.

\noindent\textbf{Error metrics.} Multi-label targets are typically sparse---only 2.93 of the 80 classes are active per image in MS COCO---so rates computed over the full label space look misleadingly small. We therefore report two rates relative to ground-truth positives: the \textit{Hallucination Rate} (HR) $= \text{FP}/(\text{TP}+\text{FN})$ for spurious additions and the \textit{Miss Rate} (MR) $= \text{FN}/(\text{TP}+\text{FN})$ for omissions, which align with the cognitive framing of our error mechanisms; their sum is the \textit{Total Rate} (TR) $= (\text{FP}+\text{FN})/(\text{TP}+\text{FN})$.
\section{COCO-HITL Benchmark Datasets}
\label{sec:datasets}

We apply our framework to MS COCO 2017~\cite{lin2014microsoft} to generate benchmark datasets with controlled variation in error severity---low, moderate, and high---over an iterative labeling-and-correction schedule, where the moderate and high settings inject roughly $1.4\times$ and $2\times$ the error rate of the low setting.

\subsection{Benchmark Construction Details}
\label{subsec:benchmark_details}

\noindent\textbf{Train/test split.} We merge COCO 2017~\cite{lin2014microsoft} training and validation sets (123,287 images) and hold out a stratified test set $\mathcal{I}_{\text{test}}$ (24,658 images, 20\%) balanced by labels per image; the remaining images form the pool $\mathcal{I}_{\text{pool}}$, and each revealed batch is split ${\approx}80/20$ into train/validation.

\noindent\textbf{Difficulty models.} Per-iteration ViT-Base backbones pre-trained on DINOv3~\cite{simeoni2025dinov3}, fine-tuned under the leave-one-iteration-out scheme with standard augmentation; optimization details are in Appendix~\ref{app:parameters}.

\noindent\textbf{Sampling and schedule.} We instantiate $\pi_t$ as stratified random sampling for the first iteration and, thereafter, inverse class-frequency sampling, $x \sim \pi_t$ with $\pi_t(x) \propto 1/f_{\text{class}}(x)$ for $x \in \mathcal{I}$, over-sampling rare categories to counteract COCO's long-tailed distribution---mirroring the targeted collection production pipelines perform once common classes saturate. Iteration sizes are drawn as $n_t\sim\mathcal{N}\big(\mu,(\varsigma\mu)^2\big)$ with target data fraction $\mu$ and relative standard deviation $\varsigma$; a non-zero $\varsigma$ reflects that deployments rarely release a fixed quota each round, while $\varsigma{=}0$ gives equal-size rounds with aligned cross-iteration measurement points.

\noindent\textbf{Correction.} Our reference operator $\mathcal{K}$ adapts confident learning~\cite{northcutt2021confident} to multi-label data. Standard margin-based ranking~\cite{pleiss2020identifying} assumes a softmax over competing classes, but under sigmoid outputs classes do not compete and that margin is blind to missing labels; we therefore treat each class $k$ as an independent binary problem with a \emph{per-class self-confidence threshold} $t_k{=}\tfrac{1}{|\mathcal{P}_k|}\sum_{i\in\mathcal{P}_k} p_{ik}$ over labeled positives $\mathcal{P}_k{=}\{i:y_{ik}{=}1\}$---the flagging model's mean predicted probability on images annotated with $k$. A label annotated positive but scored below $t_k$, or annotated negative but scored above the slightly relaxed threshold $t_k-\delta_{\mathrm{fn}}$ (a lower bar for the harder missing-label case), is anomalous and becomes a \emph{candidate} error:
\begin{equation}
\underbrace{y_{ik}=0 \,\wedge\, p_{ik}\ge t_k-\delta_{\mathrm{fn}}}_{\text{missing (FN)}},
\qquad
\underbrace{y_{ik}=1 \,\wedge\, p_{ik}< t_k}_{\text{spurious (FP)}},
\label{eq:cl_candidates}
\end{equation}
Candidates are ranked by margin magnitude $|p_{ik}-t_k|$, and a bounded budget flags only the most anomalous fraction $\rho$ of all image--class positions in the accumulated corpus, split $w_{\mathrm{fn}}/w_{\mathrm{fp}}$ toward false negatives. Flagged labels are corrected to ground truth with constant fidelity $r{\equiv}q$: we release $q{=}0.8$ (one missed fix in five, modeling reviewer fatigue at $\rho{\approx}10\%$ review volume) and ablate $q \in \{0.8,0.9,1.0\}$. The flagger is a short-schedule ResNetRS-50 whose brief training keeps it in the \emph{early-learning} regime~\cite{liu2020early,arpit2017closer}, so its in-sample probabilities behave like held-out confidences rather than memorized noise; per-variant $\rho$, the split, and $q$ are listed in Appendix~\ref{app:parameters}, and the full algorithm in Sec.~\ref{app:correction_method}.

\noindent\textbf{Parameter calibration.} We tune the noise parameters separately per severity to hit target rates consistent with empirical annotation studies; the full parameter values are in Appendix~\ref{app:parameters}.

\noindent\textbf{Dataset variants.} Our main benchmarks are three structured-noise variants over the 98,629 pool images on the jittered 10\% schedule ($\varsigma{=}0.2$, 11 iterations)---L10 (low), M10 (moderate), and H10 (high)---plus a clean baseline (O10) of the ground-truth labels as an upper bound. For the iteration-size ablation we additionally release equal-size ($\varsigma{=}0$) schedules of the same three severities at 5\% and 10\% increments. For every structured variant we also provide a \emph{matched-random} counterpart (L10-R, M10-R, H10-R) that injects the same per-iteration counts of false negatives and false positives drawn uniformly at random rather than from our instance-dependent mechanisms; at identical noise intensity these isolate the effect of noise \emph{structure}, most visibly during correction (Section~\ref{sec:experiments}). Every variant is built on the \emph{identical} set of images at each iteration and differs only in the injected noise, so all cross-variant comparisons use exactly the same data.

\subsection{Dataset Characteristics}

We report characteristics for the three severity variants L10/M10/H10; the matched-random and alternate-schedule variants are analyzed in the ablations. Each iteration reveals a fresh batch, growing the cumulative corpus from $10{,}2$K images at iteration~1 to the full $98{,}6$K by iteration~11; per-iteration, per-split counts are in Appendix~\ref{app:sampling}.

\begin{figure}[t]
    \centering
    \includegraphics[width=0.92\linewidth]{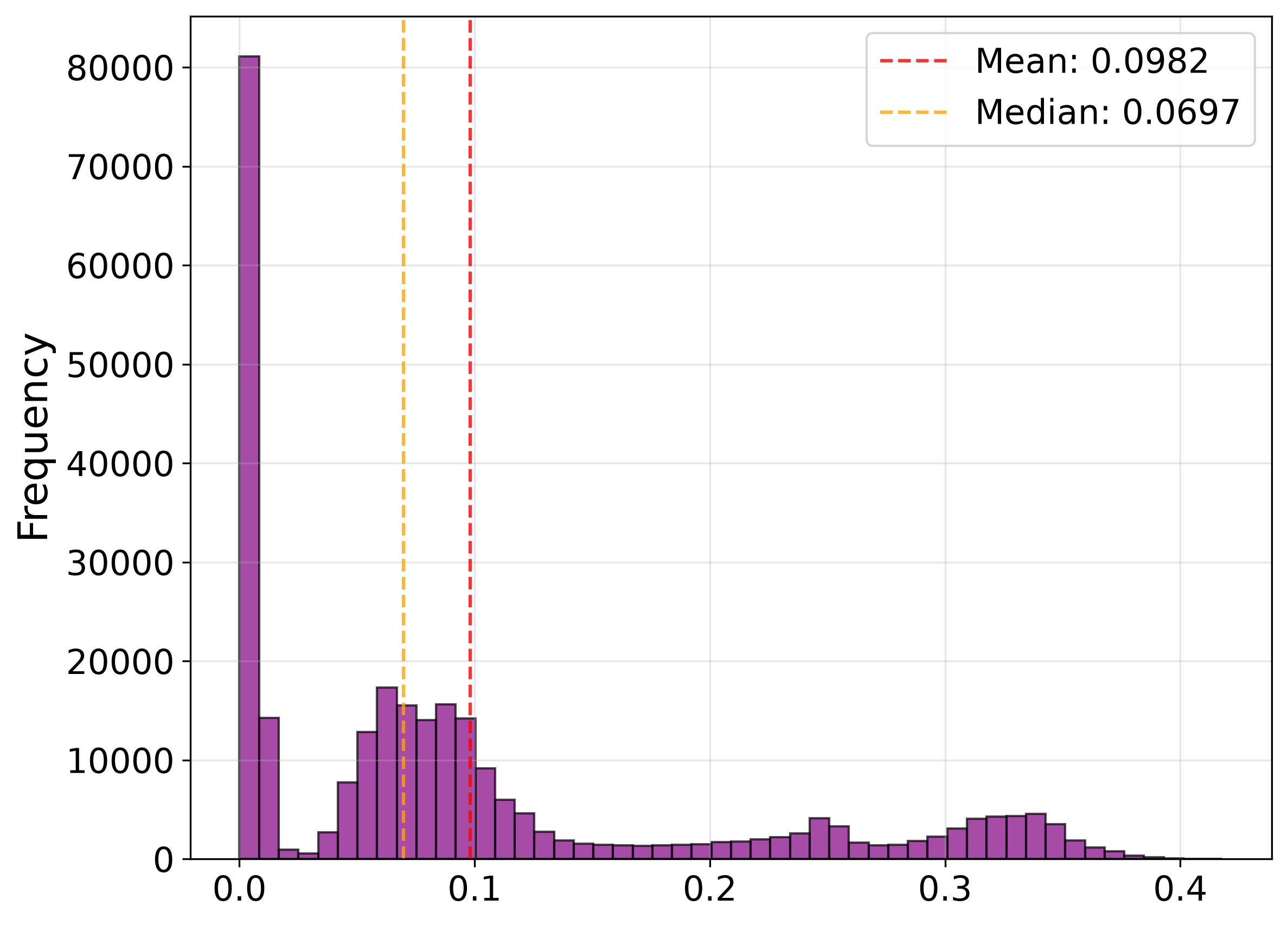}
    \caption{Per-label miss probabilities on L10 (pooled over iterations); the long right tail of hard-to-annotate labels makes the injected noise instance-dependent rather than uniform.}
    \label{fig:error_patterns_m10}
\end{figure}

Their full per-iteration composition---positives, residual hallucination (HR) and miss (MR) counts, and error rates before and after correction---is reported in Appendix~\ref{app:correction}. Per newly labeled batch the injected rates span 2.7--4.5\% HR / 8.3--9.9\% MR (low), 4.1--5.8\% / 11.6--13.4\% (moderate), and 5.8--8.6\% / 16.1--17.8\% (high). Across the $11$ iterations the recursive correction loop lowers the cumulative corpus error rate from $12.5\%/16.2\%/22.6\%$ (low/moderate/high) before any correction to $5.4\%/7.4\%/10.5\%$ after the final iteration, with the residual increasingly dominated by hard misses. The error distribution is strongly non-uniform: rare or visually hard classes are missed far more often than common ones, similar pairs are confused asymmetrically, and hallucinations concentrate on strongly co-occurring classes. Figure~\ref{fig:error_patterns_m10} shows the resulting distribution of per-label miss probabilities for L10, whose long right tail reflects this instance dependence; per-class miss rates and the leading confusion pairs are tabulated in Appendix~\ref{app:error_analysis}, with full per-factor and per-mechanism breakdowns for all variants alongside.

Because multi-label positives are sparse, these rates---relative to ground-truth positives (11--26\%)---look large yet are modest in absolute terms: 0.32--0.77 erroneous labels per image (at MS COCO's 2.93 labels/image), or 0.40--0.96\% per class-slot over 80 classes, below CIFAR-10N's per-slot rate (1.8--3.6\%)~\cite{wei2022learningnoisylabelsrevisited} and under real multi-label datasets (e.g.\ 15\% of CelebA images carry errors~\cite{thyagarajan2022identifying}). These conservative, professional-annotation levels are deliberate, not a claim about any pipeline; the parametric design equally supports other regimes---higher or lower noise and different factor distributions (e.g.\ uncontrolled crowdsourcing).

\section{Experiments}
\label{sec:experiments}

Using COCO-HITL, we measure how instance-dependent noise degrades downstream mAP, show that it behaves fundamentally differently from matched random noise, and ablate the annotation-process parameters a HITL benchmark is designed to vary.

\subsection{Experimental Setup}
Our experiments yield two readouts: downstream \emph{test mAP} from models trained on the corpus, and \emph{corpus error rates} before and after each correction round. Both use the L10/M10/H10 benchmarks of Sec.~\ref{sec:datasets}, averaged over 3 seeds.

\noindent\textbf{Downstream training.} We train two architectures with contrasting inductive biases---ResNetRS-50~\cite{bello2021revisitingresnetsimprovedtraining} (CNN, 35M) and ViT-Large~\cite{simeoni2025dinov3} (Transformer, 300M)---on all 11 iterations of each variant, reporting macro-mAP on the fixed test set. Alongside each variant we train the clean Original corpus (upper-bound baseline) and its matched-random counterpart (lower-bound baseline); optimizer, schedule, and augmentation are in Appendix~\ref{app:results}. This underlies Sec.~\ref{sec:key_findings} and the mAP curves of Sec.~\ref{sec:struct_rand}.

\noindent\textbf{Correction loop.} The ablations are instead scored through the confident-learning correction of Sec.~\ref{subsec:benchmark_details} (default $q{=}0.8$; full parameters in Appendix~\ref{app:correction}), reporting residual error rates rather than mAP.

\begin{table}[t]
\caption{Impact of label noise on downstream performance at the final iteration, under the standard correction loop, averaged over 3 seeds (mean$\pm$std). $\Delta$mAP is the noisy$-$clean gap in points; \% is that gap relative to the clean-trained mAP (negative $=$ degradation). Full per-iteration and never-corrected numbers are in Appendix~\ref{app:results}.}
\label{tab:noise_impact}
\centering
\small
\begin{tabular}{@{}llcc@{}}
    \toprule
    \textbf{Architecture} & \textbf{Variant} & $\Delta$mAP & \% \\
    \midrule
    ViT-Large   & L10 & $-0.73{\pm}0.20$ & $-0.83$ \\
                & M10 & $-1.01{\pm}0.18$ & $-1.15$ \\
                & H10 & $-1.47{\pm}0.24$ & $-1.68$ \\
    \midrule
    ResNetRS-50 & L10 & $-0.36{\pm}0.06$ & $-0.46$ \\
                & M10 & $-0.40{\pm}0.02$ & $-0.51$ \\
                & H10 & $-0.66{\pm}0.03$ & $-0.85$ \\
    \bottomrule
\end{tabular}
\end{table}

\subsection{Downstream performance under noise}
\label{sec:key_findings}

\begin{figure*}[t!]
  \centering
  \begin{subfigure}{0.48\linewidth}
      \centering
      \includegraphics[width=\linewidth,height=0.66\linewidth,keepaspectratio]{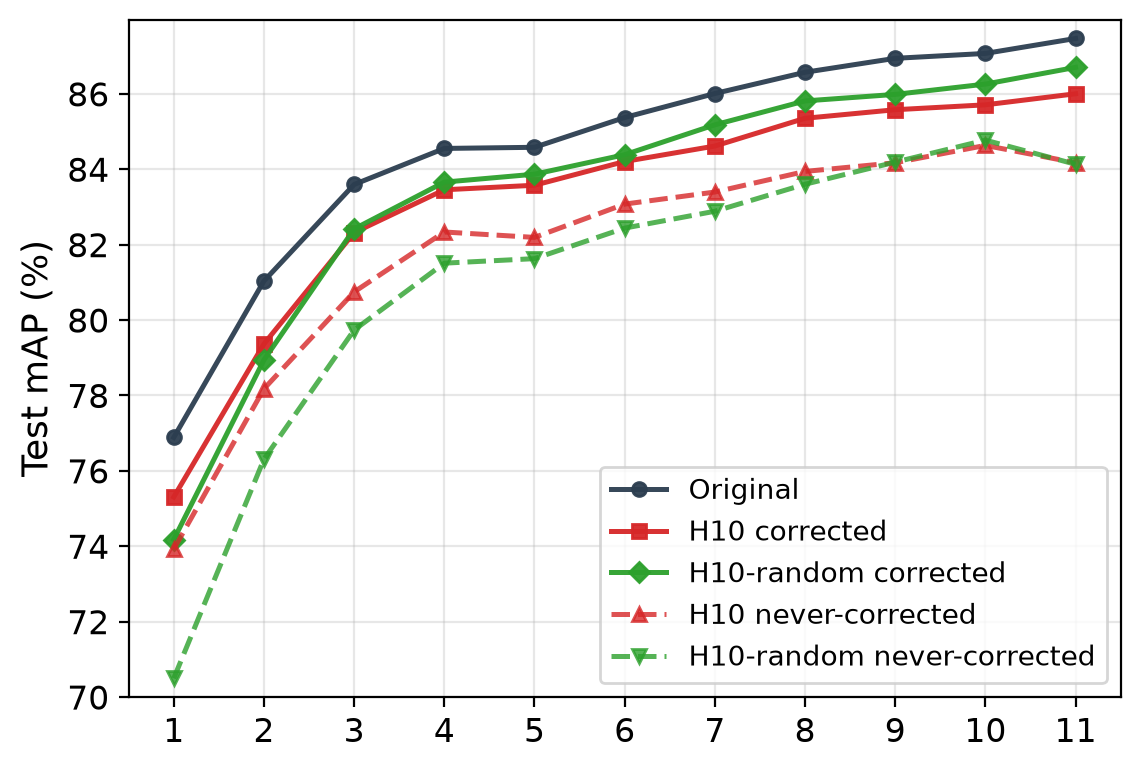}
  \end{subfigure}\hfill
  \begin{subfigure}{0.48\linewidth}
      \centering
      \includegraphics[width=\linewidth,height=0.66\linewidth,keepaspectratio]{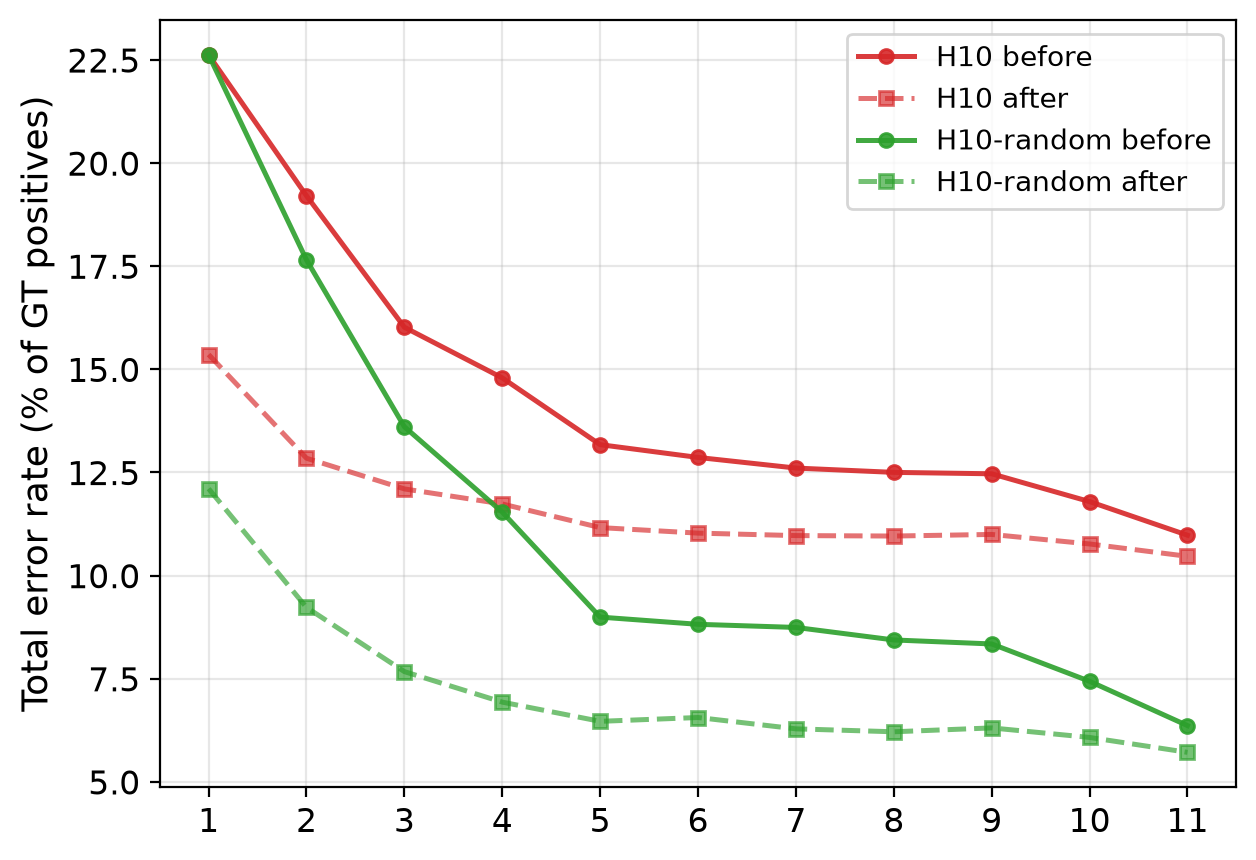}
  \end{subfigure}
  \caption{Structured vs.\ matched-random noise over iterations (H10, ViT-Large; red $=$ structured, green $=$ matched-random; solid $=$ corrected, dashed $=$ never-corrected). \textbf{(a)}~test mAP: structured noise leads early but ends lower once the corrector removes the easier-to-flag random errors. \textbf{(b)}~corpus error rate (\% of GT positives): random noise is denoised faster. The matched-random counterparts and this crossover are analyzed in Sec.~\ref{sec:struct_rand}.}
  \label{fig:struct_vs_rand}
\end{figure*}

Instance-dependent noise degrades downstream mAP, and the gap that \emph{survives} the standard correction loop---the noisy-vs.-clean mAP at the final iteration---grows with noise severity and model capacity, reaching up to $1.5$ mAP ($1.7\%$ relative) at the modeled noise levels (Table~\ref{tab:noise_impact}). At the final iteration the moderate variant costs ViT-Large $1.01{\pm}0.18$ and ResNetRS-50 $0.40{\pm}0.02$ mAP relative to clean training---roughly $1.4\times$ the low-noise gap. This gap is what \emph{survives} the review loop: each round the simulated correction removes a large fraction of the injected errors, driving the corpus error rate down monotonically across iterations (see Figure~\ref{fig:struct_vs_rand}(b)). Correction is thus effective yet imperfect---structured, instance-dependent errors that look plausible to the confidence-based reviewer persist and cost accuracy.

Across severities, ViT-Large attains higher absolute mAP but a larger \emph{relative} drop under noise. Under the H10 setting, $-1.68\%$ compared to \ $-0.85\%$ of ResNetRS-50, which is consistent with a higher-capacity model fitting more of the instance-dependent error before correction catches up. Detailed per-iteration results are in Appendix~\ref{app:results}.

\subsection{Ablations}
\label{sec:ablations}
COCO-HITL's parametric design supports controlled ablations of the annotation process itself, holding all other factors fixed. We ablate three axes of the annotate--correct loop---two a HITL operator controls, correction strength $q$ (how reliably review fixes a flagged label) and iteration size (how much data is labeled per round), plus the error-generating mechanism itself (how injected errors are placed). The noise \emph{structure} (structured vs.\ random) is taken up separately next.

\noindent\textbf{Correction strength.} Both ablations act on the deterministic ($\varsigma{=}0$) L/M/H datasets at per-iteration fractions $\mu\in\{5\%,10\%\}$, sweeping the review probability $q\in\{0.8,0.9,1.0\}$ with the injected errors held fixed so that only their \emph{correction} differs; all reported values are final-iteration (full-pool) residuals and hold across severities. Raising $q$ separates \emph{detection} from \emph{correction reliability}: since $q$ only fixes errors already flagged, moving from the default reviewer to the oracle cuts residual hallucinations (by ${\sim}24\%$ relative at $\mu{=}10\%$, ${\sim}17\%$ at $\mu{=}5\%$) but trims misses only marginally (by ${\sim}3$--$4\%$), so the total residual falls monotonically yet modestly (${\sim}0.2$--$0.5$\,pp, growing with severity) and stays miss-dominated (${>}93\%$) at every $q$. Detection, not review, is the binding limit: even under a perfect annotator, per-round flag recall decays from ${\sim}42\%$ to ${\sim}11\%$, removing only ${\sim}11\%$ of accumulated errors at convergence. The survivors are \emph{model-consistent} misses: the flagger scores these objects low too, so the missing label \emph{agrees} with the model rather than \emph{contradicting} it, is never flagged, and no $q$ recovers it---motivating detection signals beyond single-model confidence.

\noindent\textbf{Per-iteration batch size.} Iteration size shows a slightly larger effect than correction policy. At matched full-pool coverage, halving the batch ($\mu{:}\,10\%{\to}5\%$) lowers the converged residual TR by ${\sim}0.4$--$0.9$\,pp (e.g.\ H: $10.05$ vs.\ $10.93\%$ at $q{=}0.8$)---exceeding the ${\le}0.5$\,pp gained by making review perfect---because the smaller, more frequent batches re-examine the growing corpus twice as often. Both remain second-order next to base severity (Appendix~\ref{app:ablation_extra}).

\noindent\textbf{Error-generating mechanism.} Finally, we hold the injected error \emph{counts} fixed---the same number of misses and hallucinations per iteration, split, and class---and vary only \emph{how} those errors are placed: uniformly at random, using the instance-level factors alone, or using the predictive-confidence model. Detectability under recursive correction worsens in that order at every severity: factor-based placement is modestly harder to clean than uniform noise (first-iteration flag recall ${\sim}58\%{\to}{\sim}53\%$, converged residual ${\sim}20\%$ higher), whereas model-based placement roughly \emph{halves} first-iteration recall (${\sim}58\%{\to}{\sim}33\%$) and roughly \emph{doubles} the final residual (${\sim}2.1$--$2.2\times$ uniform). The gap is concentrated in the miss channel---false-negative recall collapses from ${\sim}46\%$ to ${\sim}17$--$22\%$---because model-weighted misses land on objects the flagger itself scores low, so the missing label agrees with the model rather than contradicting it, leaving a single-model reviewer nothing to flag. The instance-level factors and the predictive-confidence model thus contribute complementary hardness---the former shaping \emph{which} instances are error-prone, the latter making those errors evade confidence-based review---so COCO-HITL's default noise combines both, most valuable in concert (Appendix~\ref{app:ablation_extra}).

\subsection{Structured vs.\ Random Noise}
\label{sec:struct_rand}
A central claim of this work is that the feature-correlated errors produced by our framework behave qualitatively differently from label noise injected at random. This differs from the mechanism ablation (Sec.~\ref{sec:ablations}), which held error \emph{counts} fixed to probe how placement affects \emph{correctability}; here we instead run two complete pipelines end to end and trace their \emph{downstream} learning dynamics over iterations. To test this directly, we build \emph{matched-random} counterparts (L10-R, M10-R, H10-R) that inject the same per-iteration false-negative and false-positive counts as their structured siblings but select the affected image--class pairs uniformly at random---decoupling error \emph{location} from image content while holding error \emph{intensity} fixed. We run the full HITL loop (identical correction policy) on both, and additionally train a never-corrected baseline in which errors only accumulate.

\noindent\textbf{Random noise disrupts learning earlier, yet is removed faster.} In the first corrected iterations, models trained on random noise underperform those trained on structured noise of matched intensity. We attribute this to the inconsistency of random flips: uncorrelated with image content, they inject conflicting gradients that a model in the early-learning, low-data regime cannot reconcile, whereas structured errors are systematic and partially learnable, letting the model fit a coherent---if biased---mapping~\cite{arpit2017closer,liu2020early}. That same inconsistency, however, makes random errors easy for the confident-learning corrector to flag, because they conflict with the model's high-confidence predictions; the random-noise datasets are therefore denoised much faster (Figure~\ref{fig:struct_vs_rand}(b)), and after 2--3 correction rounds the ordering reverses, with the (now cleaner) random-noise models consistently ahead. Structured, instance-dependent errors instead look plausible to a confidence-based reviewer and persist---exactly the failure mode that random noise does not exhibit~\cite{northcutt2021confident}. This crossover is consistent across seeds: for H10/ViT-Large the structured model leads at iteration~1 but, once correction has denoised the random variant, trails it by $0.70{\pm}0.24$ mAP at the final iteration (same sign in all three seeds; Figure~\ref{fig:struct_vs_rand}(a)).

\noindent\textbf{Without correction, structured noise dominates until data averages out the random component.} Disabling correction gives a worst-case reference in which errors only accumulate. Here the structured-noise models stay well ahead for most of the schedule (by $\sim$3 mAP early on); the gap then shrinks as data grows, with random noise catching up only in the final iterations. This matches the classical finding that networks tolerate large amounts of \emph{random} label noise given enough data, because independent errors average out, while systematic noise does not~\cite{rolnick2018deeplearningrobustmassive}. The gap between the never-corrected baseline and its corrected version is largest for random noise (Figure~\ref{fig:struct_vs_rand}(a), dashed vs.\ solid), underscoring how much of the noise the review loop removes. Full per-variant trajectories (residual error and test mAP, corrected and never-corrected, across all severities) are in Appendix~\ref{app:struct_vs_rand}; Figure~\ref{fig:struct_vs_rand} summarizes a representative variant.

\section{Conclusion}
\label{sec:discussion}
COCO-HITL turns the evaluation infrastructure for HITL systems into a controllable scientific object: annotation-process parameters that are fixed in real-world datasets can be varied systematically to study how methodology shapes conclusions about robustness, training, and workflow design. Our experiments expose an effect invisible to static benchmarks: structured, instance-dependent errors diverge sharply from matched-random noise---because they look plausible to a confidence-based reviewer they evade correction and persist, whereas random errors are flagged and removed within a few rounds---so benchmarks built on random corruption understate the errors that survive correction. The framework and its datasets support study across three axes static benchmarks cannot address: \emph{HITL process design} (how workflows should be structured, which flagging criteria trigger correction, whether the iteration schedule affects mAP evolution), \emph{error-pattern dynamics} (how systematic errors are learned and forgotten, which persist, whether classes differ in correction dynamics), and \emph{architecture--noise interactions} (how capacity and inductive bias interact with severity)---alongside iterative-learning methods~\cite{kirkpatrick2017overcoming,bengio2009curriculum}, warm-starting~\cite{ash2020warm}, and noise-robust retraining.

\noindent\textbf{Limitations.} Our instance-level and semantic factors (size, occlusion, similarity, co-occurrence, predictive confidence) aggregate through calibrated parameters. Consequently, context-specific effects---interface layouts that hide certain classes, or ambiguous annotation guidelines---are captured only implicitly and cannot be isolated, and parameters must be recalibrated per target domain. Computing the visual factors moreover requires object-level annotations, which limits direct use on datasets that provide image-level labels only. We further treat MS COCO 2017~\cite{lin2014microsoft} as clean despite its known imperfections~\cite{hussain2026quality,kim2025pseudolabelingdrivenrefinementbenchmark} (ObjectLab~\cite{tkachenko2023objectlab} estimates $\sim$5\% of images have an overlooked object, 3\% an inaccurate box, and 0.7\% a swapped class), but the impact on our setting is minimal: image-level labels tolerate instance-level errors, our multiplicative miss factors make class-level omissions unlikely, refinement changes class-level labels negligibly (2.90 vs.\ 2.93 labels/image~\cite{samacoco2022,kim2025pseudolabelingdrivenrefinementbenchmark}), and the residual noise is an order of magnitude below our simulated rates.

\noindent\textbf{Future work.} Our error mechanisms are inspired by patterns observed in real annotation pipelines; further research is needed to quantify the contribution of each error source and identify additional human biases. Natural extensions include multi-annotator modeling, explicit process-level factors currently absorbed into calibration, and adaptation to other tasks (instance segmentation, multi-class) through task-specific error models retaining instance-dependent error and iterative correction. We invite the community to build on COCO-HITL---datasets and reproduction scripts released publicly under CC BY 4.0 upon publication---adapt it to new domains, and contribute calibrations.

\section*{Acknowledgements}
This work was partially funded by the Generalitat de Catalunya Industrial Doctorates Plan (grant 2023 DI 00048) with Restb.ai as industrial partner, by the Spanish project PID2025-170489NB-I00, and by ICREA Academia. Micha\l{} Choi\'nski collaborates with Restb.ai, which develops computer vision systems trained on annotated data; the other authors declare no competing interests.

{
    \small
    \bibliographystyle{ieeenat_fullname}
    \bibliography{main}
}

\clearpage
\onecolumn
\makeatletter
\setlength{\@fptop}{0pt}
\setlength{\@fpsep}{8pt plus 0fil}
\makeatother
\begin{center}
  {\Large\textbf{Supplementary Material}}
\end{center}
\vspace{0.5em}
\appendix

\startcontents[appendix]
\printcontents[appendix]{}{1}{\setcounter{tocdepth}{1}\section*{Contents}}

\section{Error Modeling: Complete Mathematical Formulation}
\label{app:math}

This appendix gives the complete formulation of the noise model $\mathcal{N}$ summarized in Section~\ref{sec:error_mechanisms} of the main paper, specifying every factor and aggregation rule; the numeric value of every constant is collected separately in Sec.~\ref{app:parameters}. We use the main-paper notation throughout: $x$ is an image with annotated object instances $\mathcal{O}(x)$; for an instance $o$, $c(o)$ and $a_{\text{norm}}(o)$ are its class and image-normalized box area; $\mathcal{L}(x)=\{k:y^{\ast}_k(x){=}1\}$ is the present-class set, where $y^{\ast}_k(x)\in\{0,1\}$ is the ground-truth indicator that class $k$ is present; and $[\,\cdot\,]_+ = \max(0,\cdot)$ denotes the positive part. This appendix specifies only the \emph{functional form} of the model; the numeric value of every constant (base rates, factor weights, thresholds) is deferred to Sec.~\ref{app:parameters}, with per-variant values in Table~\ref{tab:parameter_comparison} and shared values in Table~\ref{tab:common_parameters}. Following Section~\ref{sec:error_mechanisms}, we introduce the shared predictive-confidence signal (Sec.~\ref{app:math_conf}) and then the three mechanisms in turn---omission (Sec.~\ref{app:math_miss}), hallucination (Sec.~\ref{app:math_hall}), and semantic confusion (Sec.~\ref{app:math_confusion})---before combining them into the per-image procedure (Sec.~\ref{app:composition}).

\subsection{Predictive-Confidence (Difficulty) Model}
\label{app:math_conf}

Two of the three mechanisms are modulated by a shared \emph{predictive-confidence} (or \emph{difficulty}) model $M_t$: a multi-label classifier fit to \emph{ground-truth} labels under a leave-one-iteration-out scheme---$M_t$ is trained on $\bigcup_{\tau\neq t}\mathcal{S}_\tau$, where $\mathcal{S}_\tau$ is the set of images revealed at iteration $\tau$, so that its predictions on $\mathcal{S}_t$ are out-of-fold. Its per-class sigmoid output $\sigma_{M_t}(c)\in[0,1]$ is a difficulty proxy: low confidence for a present class raises that class's miss probability (Sec.~\ref{app:math_miss}), while high confidence for an absent class raises its hallucination probability (Sec.~\ref{app:math_hall}). These models act \emph{only} during offline noise generation and are discarded once labels are fixed; they are never part of the correction loop and never seen by any benchmarked model.

\subsection{Instance-Dependent Omission (Miss)}
\label{app:math_miss}

Omission is modeled in three stages---per-instance geometric difficulty, multiplicative aggregation over the instances of a class, and an additive class-level low-confidence term---expanding Eqs.~\ref{eq:miss_obj}--\ref{eq:miss} of the main paper.

\subsubsection{Object-Level Difficulty Factors}
\label{app:math_factors}

For an instance $o$ in image $x$ of width $w_x$ and height $h_x$, we form six normalized difficulty factors $f_1,\dots,f_6\in[0,1]$, each increasing with a distinct source of difficulty. They are indexed to match the weights of Table~\ref{tab:parameter_comparison}, where scene complexity ($f_4$) carries two weights ($w_4,w_5$) so that the seven object-level weights are $w_1$--$w_7$.

\textbf{Size ($f_1$).} Smaller objects are more easily overlooked:
\begin{equation}
f_1(o,x) = 1 - a_{\text{norm}}(o), \qquad a_{\text{norm}}(o)=\frac{w_o\,h_o}{w_x\,h_x},
\end{equation}
where $w_o,h_o$ are the object-box width and height, so that $a_{\text{norm}}(o)\in[0,1]$ is the box area normalized by the image area (Section~\ref{sec:setup}).

\textbf{Distance ($f_2$).} Peripheral objects draw less attention:
\begin{align}
d(o,x) &= \sqrt{\big(x_o-\tfrac{w_x}{2}\big)^2 + \big(y_o-\tfrac{h_x}{2}\big)^2}, \\
f_2(o,x) &= \frac{2\,d(o,x)}{\sqrt{w_x^2+h_x^2}},
\end{align}
where $(x_o,y_o)$ is the object-box center; the factor $2$ makes a corner object reach $f_2{=}1$.

\textbf{Frequency ($f_3$).} Rare classes are missed more often:
\begin{equation}
f_3(o,x) = 1 - \frac{\mathrm{count}(c(o))}{\sum_{k}\mathrm{count}(k)},
\end{equation}
where $\mathrm{count}(k)$ is the number of class-$k$ instances in the COCO training set and the sum runs over all classes $k$.

\textbf{Scene complexity ($f_4$).} Busier scenes are harder to annotate exhaustively. This factor has two components---the object count $N_{\text{obj}}(x)$ and the distinct-class count $N_{\text{cls}}(x)$ of the image---each saturating at a threshold:
\begin{equation}
g_{\text{obj}}(x)=\min\!\Big(\tfrac{N_{\text{obj}}(x)}{\theta_{o}},1\Big), \qquad g_{\text{cls}}(x)=\min\!\Big(\tfrac{N_{\text{cls}}(x)}{\theta_{c}},1\Big),
\end{equation}
weighted respectively by $w_4$ and $w_5$; the count thresholds $\theta_o,\theta_c$ are listed in Table~\ref{tab:common_parameters}.

\textbf{Overlap ($f_5$).} Occlusion by other objects increases difficulty:
\begin{equation}
f_5(o,x) = \max_{o'\in\mathcal{O}(x),\,o'\neq o} \mathrm{IoU}(o,o'),
\end{equation}
the largest intersection-over-union between $o$ and any other instance in $x$ (taken as $0$ when $o$ is the only instance).

\textbf{Frame truncation ($f_6$).} Objects meeting the image border are more ambiguous. Let the axis-aligned box of $o$ span $[x_o^{-},x_o^{+}]\times[y_o^{-},y_o^{+}]$; then
\begin{equation}
f_6(o,x) = \mathbb{1}\big[\,\min\!\big(x_o^{-},\,y_o^{-},\,w_x-x_o^{+},\,h_x-y_o^{+}\big)\le\epsilon\,\big],
\end{equation}
where $\mathbb{1}[\cdot]$ is the indicator function and $\epsilon$ is the boundary tolerance in pixels (Table~\ref{tab:common_parameters}).

\subsubsection{Object-Level Miss Probability}
\label{app:math_miss_obj}

The per-instance miss probability adds the weighted factors to the base rate $\gamma_m$ and caps at $p_{\max}$ (Eq.~\ref{eq:miss_obj}):
\begin{equation}
P_{\text{miss}}(o\mid x) = \min\!\Big(\gamma_m + \sum_{i=1}^{6} w_i\,f_i(o,x),\ p_{\max}\Big).
\end{equation}
Scene complexity ($f_4$) is the single factor scored by two sub-components, so its weighted contribution $w_4 f_4$ is realized as two separately weighted terms. Writing the sum in full,
\begin{equation}
\sum_{i=1}^{6} w_i f_i = w_1 f_1 + w_2 f_2 + w_3 f_3 + \underbrace{w_4\,g_{\text{obj}}(x) + w_5\,g_{\text{cls}}(x)}_{\text{scene complexity }(f_4)} + w_6 f_5 + w_7 f_6,
\end{equation}
so the object-level model uses exactly the seven weights $w_1,\dots,w_7$ of Table~\ref{tab:parameter_comparison}, with overlap and frame taking $w_6$ and $w_7$. The base rate $\gamma_m$ and cap $p_{\max}$ are shared across variants (Table~\ref{tab:common_parameters}).

\subsubsection{Class-Level Aggregation and Low-Confidence Term}
\label{app:math_miss_class}

A class is missed only if \emph{all} its instances are independently missed, so per-instance probabilities aggregate multiplicatively; the class-level low-confidence term is then added and the result capped (Eq.~\ref{eq:miss}):
\begin{equation}
\begin{aligned}
P_{\text{miss}}(c\mid x) = \min\!\Big(& \prod_{o:\,c(o)=c} P_{\text{miss}}(o\mid x) \\
& {} + w_n\Big[\tfrac{\tau_n-\sigma_{M_t}(c)}{\tau_n}\Big]_+,\ p_{\max}\Big),
\end{aligned}
\end{equation}
where $w_n$ and $\tau_n$ are the per-variant weight and threshold of the low-confidence term on the difficulty-model score $\sigma_{M_t}(c)$. The multiplicative form makes redundant instances \emph{protective}: each additional instance shrinks the product, so a class realized through many objects is rarely lost, whereas a class present through a single hard-to-perceive instance inherits that instance's full miss probability.

\subsection{Contextual and Predictive-Confidence Hallucination}
\label{app:math_hall}

Annotators add spurious labels for absent classes, biased toward classes that co-occur with the present scene~\cite{bar2004visual} or that the difficulty model scores with high confidence. For a class $c$ absent after the miss step, the hallucination probability is a single additive expression---a base rate, a contextual co-occurrence term, and a predictive-confidence term (Eq.~\ref{eq:hallucination}):
\begin{equation}
\begin{aligned}
P_{\text{hall}}(c\mid x) = {} & \gamma_h + \beta\,w_h \max_{c'\in\mathcal{L}(x)}\big[\mathrm{CoOccur}(c',c)-\tau_c\big]_+ \\
& {} + w_p\Big[\tfrac{\sigma_{M_t}(c)-\tau_p}{1-\tau_p}\Big]_+,
\end{aligned}
\end{equation}
where $\gamma_h$ is the base rate; $\beta$ is the per-variant base-error multiplier (Sec.~\ref{app:math_calib}); $w_h,\tau_c$ are the weight and threshold of the co-occurrence term; and $w_p,\tau_p$ are the weight and threshold of the confidence term. Each $[\,\cdot\,]_+$ gates its term on. The empirical co-occurrence rate is
\begin{equation}
\mathrm{CoOccur}(c',c) = \frac{N(c'\cap c)}{N(c')} = P(c \mid c'\text{ present}),
\end{equation}
where $N(c'\cap c)$ counts COCO training images containing both classes and $N(c')$ those containing $c'$. Values of the shared constants $\gamma_h,\tau_c$ and the per-variant constants $\beta,w_h,w_p,\tau_p$ are given in Sec.~\ref{app:parameters} (Tables~\ref{tab:common_parameters} and~\ref{tab:parameter_comparison}).

\subsection{Semantic Confusion}
\label{app:math_confusion}

Annotators systematically confuse semantically similar classes~\cite{russakovsky2015imagenetlargescalevisual}: a present class $c$ is replaced by a similar absent class $c'$ with probability (Eq.~\ref{eq:confusion})
\begin{equation}
P_{\text{conf}}(c\rightarrow c'\mid x) = \kappa\cdot\big[\,\mathrm{sim}(c,c')-\tau_s\,\big]_+,
\end{equation}
where the semantic similarity is the cosine of the classes' Word2Vec~\cite{mikolov2013efficient} name embeddings $\mathbf{v}_c$,
\begin{equation}
\mathrm{sim}(c,c') = \frac{\mathbf{v}_{c}\cdot\mathbf{v}_{c'}}{\|\mathbf{v}_{c}\|\,\|\mathbf{v}_{c'}\|},
\end{equation}
$\tau_s$ is the similarity threshold below which classes are never confused, and $\kappa$ is the confusion-strength coefficient. In the released generator $\kappa=\beta\,w_c/3$, where $\beta$ is the base-error multiplier, $w_c$ the per-variant confusion weight, and the factor $1/3$ folds two internal modulation terms held fixed in this release (per-instance size/context modulation is a designed extension left inactive). Values of $\tau_s$, $\beta$, $w_c$, and the resulting $\kappa$ are given in Sec.~\ref{app:parameters} (Tables~\ref{tab:common_parameters} and~\ref{tab:parameter_comparison}).

\subsection{Per-Image Error Composition}
\label{app:composition}
The three mechanisms are combined per image in a fixed order with a single image-level exclusivity rule (main text, Sec.~\ref{sec:error_mechanisms}): instance-dependent misses are drawn first, then at most one semantic confusion may fire (its removed true label is also recorded as a miss), and the additive hallucination mechanisms run only if no confusion occurred anywhere in the image. Algorithm~\ref{alg:noise} states this procedure.

\begin{algorithm}[t]
\caption{Per-image noise generation $\mathcal{N}(\mathcal{O}(x);\Theta)$}
\label{alg:noise}
\small
\begin{algorithmic}[1]
\State \textbf{Input:} image $x$, present-class set $\mathcal{L}(x)$, params $\Theta$
\State $\tilde{L}\gets\emptyset$
\ForAll{$c \in \mathcal{L}(x)$} \Comment{(i) instance-dependent misses}
  \State keep $c$ in $\tilde{L}$ unless dropped w.p.\ $P_{\text{miss}}(c\mid x)$
\EndFor
\State $\mathrm{fired}\gets\textsc{false}$
\ForAll{$c \in \tilde{L}$ \textbf{while not} $\mathrm{fired}$} \Comment{(ii) one exclusive confusion}
  \State w.p.\ $P_{\text{conf}}(c\!\to\!c'\mid x)$: $\tilde{L}\gets(\tilde{L}\setminus\{c\})\cup\{c'\}$;\ \ $\mathrm{fired}\gets\textsc{true}$
\EndFor
\If{\textbf{not} $\mathrm{fired}$} \Comment{(iii) additive hallucinations}
  \ForAll{$c \notin \tilde{L}$} \Comment{classes absent after step (i)}
    \State add $c$ to $\tilde{L}$ w.p.\ $P_{\text{hall}}(c\mid x)$ \Comment{co-occurrence $+$ confidence}
  \EndFor
\EndIf
\State \textbf{Output:} noisy present-class set $\tilde{L}$
\end{algorithmic}
\end{algorithm}

\section{Simulation Parameters and Configuration}
\label{app:parameters}

This section provides the complete parameter configuration for all COCO-HITL variants. These parameters instantiate the mathematical framework from Sec.~\ref{app:math} and control all aspects of the simulation: error mechanism strengths (confusion and hallucination biases and visual factors), sampling strategies, correction dynamics, and difficulty modeling.

\subsection{Dataset Variant Design}

COCO-HITL is released at three noise levels---low, moderate, and high---defined by the error-mechanism parameters of Table~\ref{tab:parameter_comparison}. The primary variants (L10/M10/H10) reveal $10\%$ of the pool per iteration over 11 iterations:

\begin{table}[h]
\centering
\caption{COCO-HITL variant design matrix}
\label{tab:variant_design}
\small
\begin{tabular}{lccc}
\toprule
\textbf{Variant} & \textbf{Initial Ratio} & \textbf{Error Factors} & \textbf{Iterations} \\
\midrule
L10 & 0.1 (10k) & 1.0× (low) & 11 \\
M10 & 0.1 (10k) & \textasciitilde 1.4× (moderate) & 11 \\
H10 & 0.1 (10k) & \textasciitilde 2× (high) & 11 \\
\bottomrule
\end{tabular}
\end{table}

All variants draw from the same image pool and share the held-out test set (24,658 images), differing only in the iteration sampling schedule and error-severity parameters; the primary L10/M10/H10 variants reveal the full 98,629-image pool over 11 iterations. This shared basis enables controlled experiments that isolate the effect of noise characteristics from that of data volume. The difficulty models for all variants use a ViT-Base architecture pre-trained on DINOv3~\cite{simeoni2025dinov3}, fine-tuned per iteration under the leave-one-iteration-out scheme with Adam (lr $10^{-4}$, cosine annealing to $10^{-6}$) for 10 epochs at batch size 32, on $224{\times}224$ inputs with horizontal-flip, $\pm10^\circ$ rotation, and color-jitter augmentation, and no label smoothing.

\noindent\textbf{Sampling schedules.} For each noise level we additionally release schedules (Table~\ref{tab:sampling_schedules}) that reuse the \emph{identical} error-mechanism parameters (Table~\ref{tab:parameter_comparison}) and differ only in two sampling controls: the per-iteration reveal ratio $\pi_t$ and the relative batch-size jitter $\varsigma$. The primary schedule uses $\pi_t{=}0.10$ with $\varsigma{=}0.20$ ($20\%$ relative jitter on batch sizes), giving ${\sim}11$ iterations. Alongside it we release \emph{deterministic} fixed-size schedules ($\varsigma{=}0$, equal batches) at both $10\%$ (exactly 10 iterations) and $5\%$ (20 iterations): with no jitter, batch boundaries align across noise levels and across the two ratios, which is what lets the correction-strength, mechanism, and iteration-size ablations (Sec.~\ref{app:ablation_extra}) compare error trajectories at matched coverage. For the primary $10\%$ schedules we further provide matched-random counterparts that replay the same per-iteration false-negative and false-positive \emph{counts} at uniformly random image--class positions, using none of the structured mechanisms (Sec.~\ref{app:struct_vs_rand}), together with a clean baseline (O10) that injects no noise. All of these share the image sets, test split, and difficulty-model configuration above.

\begin{table}[h]
\centering
\caption{Released sampling schedules, each available at all three noise levels (and, for the primary schedule, as matched-random and clean-baseline variants). All share the same image pool, test split, and error-mechanism parameters (Table~\ref{tab:parameter_comparison}), differing only in the per-iteration reveal ratio $\pi_t$ and the relative batch-size jitter $\varsigma$.}
\label{tab:sampling_schedules}
\small
\begin{tabular}{lcccl}
\toprule
\textbf{Schedule} & $\pi_t$ & $\varsigma$ & \textbf{Iters.} & \textbf{Primary use} \\
\midrule
Primary (jittered)  & 0.10 & 0.20 & 11 & Main benchmark \\
Deterministic, 10\% & 0.10 & 0.00 & 10 & Aligned error trajectories; $q$ and mechanism ablations \\
Deterministic, 5\%  & 0.05 & 0.00 & 20 & Iteration-size ablation \\
\bottomrule
\end{tabular}
\end{table}

\subsection{Variant-Specific Parameters}

Table~\ref{tab:parameter_comparison} lists the error-mechanism parameters that define the three noise levels; every sampling schedule of a given level (Sec.~\ref{app:parameters}, ``Sampling schedules'') uses these same values. The moderate and high levels (M10, H10) scale the confusion/hallucination bias parameters and visual factor weights relative to low noise (L10) so as to inject roughly 1.4× and 2× its error rate, reaching production-grade annotation error rates characteristic of realistic HITL workflows.

\begin{table}[h]
\centering
\caption{Error-mechanism parameters defining the three noise levels. All sampling schedules of a given level share these values. Mathematical symbols correspond to notation defined in Sec.~\ref{app:math}.}
\label{tab:parameter_comparison}
\small
\begin{tabular}{clccc}
\toprule
& & \textbf{Low Noise} & \textbf{Moderate Noise} & \textbf{High Noise} \\
\cmidrule(lr){3-3} \cmidrule(lr){4-4} \cmidrule(lr){5-5}
\textbf{Symbol} & \textbf{Description} & \textbf{L10} & \textbf{M10} & \textbf{H10} \\
\midrule
\multicolumn{5}{l}{\textit{Confusion \& Hallucination Bias Parameters}} \\
$\beta$ & Bias scaling factor & 0.15 & 0.25 & 0.3 \\
$w_c$ & Confusion weight & 0.2 & 0.25 & 0.4 \\
$\kappa$ & Confusion strength ($=\beta w_c/3$) & 0.01 & 0.021 & 0.04 \\
$w_h$ & Hallucination weight & 0.05 & 0.08 & 0.1 \\
\midrule
\multicolumn{5}{l}{\textit{Visual Factor Weights (Miss Mechanism)}} \\
$w_1$ & Size weight & 0.015 & 0.025 & 0.03 \\
$w_2$ & Distance weight & 0.02 & 0.03 & 0.04 \\
$w_3$ & Frequency weight & 0.015 & 0.02 & 0.03 \\
$w_4$ & Object complexity weight & 0.03 & 0.04 & 0.06 \\
$w_5$ & Class complexity weight & 0.02 & 0.03 & 0.04 \\
$w_6$ & Overlap weight & 0.05 & 0.06 & 0.1 \\
$w_7$ & Frame weight & 0.02 & 0.03 & 0.04 \\
\midrule
\multicolumn{5}{l}{\textit{Model Difficulty Factors}} \\
$\tau_n$ & FN threshold & 0.6 & 0.55 & 0.5 \\
$w_n$ & Low-confidence (FN) weight & 0.25 & 0.35 & 0.5 \\
$\tau_p$ & FP threshold & 0.5 & 0.5 & 0.5 \\
$w_p$ & FP weight & 0.2 & 0.25 & 0.4 \\
\bottomrule
\end{tabular}
\end{table}

Two internal confusion modulators---the object-count protection factor (controlled by $N_{\max}{=}3$) and a per-instance size modulator---are held fixed across all variants and collapse to the constant factor $1/3$ already folded into $\kappa$ (Sec.~\ref{app:math_confusion}); they are retained only to reproduce the released datasets exactly.

\subsection{Shared Parameters}

Table~\ref{tab:common_parameters} lists parameters held constant across all variants, providing the baseline simulation environment for sampling, error generation, and correction dynamics.

\begin{table}[h]
\centering
\caption{Parameters held constant across all variants. Mathematical symbols correspond to notation defined in Sec.~\ref{app:math}.}
\label{tab:common_parameters}
\small
\begin{tabular}{clc}
\toprule
\textbf{Symbol} & \textbf{Description} & \textbf{Value} \\
\midrule
\multicolumn{3}{l}{\textit{Base Error Rates}} \\
$\gamma_m$ & Base miss rate & 0.01 \\
$\gamma_h$ & Base hallucination rate & 0.0003 \\
— & Maximum probability cap & 0.9 \\
\midrule
\multicolumn{3}{l}{\textit{Confusion \& Hallucination Thresholds}} \\
$\tau_s$ & Similarity threshold & 0.5 \\
$\tau_c$ & Context/co-occurrence threshold & 0.1 \\
\midrule
\multicolumn{3}{l}{\textit{Sampling and Splits}} \\
— & Test-set fraction & 0.2 \\
— & Validation fraction (per iteration) & 0.2 \\
— & Min.\ samples per label combination & 2 \\
— & Max.\ label combinations (stratification) & 1000 \\
— & Random seed & 53 \\
\midrule
\multicolumn{3}{l}{\textit{Complexity Thresholds}} \\
$\theta_o$ & Object count threshold & 10 \\
$\theta_c$ & Class count threshold & 8 \\
\midrule
\multicolumn{3}{l}{\textit{Frame Truncation}} \\
$\epsilon$ & Frame boundary (pixels) & 2 \\
\midrule
\multicolumn{3}{l}{\textit{Correction Parameters (Sec.~\ref{app:correction_method})}} \\
$\rho$ & Review-budget fraction of $nK$ & 0.10 \\
$w_{\mathrm{fn}}$ & FN budget share & 0.6 \\
$w_{\mathrm{fp}}$ & FP budget share & 0.4 \\
$q$ & Oracle correction probability & 0.8 \\
\bottomrule
\end{tabular}
\end{table}

\subsection{Parameter Calibration}
\label{app:math_calib}

The instance-level factor weights are design parameters that give direct, reproducible control over both the amount and the structure of the injected noise. We calibrate them toward two explicit goals. First, to reach a target overall noise level: the low setting injects ${\sim}12\%$ of ground-truth positive labels (roughly three-quarters of it misses), and the moderate and high settings reach ${\sim}1.4\times$ and ${\sim}2\times$ that rate by scaling the same weights (Sec.~\ref{app:parameters}; per-iteration breakdown in Sec.~\ref{app:correction}). Second, to keep the per-object miss probability distributed across the difficulty factors, so that the injected noise reflects many sources of difficulty rather than collapsing onto one.

The second goal governs how that noise is distributed across error sources. Because the factors are normalized independently and saturate at very different rates across COCO, their realized contributions to the miss probability are not ordered by their weights. Object size and class frequency, though modestly weighted, are near-ceiling for most instances and therefore make a large contribution to the overall miss \emph{level} while acting essentially as a graded floor; the instance-to-instance variation that determines \emph{which} objects are missed is instead governed by object and class count, object overlap, frame truncation, and off-center position. Object count plays a dual role: it drives both the level and this variation, and is further amplified by the label-level aggregation, which is multiplicative across a class's instances (Eq.~\ref{eq:miss})---a class present through a single hard-to-perceive object inherits that object's full miss probability, whereas a class supported by several instances is protected, matching the intuition that redundantly labelled categories are rarely lost in full. By design, each factor and weight is an independently adjustable parameter of the framework: the released variants provide well-characterized, reproducible baselines, and the same interface lets future work recalibrate individual factors---for instance against dedicated measurements of real annotation difficulty---without altering the surrounding pipeline.

Coupling the miss and hallucination probabilities to the predictive-confidence score (weights $w_n,w_p$) is motivated by evidence that human annotation errors are instance-dependent and concentrate on examples that models also find difficult~\cite{peng2024humanannotatedlabelnoiseimpact,wei2022learningnoisylabelsrevisited}; these weights add an instance-dependent contributor alongside the geometric and contextual factors, and were \emph{not} tuned against downstream accuracy. Consequently the benchmark does not implicitly optimize for any particular correction method.

\section{Data Sampling Analysis}
\label{app:sampling}

This appendix visualizes the sampling strategy and class distribution evolution across iterations, demonstrating the effectiveness of stratified initial sampling and inverse-frequency-based progressive sampling.

\subsection{Per-Iteration, Per-Split Image Counts}
\label{app:image_counts}
Table~\ref{tab:image_counts} lists the number of source images newly revealed at each iteration and the cumulative corpus size, under the ${\sim}80/20$ train/validation split. These counts are shared by \emph{all} released variants---the structured L10/M10/H10, their matched-random counterparts, and the clean O10 baseline---which are constructed on the identical image sets at every iteration and differ only in the injected noise. The corpus grows from $10{,}268$ images at iteration~1 to the full $98{,}629$ MS COCO training images by iteration~11. The sampler enforces a minimum per-iteration batch size and stops once fewer images remain than this floor, so a schedule may leave a negligible tail of images unreleased; the equal-size ($\varsigma{=}0$) and $5\%$ schedules used for the ablations (Sec.~\ref{app:ablation_extra}) therefore converge to $98{,}620$ images---within nine of the full pool---rather than exactly $98{,}629$.

\begin{table}[t]
\centering
\caption{Per-iteration image counts (shared across all variants). ``New'' is the batch revealed at each iteration; ``Cumulative'' is the accumulated corpus after that iteration, split into train/val.}
\label{tab:image_counts}
\footnotesize\setlength{\tabcolsep}{4pt}%
\begin{tabular}{@{}lccccccccccc@{}}
\toprule
& \multicolumn{11}{c}{\textbf{Iteration}} \\
\cmidrule(l){2-12}
\textbf{Metric} & \textbf{1} & \textbf{2} & \textbf{3} & \textbf{4} & \textbf{5} & \textbf{6} & \textbf{7} & \textbf{8} & \textbf{9} & \textbf{10} & \textbf{11} \\
\midrule
New train      & 8,214  & 9,731  & 8,945  & 9,519  & 5,269  & 6,448  & 7,197  & 7,961  & 8,776  & 4,964  & 1,875  \\
New val        & 2,054  & 2,433  & 2,237  & 2,380  & 1,318  & 1,612  & 1,800  & 1,991  & 2,195  & 1,241  & 469    \\
New total      & 10,268 & 12,164 & 11,182 & 11,899 & 6,587  & 8,060  & 8,997  & 9,952  & 10,971 & 6,205  & 2,344  \\
\midrule
Cum.\ train    & 8,214  & 17,945 & 26,890 & 36,409 & 41,678 & 48,126 & 55,323 & 63,284 & 72,060 & 77,024 & 78,899 \\
Cum.\ val      & 2,054  & 4,487  & 6,724  & 9,104  & 10,422 & 12,034 & 13,834 & 15,825 & 18,020 & 19,261 & 19,730 \\
Cum.\ total    & 10,268 & 22,432 & 33,614 & 45,513 & 52,100 & 60,160 & 69,157 & 79,109 & 90,080 & 96,285 & 98,629 \\
\bottomrule
\end{tabular}
\end{table}

The deterministic fixed-size schedules used for the iteration-size and mechanism ablations (Sec.~\ref{app:ablation_extra}) reveal an equal batch at every iteration ($\varsigma{=}0$); Tables~\ref{tab:image_counts_10std0} and~\ref{tab:image_counts_5std0} give their cumulative corpus sizes. The $10\%$ schedule reveals a fixed $9{,}862$ images per iteration ($7{,}889$ train / $1{,}973$ val) over $10$ iterations, and the $5\%$ schedule reveals $4{,}931$ per iteration ($3{,}944$ / $987$) over $20$. Both share the primary schedule's image pool and $80/20$ split, are built on identical image sets at each noise level (L/M/H), and---owing to the minimum-batch floor---converge to $98{,}620$ images rather than the full $98{,}629$.

\begin{table}[t]
\centering
\caption{Cumulative image counts for the deterministic $10\%$ schedule ($\varsigma{=}0$, $10$ iterations). Every iteration reveals a fixed batch of $7{,}889$ train and $1{,}973$ validation images ($9{,}862$ total); counts are shared across the L/M/H noise levels.}
\label{tab:image_counts_10std0}
\footnotesize\setlength{\tabcolsep}{6pt}%
\begin{tabular}{@{}lccc@{}}
\toprule
\textbf{Iter} & \textbf{Cum.\ train} & \textbf{Cum.\ val} & \textbf{Cum.\ total} \\
\midrule
1  & 7,889  & 1,973  & 9,862  \\
2  & 15,778 & 3,946  & 19,724 \\
3  & 23,667 & 5,919  & 29,586 \\
4  & 31,556 & 7,892  & 39,448 \\
5  & 39,445 & 9,865  & 49,310 \\
6  & 47,334 & 11,838 & 59,172 \\
7  & 55,223 & 13,811 & 69,034 \\
8  & 63,112 & 15,784 & 78,896 \\
9  & 71,001 & 17,757 & 88,758 \\
10 & 78,890 & 19,730 & 98,620 \\
\bottomrule
\end{tabular}
\end{table}

\begin{table}[t]
\centering
\caption{Cumulative image counts for the deterministic $5\%$ schedule ($\varsigma{=}0$, $20$ iterations). Every iteration reveals a fixed batch of $3{,}944$ train and $987$ validation images ($4{,}931$ total); counts are shared across the L/M/H noise levels.}
\label{tab:image_counts_5std0}
\footnotesize\setlength{\tabcolsep}{5pt}%
\begin{tabular}{@{}lccc@{\hspace{1.4em}}lccc@{}}
\toprule
\textbf{Iter} & \textbf{Cum.\ tr.} & \textbf{Cum.\ val} & \textbf{Cum.\ tot.} & \textbf{Iter} & \textbf{Cum.\ tr.} & \textbf{Cum.\ val} & \textbf{Cum.\ tot.} \\
\midrule
1  & 3,944  & 987   & 4,931  & 11 & 43,384 & 10,857 & 54,241 \\
2  & 7,888  & 1,974 & 9,862  & 12 & 47,328 & 11,844 & 59,172 \\
3  & 11,832 & 2,961 & 14,793 & 13 & 51,272 & 12,831 & 64,103 \\
4  & 15,776 & 3,948 & 19,724 & 14 & 55,216 & 13,818 & 69,034 \\
5  & 19,720 & 4,935 & 24,655 & 15 & 59,160 & 14,805 & 73,965 \\
6  & 23,664 & 5,922 & 29,586 & 16 & 63,104 & 15,792 & 78,896 \\
7  & 27,608 & 6,909 & 34,517 & 17 & 67,048 & 16,779 & 83,827 \\
8  & 31,552 & 7,896 & 39,448 & 18 & 70,992 & 17,766 & 88,758 \\
9  & 35,496 & 8,883 & 44,379 & 19 & 74,936 & 18,753 & 93,689 \\
10 & 39,440 & 9,870 & 49,310 & 20 & 78,880 & 19,740 & 98,620 \\
\bottomrule
\end{tabular}
\end{table}

\subsection{Iteration Sample Sizes}

\begin{figure}[h]
\centering
\includegraphics[width=0.55\linewidth]{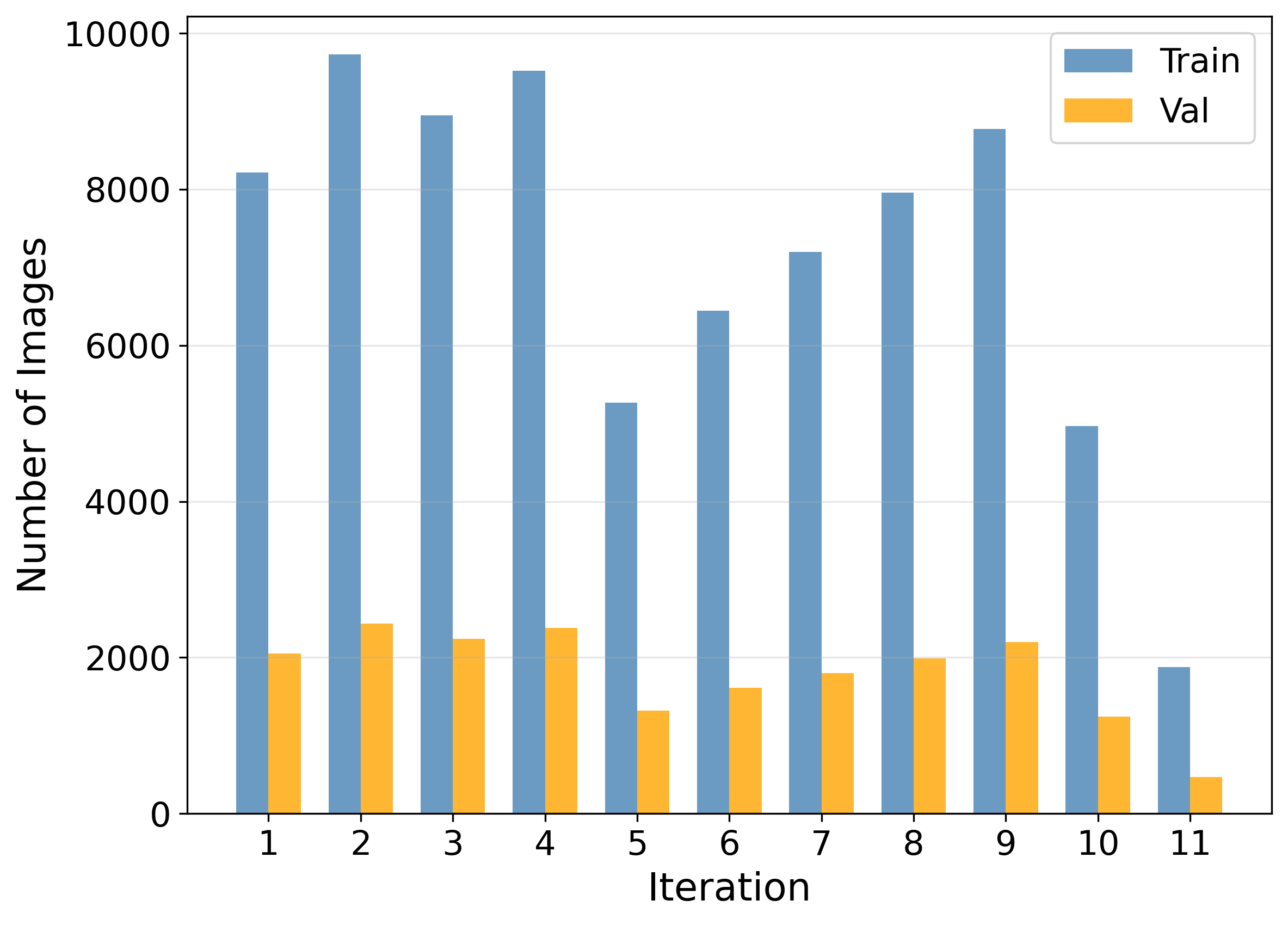}
\caption{Sample sizes per iteration (M10)}
\label{fig:sample_sizes}
\end{figure}

Figure~\ref{fig:sample_sizes} shows the sample sizes allocated to each iteration for the M10 variant, demonstrating the sampling strategy with parameterized standard deviation.

\subsection{Sampling Strategy Impact on Label Distributions}

\begin{figure}[t]
\centering
\includegraphics[width=0.72\linewidth]{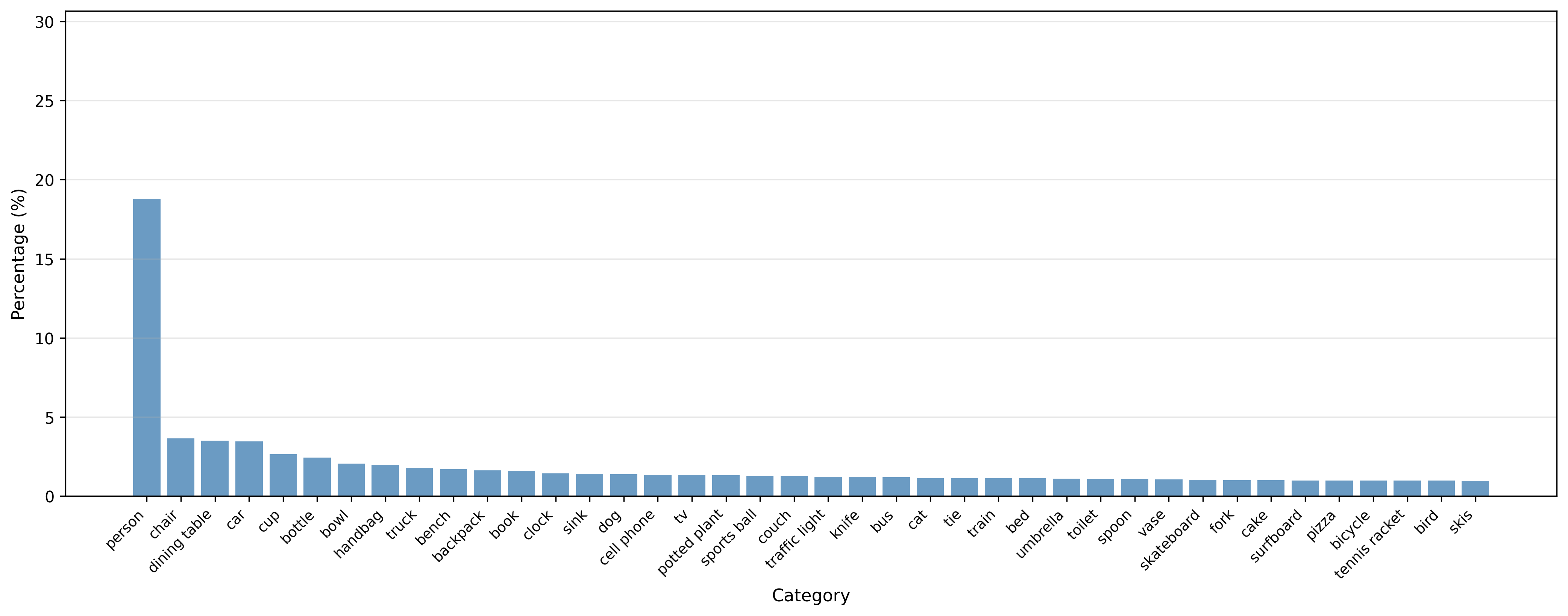}\\[0.25cm]
\includegraphics[width=0.72\linewidth]{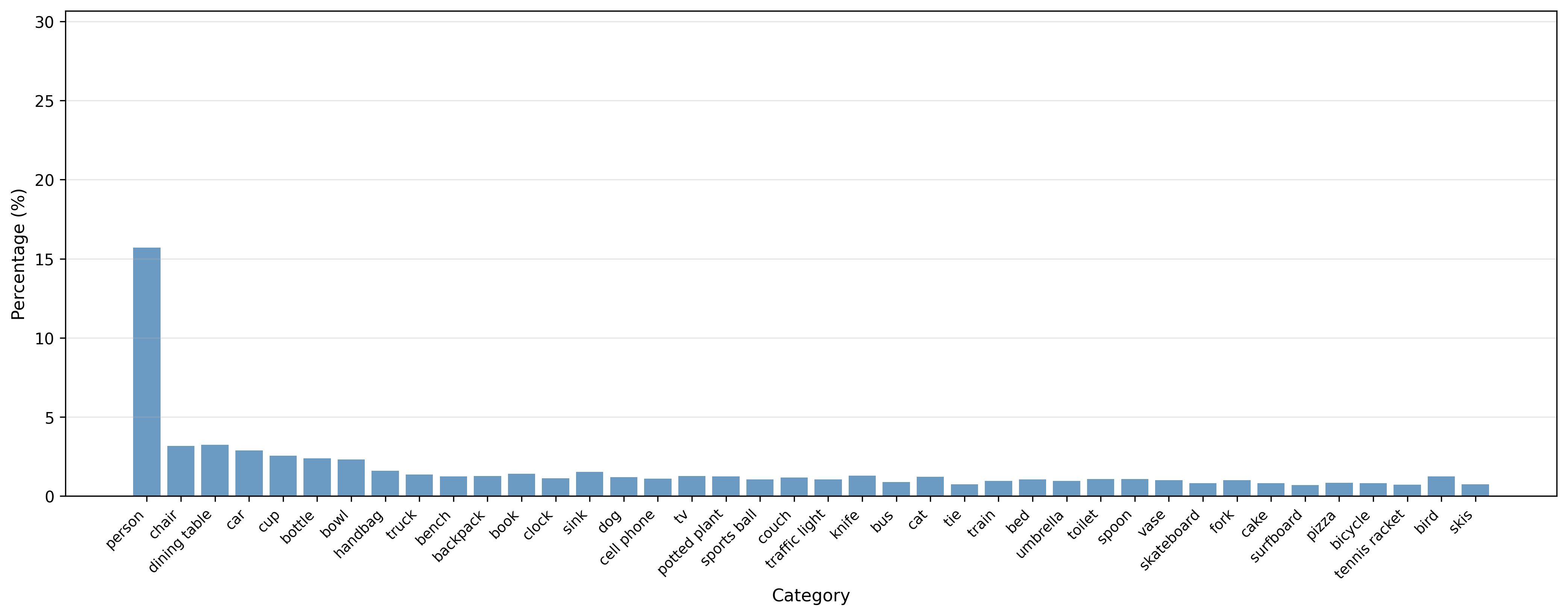}
\caption{Normalized label distributions (sampled data only): (top) Iteration 1 (stratified sampling), (bottom) Iteration 2 (inverse frequency sampling). Categories ordered by Iteration 1 frequency. Both plots share the same y-axis scale for direct comparison (M10).}
\label{fig:top_categories_evolution}
\end{figure}

Figure~\ref{fig:top_categories_evolution} compares the normalized label distributions between the first and second iteration, demonstrating how the sampling strategy shift from stratified to inverse frequency sampling immediately impacts class proportions.

\clearpage

\section{Error Mechanism Analysis}
\label{app:error_analysis}

This appendix quantifies and visualizes the error mechanisms. The per-mechanism contribution breakdown (Table~\ref{tab:error_mechanism_breakdown}) is reported for all three severity variants (L10, M10, H10). The per-class miss and confusion tables, the worked instance-level examples, and the per-factor distributions instead use L10 as a representative variant: as shown below, the moderate and high levels share the same per-factor shapes and differ mainly in scale, so we report those breakdowns once and compare the resulting aggregate miss probabilities across all three levels.

\subsection{Per-Class Miss Rates and Confusion Asymmetry}
\label{app:comp_l10}

Table~\ref{tab:comp_miss} confirms that the injected miss noise is strongly non-uniform: while the corpus-average miss rate is $9.8\%$, rare or visually hard classes are missed several times more often (up to $35.9\%$ for \emph{hair drier}). Table~\ref{tab:comp_conf} shows that semantic confusions are highly asymmetric---the sharpest, \emph{truck}$\rightarrow$\emph{train}, is entirely one-directional (no reverse confusions), while others such as \emph{car}$\rightarrow$\emph{motorcycle} occur over an order of magnitude more often than their reverse ($21\times$). Because a confusion only fires when the \emph{source} class is present, the symmetric Word2Vec similarity gates \emph{which} pairs are eligible while class-presence frequency sets the dominant direction. Both tables aggregate applied errors across all L10 iterations (train$+$val).

\begin{table}[t]
\centering\small
\caption{L10 most-missed classes (cumulative over all iterations; miss rate $=$ direct false negatives / original label occurrences; corpus average $9.8\%$).}
\label{tab:comp_miss}
\begin{tabular}{l r r}
\toprule
Class & Occurrences & Miss rate \\
\midrule
hair drier & 156 & 35.9\% \\
toaster & 168 & 29.8\% \\
scissors & 774 & 20.3\% \\
backpack & 4,598 & 19.3\% \\
handbag & 5,679 & 17.2\% \\
cell phone & 4,029 & 16.9\% \\
parking meter & 598 & 16.6\% \\
spoon & 2,954 & 15.6\% \\
\bottomrule
\end{tabular}
\end{table}

\begin{table}[t]
\centering\small
\caption{L10 leading asymmetric semantic-confusion directions (applied confusions; ratio $=$ dominant / reverse; $\infty$ denotes no confusions observed in the reverse direction).}
\label{tab:comp_conf}
\begin{tabular}{l r r r}
\toprule
Direction & Count & Reverse & Ratio \\
\midrule
truck $\rightarrow$ train & 13 & 0 & $\infty$ \\
car $\rightarrow$ motorcycle & 21 & 1 & 21.0$\times$ \\
bottle $\rightarrow$ wine glass & 15 & 1 & 15.0$\times$ \\
car $\rightarrow$ bus & 22 & 2 & 11.0$\times$ \\
dog $\rightarrow$ hot dog & 10 & 1 & 10.0$\times$ \\
car $\rightarrow$ truck & 20 & 5 & 4.0$\times$ \\
\bottomrule
\end{tabular}
\end{table}

\subsection{Error-Mechanism Examples}
\label{app:mechanism_examples}

\begin{figure}[t]
\centering
\begin{subfigure}[b]{0.32\textwidth}\centering
  \includegraphics[height=3.4cm]{supp_plots/mechanism_tiles/mech_cellphone.pdf}
  \caption{Model difficulty: cell phone. $F_{\text{model}}{=}0.25$, $p_{\text{model}}{\approx}0.00$, label $p{=}33\%$.}
  \label{subfig:mech_cellphone}
\end{subfigure}\hfill
\begin{subfigure}[b]{0.32\textwidth}\centering
  \includegraphics[height=3.4cm]{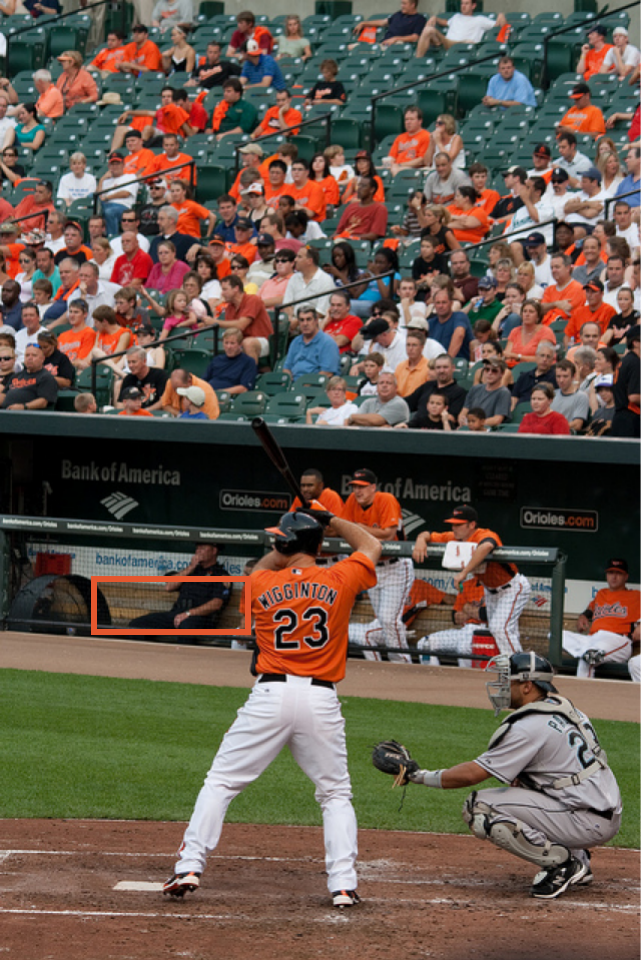}
  \caption{Model difficulty: bench. $F_{\text{model}}{=}0.11$, $p_{\text{model}}{\approx}0.28$, label $p{=}22\%$.}
  \label{subfig:mech_bench}
\end{subfigure}\hfill
\begin{subfigure}[b]{0.32\textwidth}\centering
  \includegraphics[height=3.4cm]{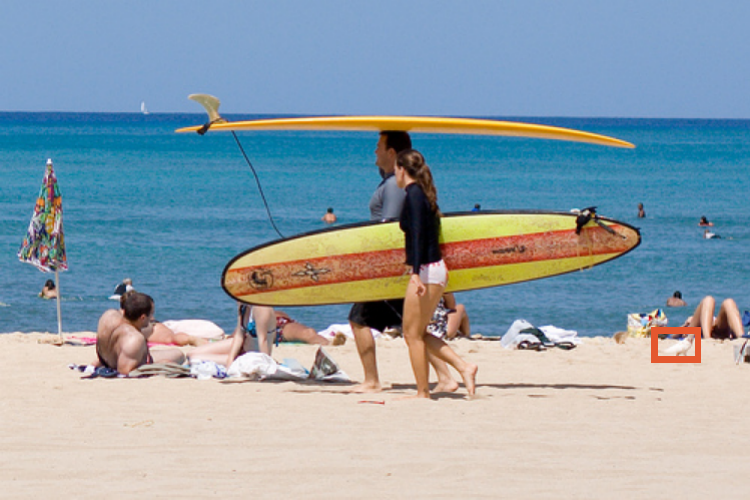}
  \caption{Model difficulty: bird. $F_{\text{model}}{=}0.16$, $p_{\text{model}}{\approx}0.18$, label $p{=}26\%$.}
  \label{subfig:mech_bird}
\end{subfigure}

\vspace{4pt}

\begin{subfigure}[b]{0.32\textwidth}\centering
  \includegraphics[height=3.4cm]{supp_plots/mechanism_tiles/mech_confusion_train_bus.pdf}
  \caption{Semantic confusion: train~$\rightarrow$~bus. sim${=}0.35$, $p_{\text{conf}}{=}0.35\%$ (exclusive).}
  \label{subfig:mech_confusion}
\end{subfigure}\hfill
\begin{subfigure}[b]{0.32\textwidth}\centering
  \includegraphics[height=3.4cm]{supp_plots/mechanism_tiles/mech_halluc_car.pdf}
  \caption{Hallucination (co-occ.): $+$car. $p_{\text{hall}}{=}0.06\%$ (additive).}
  \label{subfig:mech_halluc_car}
\end{subfigure}\hfill
\begin{subfigure}[b]{0.32\textwidth}\centering
  \includegraphics[height=3.4cm]{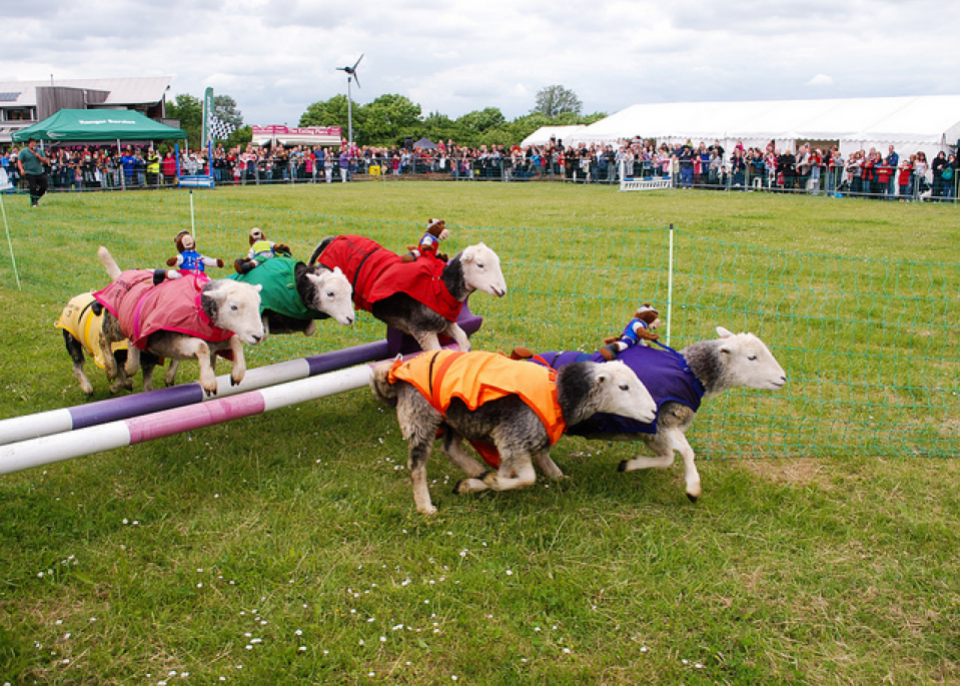}
  \caption{Hallucination (model): $+$umbrella. conf${=}0.66$, $p_{\text{hall}}{=}6.5\%$ (additive).}
  \label{subfig:mech_halluc_umbrella}
\end{subfigure}
\caption{Error-mechanism examples from L10 (iteration~1): predictive-confidence misses (\subref{subfig:mech_cellphone}--\subref{subfig:mech_bird}), semantic confusion (\subref{subfig:mech_confusion}), and the two additive hallucination pathways (\subref{subfig:mech_halluc_car}--\subref{subfig:mech_halluc_umbrella}). Solid boxes mark the present or relabeled object; hallucinated classes are absent and therefore unboxed. Recorded parameters in Table~\ref{tab:mechanism_examples}.}
\label{fig:mechanism_examples}
\end{figure}

Beyond misses, Figure~\ref{fig:mechanism_examples} illustrates the remaining mechanisms on real L10 instances (iteration~1), and Table~\ref{tab:mechanism_examples} lists the exact recorded parameters. Subfigures~\subref{subfig:mech_cellphone}--\subref{subfig:mech_bird} show \emph{predictive-confidence} misses at three factor levels: a store sign mislabeled \emph{cell phone} that the model rejects outright ($p_{\text{model}}\!\approx\!0$, $F_{\text{model}}$ at its $0.25$ cap), and progressively easier \emph{bench} and \emph{bird} instances. Subfigure~\subref{subfig:mech_confusion} shows a \emph{semantic confusion} (a train relabeled as the visually similar \emph{bus}, which is exclusive: the original label is replaced). Subfigures~\subref{subfig:mech_halluc_car}--\subref{subfig:mech_halluc_umbrella} show the two hallucination pathways, both additive: a \emph{co-occurrence} hallucination (\emph{car} inserted into a scene containing \emph{person} and \emph{tv}) and a \emph{model-driven} hallucination (\emph{umbrella} inserted because the predictive confidence model spuriously predicts it at confidence $0.66$). In all cases the injected label is genuinely absent from the ground truth.

\begin{table}[t]
\centering
\caption{Recorded parameters for the mechanism examples in Figure~\ref{fig:mechanism_examples} (L10, iteration~1).}
\label{tab:mechanism_examples}
\small
\begin{tabular}{l l l}
\toprule
\textbf{Mechanism / instance} & \textbf{Recorded parameters} & \textbf{Effect} \\
\midrule
Model-difficulty miss: cell phone & $F_{\text{model}}{=}0.25$, $p_{\text{model}}{\approx}0.00$ & label $p_{\text{miss}}{=}33\%$ \\
Model-difficulty miss: bench & $F_{\text{model}}{=}0.11$, $p_{\text{model}}{\approx}0.28$ & label $p_{\text{miss}}{=}22\%$ \\
Model-difficulty miss: bird & $F_{\text{model}}{=}0.16$, $p_{\text{model}}{\approx}0.18$ & label $p_{\text{miss}}{=}26\%$ \\
\midrule
Semantic confusion: train~$\rightarrow$~bus & sim${=}0.35$, $p_{\text{conf}}{=}0.35\%$ & train replaced by bus (exclusive) \\
Hallucination (co-occ.): $+$car & co-occ.\ factor${=}0.13$, $p_{\text{hall}}{=}0.06\%$ & car added, absent (additive) \\
Hallucination (model): $+$umbrella & model conf${=}0.66$, $p_{\text{hall}}{=}6.5\%$ & umbrella added, absent (additive) \\
\bottomrule
\end{tabular}
\end{table}

To make the additive structure of the miss model concrete, Table~\ref{tab:mechanism_factor_breakdown} decomposes the three predictive-confidence miss examples of Figure~\ref{fig:mechanism_examples} into their individual factor contributions. Each column shows how the base rate and the six weighted visual factors compose into the object-level miss probability (Eq.~\ref{eq:miss_obj}), which the class-level low-confidence term then lifts to the final label miss probability (Eq.~\ref{eq:miss}). The three instances share near-identical geometric and frequency contributions but differ in scene complexity, overlap, and---most sharply---the low-confidence term, which ranges from $0.11$ (bench, $\sigma_{M_t}{\approx}0.28$) up to its $0.25$ cap (cell phone, $\sigma_{M_t}{\approx}0$) and is the dominant driver of the label miss probability in every case.

\begin{table}[t]
\centering
\caption{Additive factor decomposition of the label miss probability for the three predictive-confidence miss examples in Figure~\ref{fig:mechanism_examples} (L10, iteration~1). Each row above the first rule is a weighted contribution $w_i f_i$ to the object-level miss probability $P_{\text{miss}}(o\mid x)$ (Eq.~\ref{eq:miss_obj}); the class-level low-confidence term $w_n\,[(\tau_n-\sigma_{M_t})/\tau_n]_+$ is then added to yield the label miss probability $P_{\text{miss}}(c\mid x)$ (Eq.~\ref{eq:miss}). Each class is present through a single instance here, so class-level aggregation reduces to that instance. Columns are additive up to rounding.}
\label{tab:mechanism_factor_breakdown}
\small
\begin{tabular}{l ccc}
\toprule
\textbf{Contribution} & \textbf{cell phone} & \textbf{bench} & \textbf{bird} \\
\midrule
Base rate $\gamma_m$                                       & 0.010 & 0.010 & 0.010 \\
Size $w_1 f_1$                                             & 0.015 & 0.015 & 0.015 \\
Distance $w_2 f_2$                                         & 0.016 & 0.007 & 0.014 \\
Frequency $w_3 f_3$                                        & 0.015 & 0.015 & 0.015 \\
Scene complexity $w_4 g_{\text{obj}}{+}w_5 g_{\text{cls}}$ & 0.025 & 0.042 & 0.042 \\
Overlap $w_6 f_5$                                          & 0.000 & 0.023 & 0.003 \\
Frame $w_7 f_6$                                            & 0.000 & 0.000 & 0.000 \\
\midrule
Object miss prob.\ $P_{\text{miss}}(o\mid x)$             & 0.081 & 0.112 & 0.099 \\
Low-confidence term $w_n[\cdot]_+$                        & 0.250 & 0.110 & 0.160 \\
\midrule
\textbf{Label miss prob.}\ $P_{\text{miss}}(c\mid x)$     & \textbf{0.331} & \textbf{0.222} & \textbf{0.259} \\
\bottomrule
\end{tabular}
\end{table}

\subsection{Error Mechanism Contributions}

\begin{table}[t]
\centering
\caption{Error-mechanism contributions by noise level (net injected errors, cumulative over all 11 iterations, before correction). Each entry is the mechanism's count and its share of that variant's total injected errors. Semantic confusion is a coupled slip that both removes a true label (a miss, MR) and inserts a wrong one (a hallucination, HR), so its share counts both slots. Column totals equal the injected errors underlying Sec.~\ref{app:correction}; for reference these split into HR/MR of $7{,}970/27{,}074$ (L10), $11{,}089/36{,}908$ (M10), and $15{,}673/48{,}979$ (H10).}
\label{tab:error_mechanism_breakdown}
\small\setlength{\tabcolsep}{4pt}
\begin{tabular}{l cc cc cc}
\toprule
& \multicolumn{2}{c}{\textbf{L10}} & \multicolumn{2}{c}{\textbf{M10}} & \multicolumn{2}{c}{\textbf{H10}} \\
\cmidrule(lr){2-3}\cmidrule(lr){4-5}\cmidrule(lr){6-7}
\textbf{Mechanism} & Count & \% & Count & \% & Count & \% \\
\midrule
Instance-dependent omission (miss)        & 26{,}342 & 75.2 & 35{,}436 & 73.8 & 46{,}255 & 71.5 \\
Semantic confusion (HR$+$MR)              & 1{,}457  & 4.2  & 2{,}921  & 6.1  & 5{,}367  & 8.3  \\
Contextual hallucination (co-occurrence)  & 1{,}162  & 3.3  & 2{,}683  & 5.6  & 3{,}595  & 5.6  \\
Predictive-confidence hallucination       & 6{,}083  & 17.4 & 6{,}957  & 14.5 & 9{,}435  & 14.6 \\
\midrule
Total injected errors                     & 35{,}044 & 100  & 47{,}997 & 100  & 64{,}652 & 100  \\
\bottomrule
\end{tabular}
\end{table}

The same ordering holds at every severity: instance-dependent omission is the dominant error ($71$--$75\%$ of injected labels), confirming that in the multi-label setting most annotation errors are missing labels rather than spurious or confused ones. The predictive-confidence pathway is the second-largest source ($15$--$17\%$) and by far the dominant \emph{false-positive} channel---high model confidence on absent classes drives many more hallucinations than the contextual co-occurrence term ($3$--$6\%$). Semantic confusion is the smallest contributor but its share grows fastest with severity (from $4.2\%$ at L10 to $8.3\%$ at H10), because the confusion strength $\kappa{=}\beta w_c/3$ increases both factors $\beta$ and $w_c$ together (Sec.~\ref{app:parameters}) and so scales super-linearly with the target rate. This distribution reflects realistic annotation, where attention and perception errors outweigh semantic knowledge gaps.

\subsection{Instance-Dependent Factor Distributions}

\begin{figure}[p]
\centering
\begin{minipage}{0.48\linewidth}
    \centering
    \includegraphics[width=\linewidth]{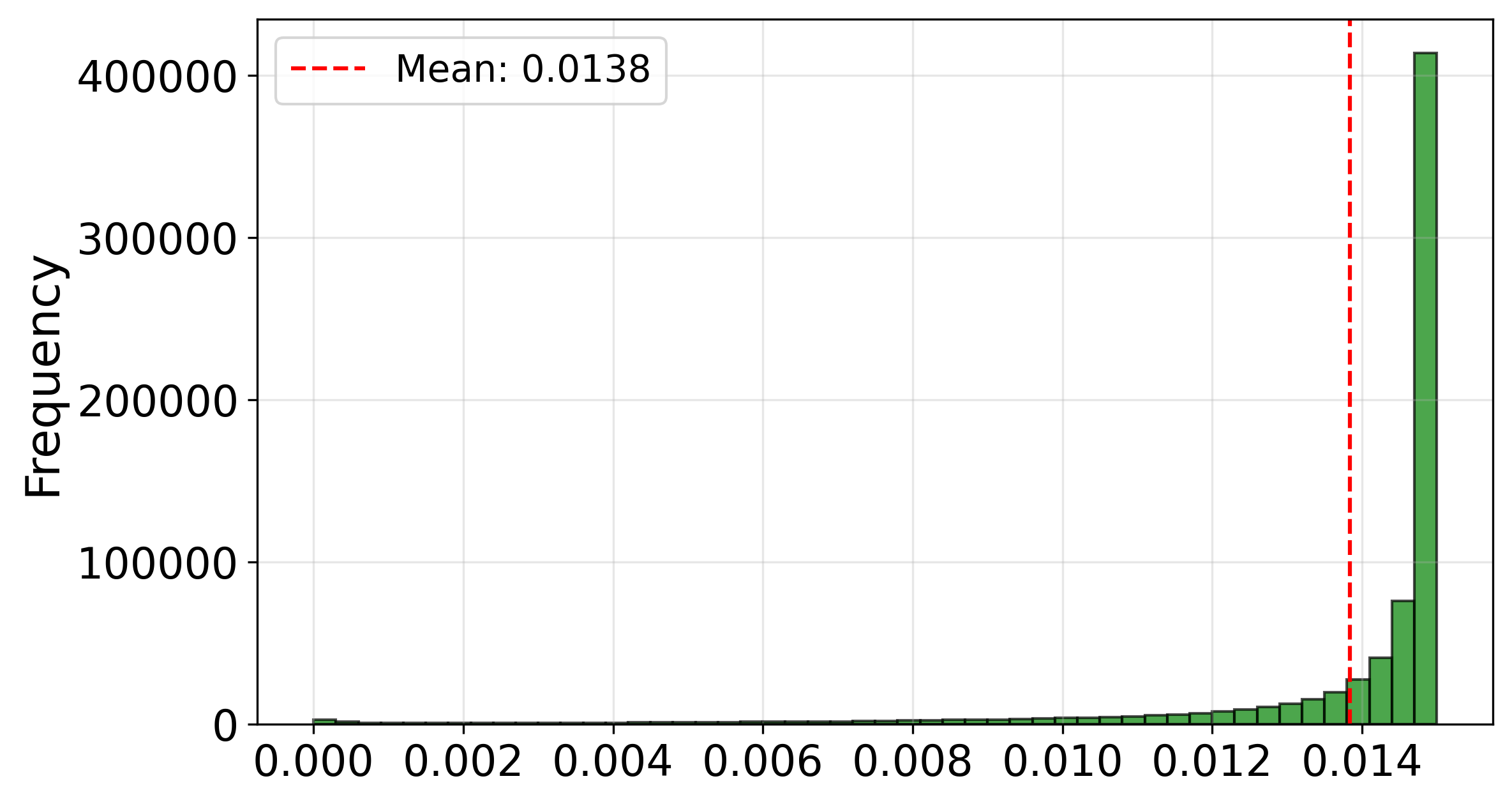}\\[0.1cm]
    \small{(a) Size factor}
\end{minipage}\hfill
\begin{minipage}{0.48\linewidth}
    \centering
    \includegraphics[width=\linewidth]{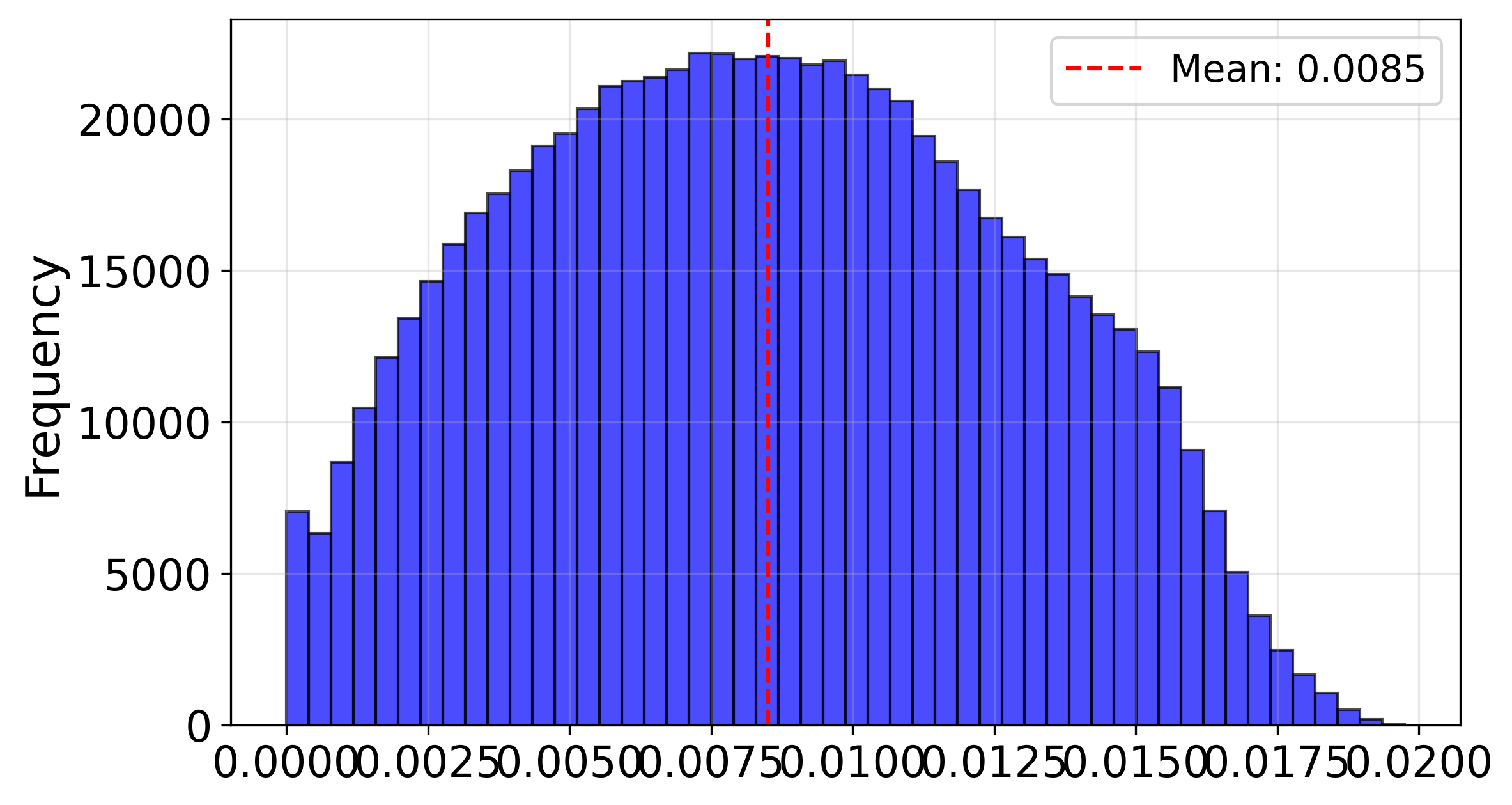}\\[0.1cm]
    \small{(b) Distance from center}
\end{minipage}

\vspace{0.1cm}

\begin{minipage}{0.48\linewidth}
    \centering
    \includegraphics[width=\linewidth]{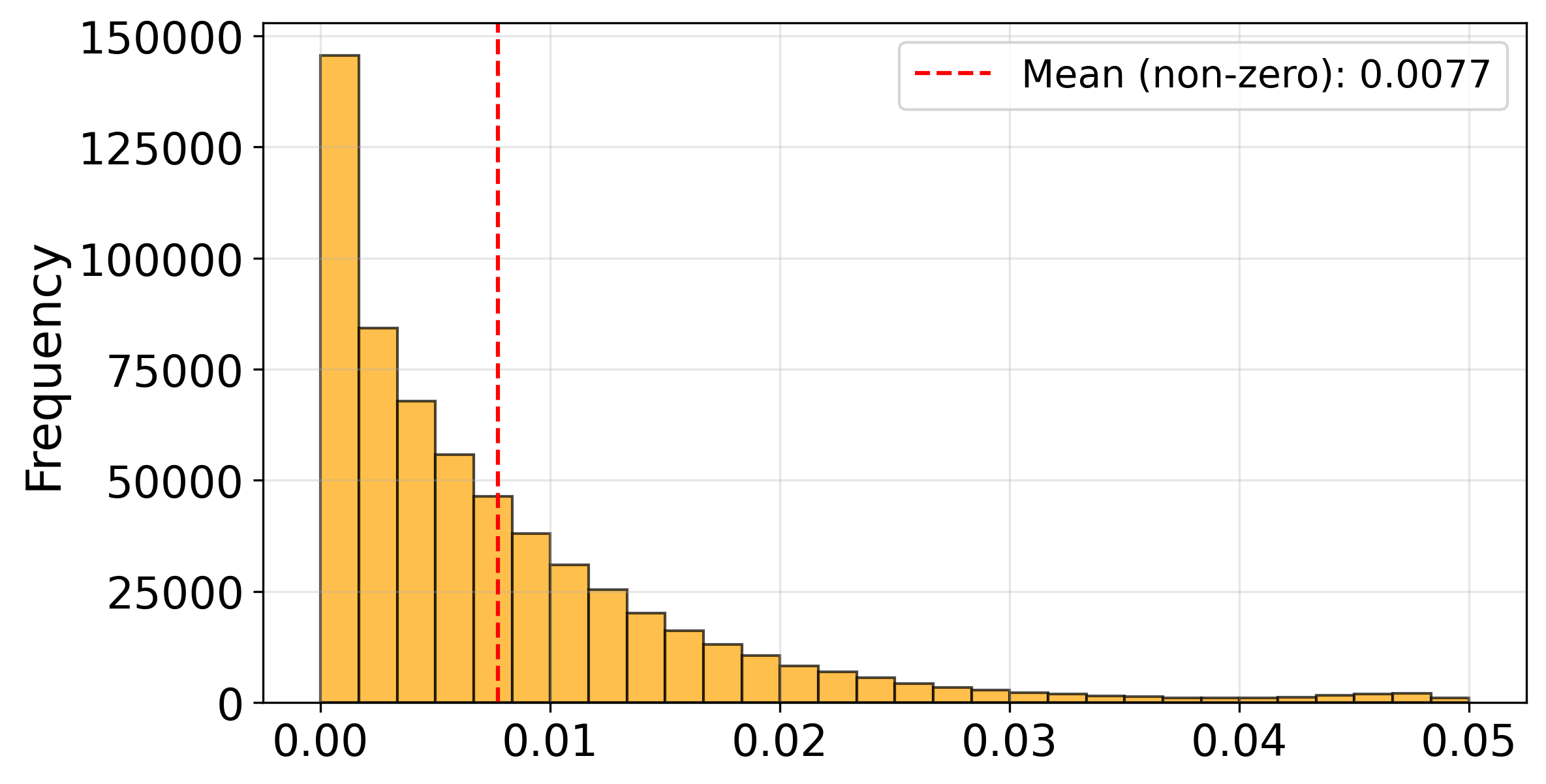}\\[0.1cm]
    \small{(c) Overlap/occlusion}
\end{minipage}\hfill
\begin{minipage}{0.48\linewidth}
    \centering
    \includegraphics[width=\linewidth]{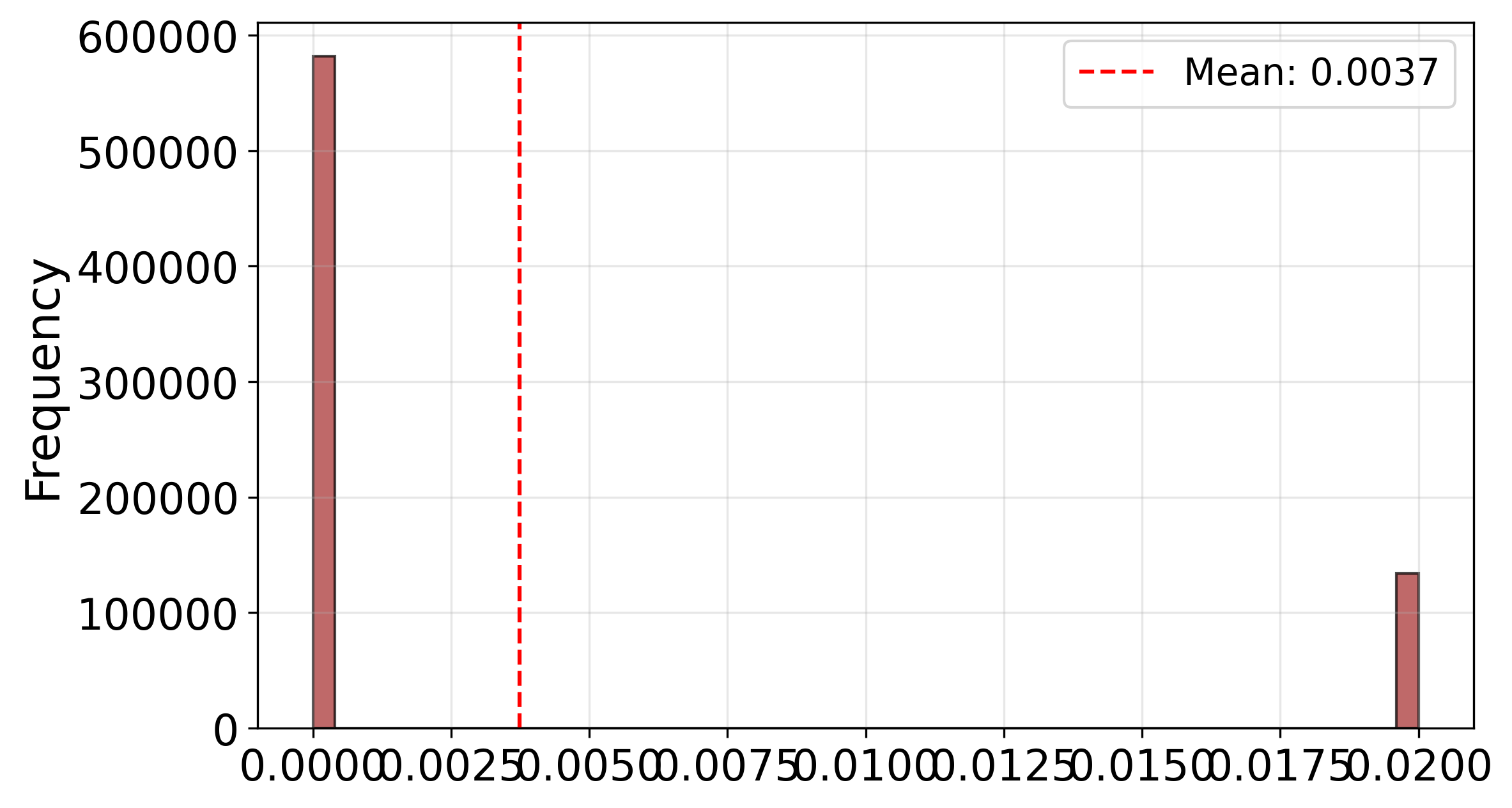}\\[0.1cm]
    \small{(d) Frame touching}
\end{minipage}

\vspace{0.1cm}

\begin{minipage}{0.48\linewidth}
    \centering
    \includegraphics[width=\linewidth]{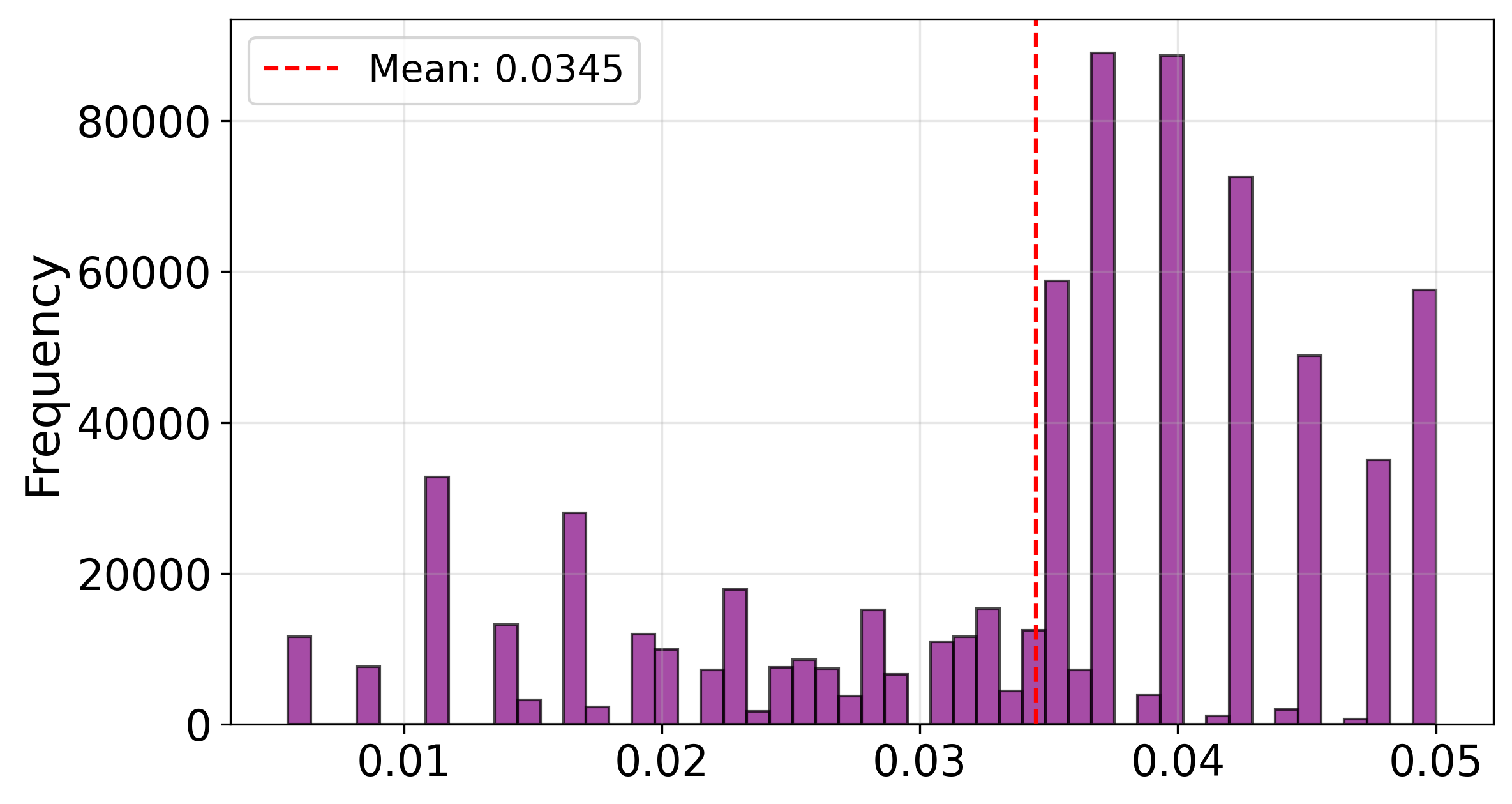}\\[0.1cm]
    \small{(e) Image complexity}
\end{minipage}\hfill
\begin{minipage}{0.48\linewidth}
    \centering
    \includegraphics[width=\linewidth]{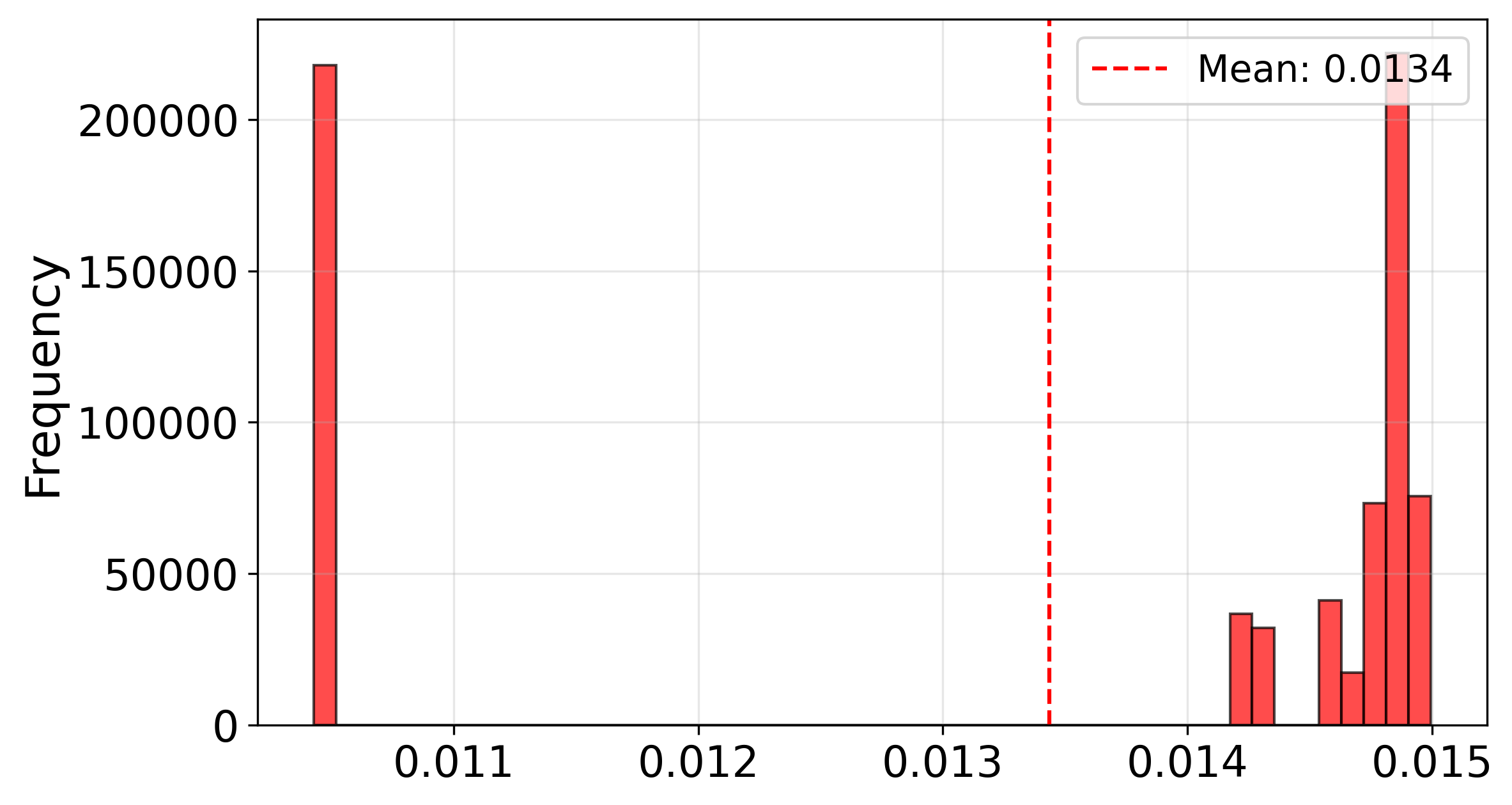}\\[0.1cm]
    \small{(f) Class frequency}
\end{minipage}

\vspace{0.1cm}

\begin{minipage}{0.48\linewidth}
    \centering
    \includegraphics[width=\linewidth]{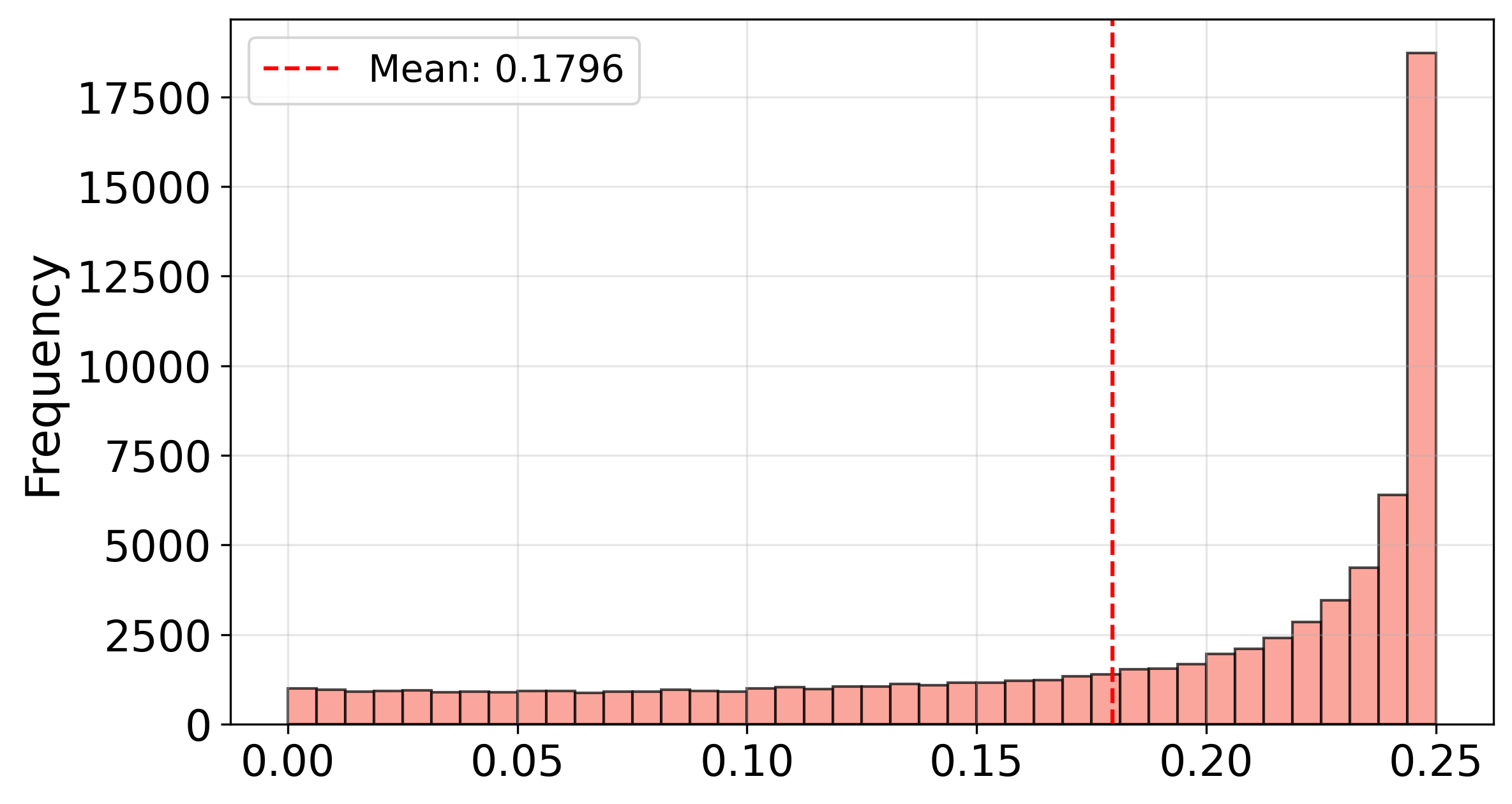}\\[0.1cm]
    \small{(g) Model-based difficulty factors}
\end{minipage}\hfill
\begin{minipage}{0.48\linewidth}
    \centering
    \includegraphics[width=\linewidth]{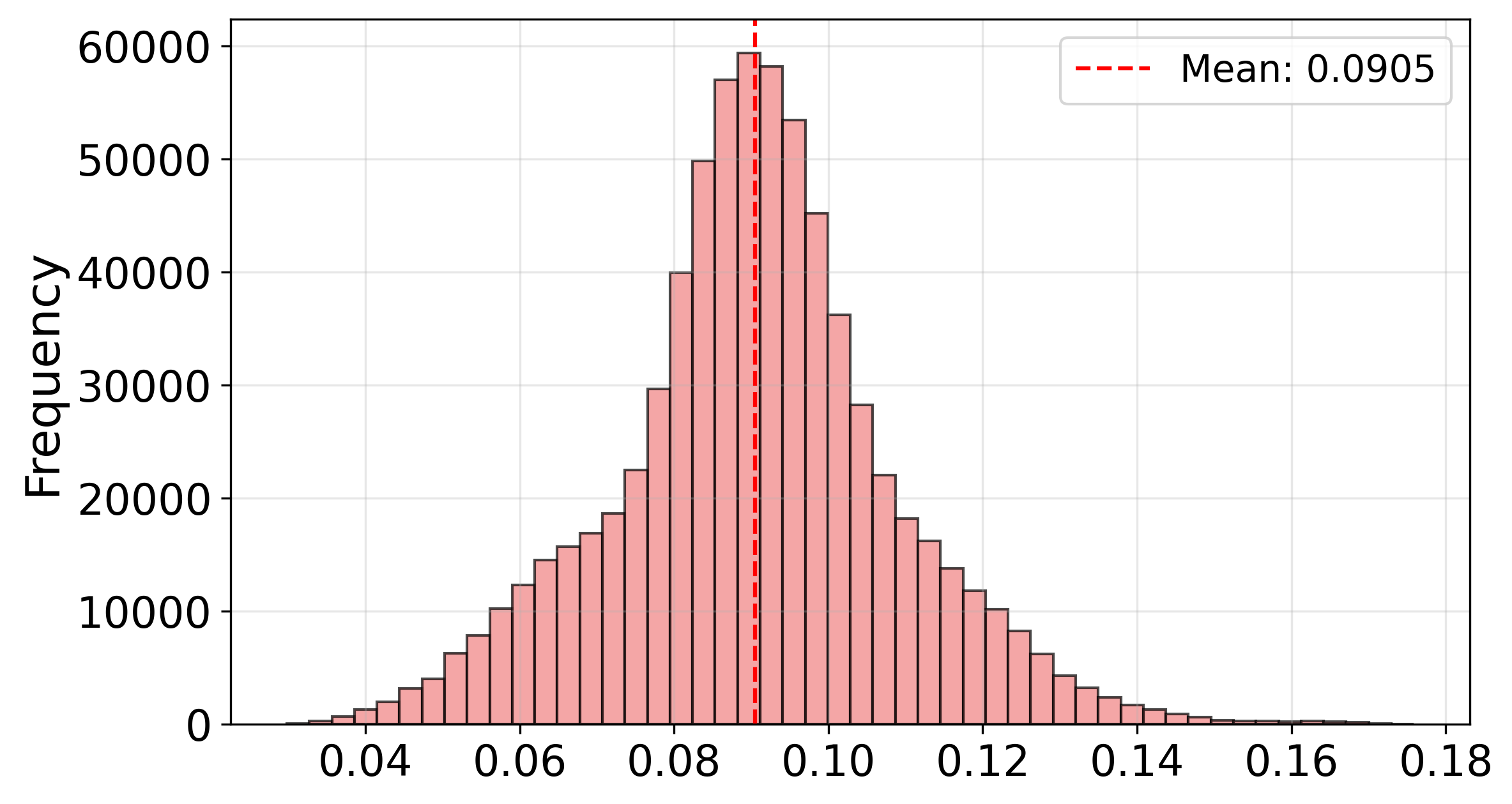}\\[0.1cm]
    \small{(h) Per-object miss probability}
\end{minipage}

\caption{Individual factor distributions contributing to instance-dependent miss probabilities (L10, cumulative across all iterations): (a-b) geometric factors, (c-d) spatial factors, (e-f) complexity and frequency, (g) model difficulty, (h) the resulting per-object miss probability after combining the instance factors.}
\label{fig:visual_factors_all_l10}
\end{figure}

Figure~\ref{fig:visual_factors_all_l10} shows the cumulative distributions of all factors contributing to instance-dependent miss probabilities (aggregated across all iterations) for the L10 variant. The M10 and H10 variants are nearly identical: the shared factor weights scale near-proportionally with the target noise level, so the per-factor shapes are preserved and only their magnitudes shift. We therefore report the per-factor breakdown once (L10) and instead compare the resulting aggregate miss probabilities across all three levels below.

\begin{figure}[t]
\centering
\begin{minipage}{0.32\linewidth}
    \centering
    \includegraphics[width=\linewidth]{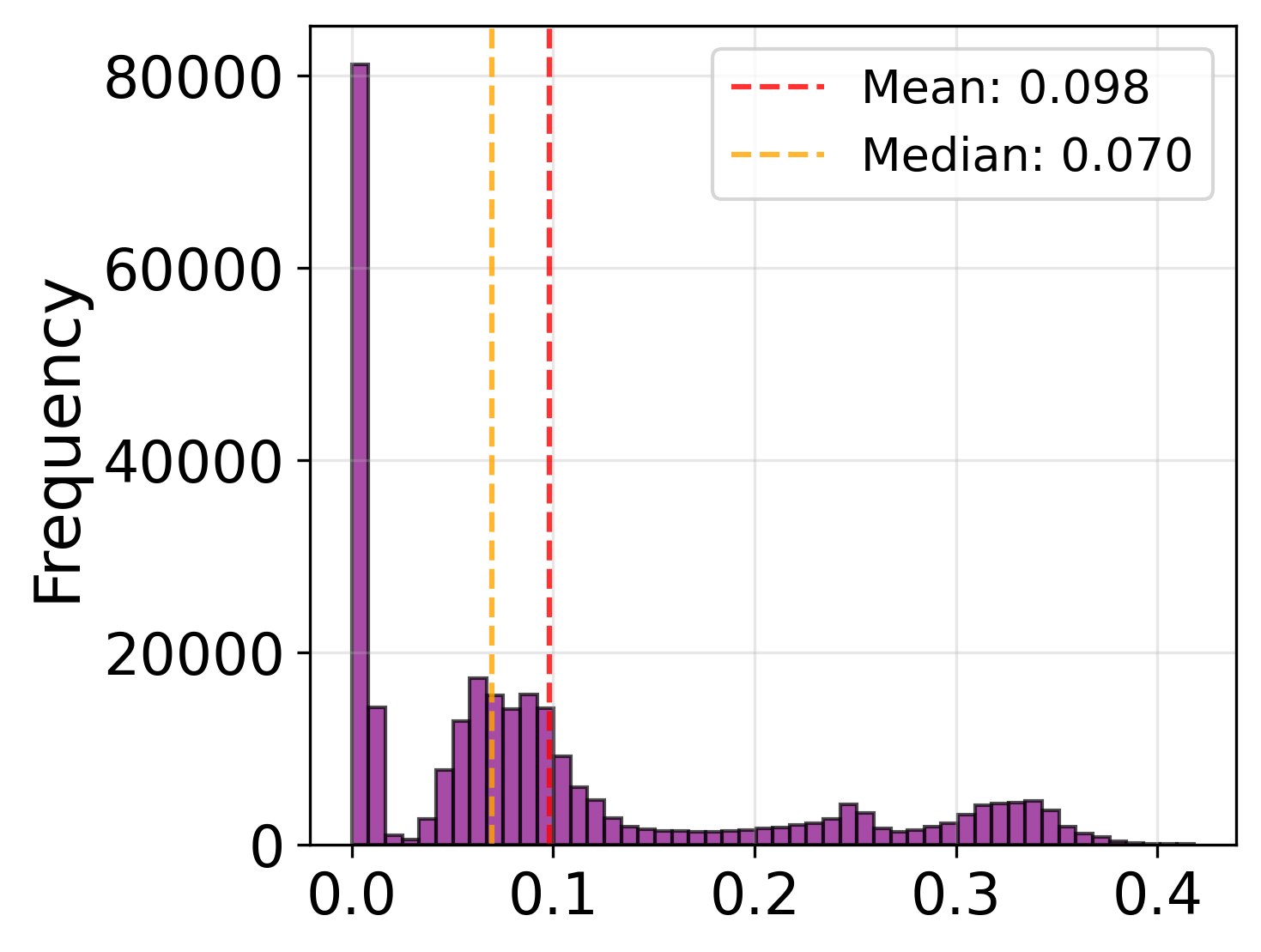}\\[0.1cm]
    \small{(a) L10}
\end{minipage}\hfill
\begin{minipage}{0.32\linewidth}
    \centering
    \includegraphics[width=\linewidth]{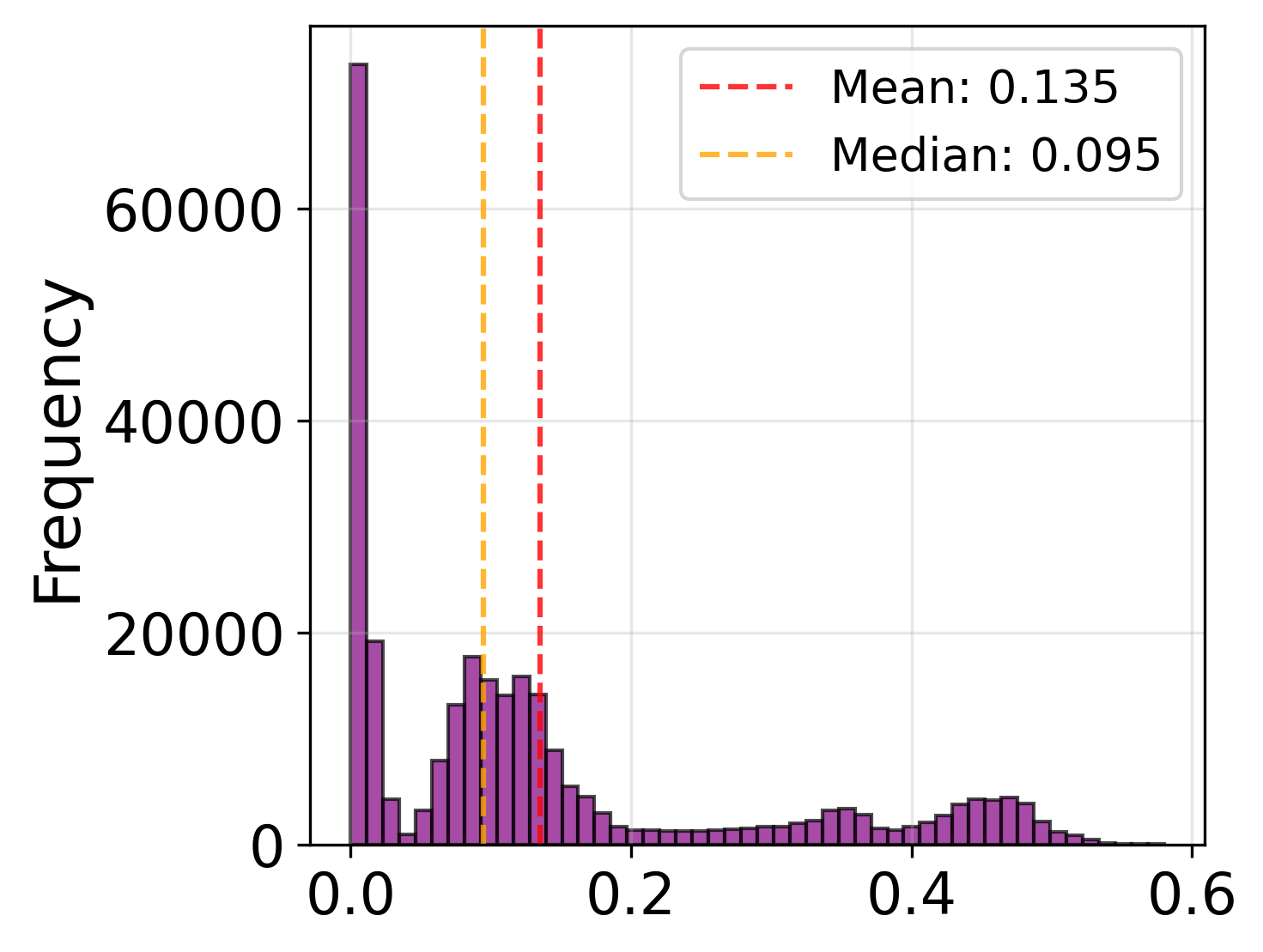}\\[0.1cm]
    \small{(b) M10}
\end{minipage}\hfill
\begin{minipage}{0.32\linewidth}
    \centering
    \includegraphics[width=\linewidth]{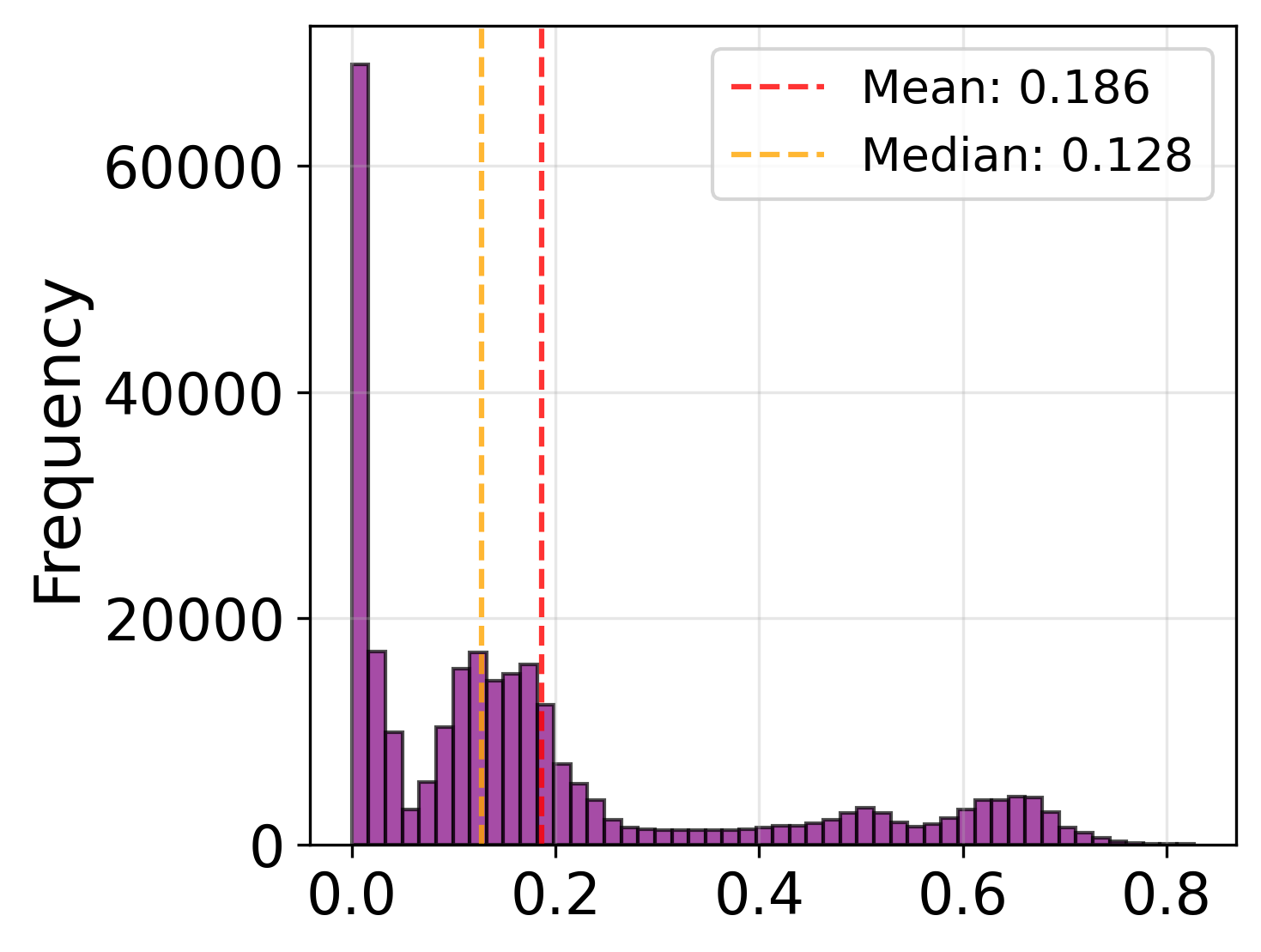}\\[0.1cm]
    \small{(c) H10}
\end{minipage}
\caption{Final label-level miss probability distributions (cumulative across all iterations) for the three noise levels. The distributions are near-identical in shape and differ mainly in scale; the dashed lines mark the mean and median.}
\label{fig:miss_prob_aggregated}
\end{figure}

\clearpage
\textbf{Aggregated Miss Probabilities.} Figure~\ref{fig:miss_prob_aggregated} compares the final label-level miss probability distributions across the three noise levels. The shapes are essentially identical---the same bimodal profile (a spike near zero from easy instances and a broad body from difficult ones)---and differ only in horizontal scale, as the shared factor weights are multiplied by the level-specific base rate. Only the mean shifts, from $0.10$ (L10) through $0.13$ (M10) to $0.19$ (H10).

\subsection{Confusion and Hallucination Mechanisms}

\begin{figure}[t]
\centering
\begin{minipage}{0.48\linewidth}
    \centering
    \includegraphics[width=\linewidth]{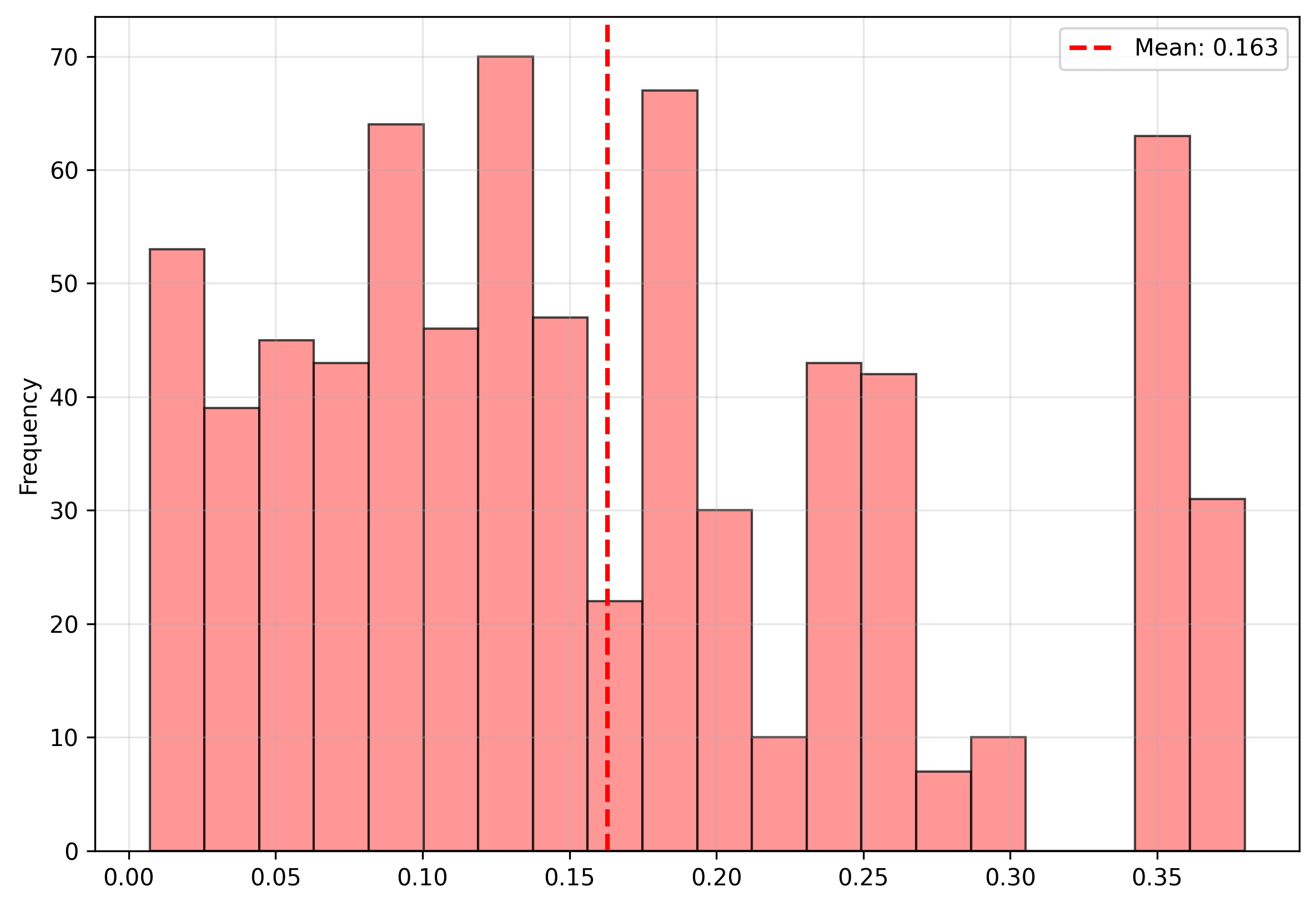}\\[0.2cm]
    \small{(a) Similarity of applied confusions}
\end{minipage}\hfill
\begin{minipage}{0.48\linewidth}
    \centering
    \includegraphics[width=\linewidth]{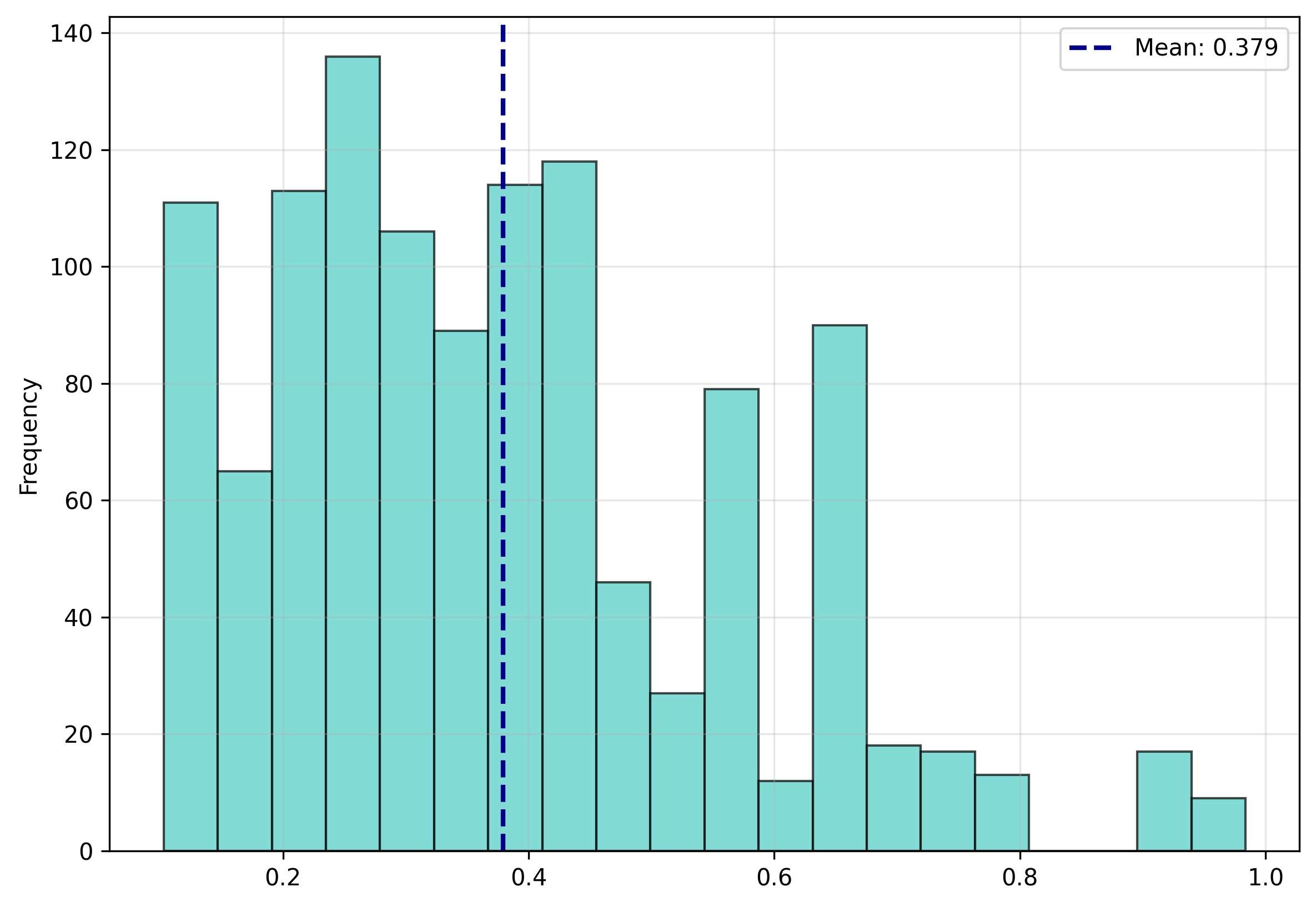}\\[0.2cm]
    \small{(b) Co-occurrence of applied hallucinations}
\end{minipage}

\vspace{0.2cm}

\begin{minipage}{0.48\linewidth}
    \centering
    \includegraphics[width=\linewidth]{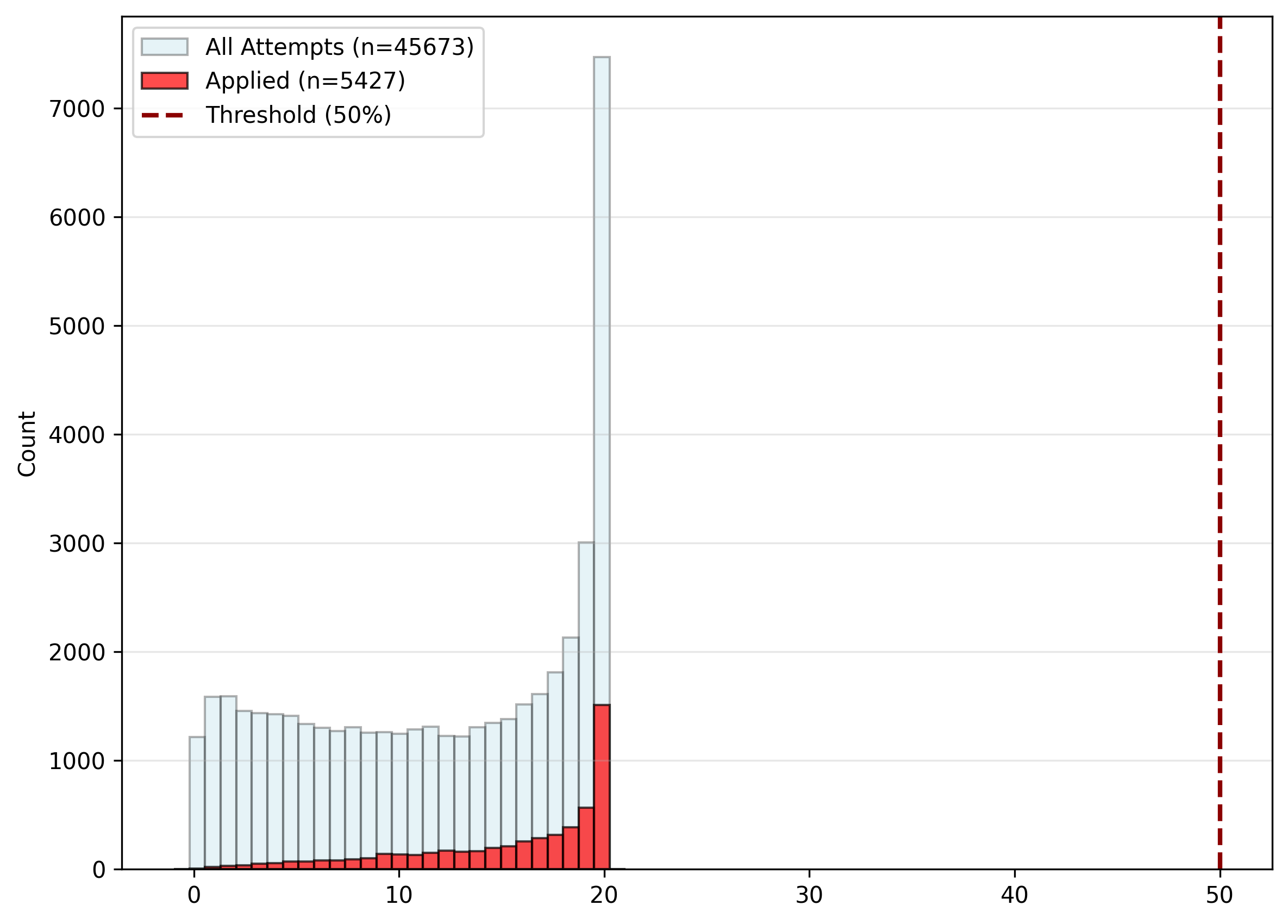}\\[0.2cm]
    \small{(c) Predictive-confidence FP: attempts vs.\ applied}
\end{minipage}\hfill
\begin{minipage}{0.48\linewidth}
    \centering
    \includegraphics[width=\linewidth]{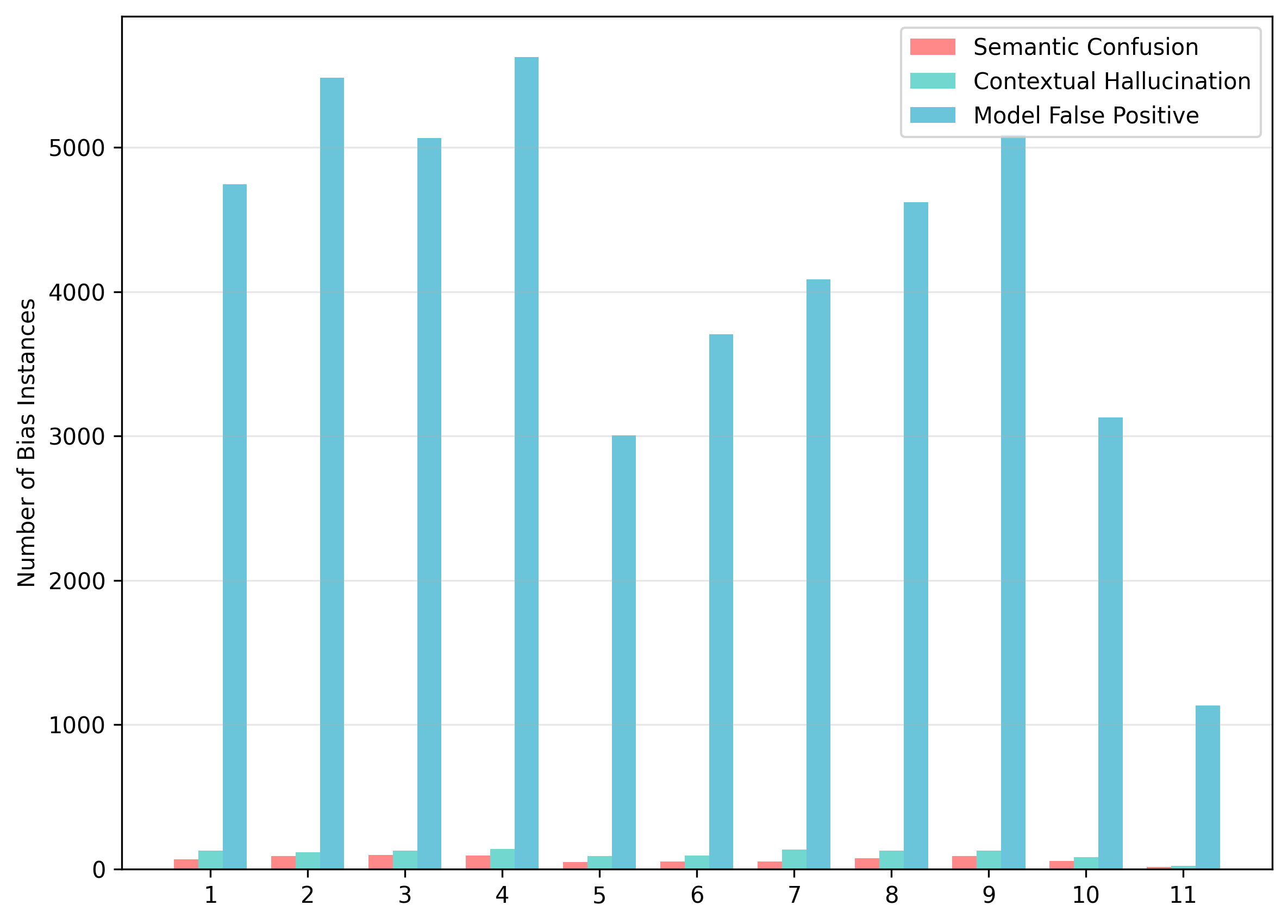}\\[0.2cm]
    \small{(d) Applied errors per iteration, by mechanism}
\end{minipage}

\vspace{0.2cm}

\begin{minipage}{0.6\linewidth}
    \centering
    \includegraphics[width=\linewidth]{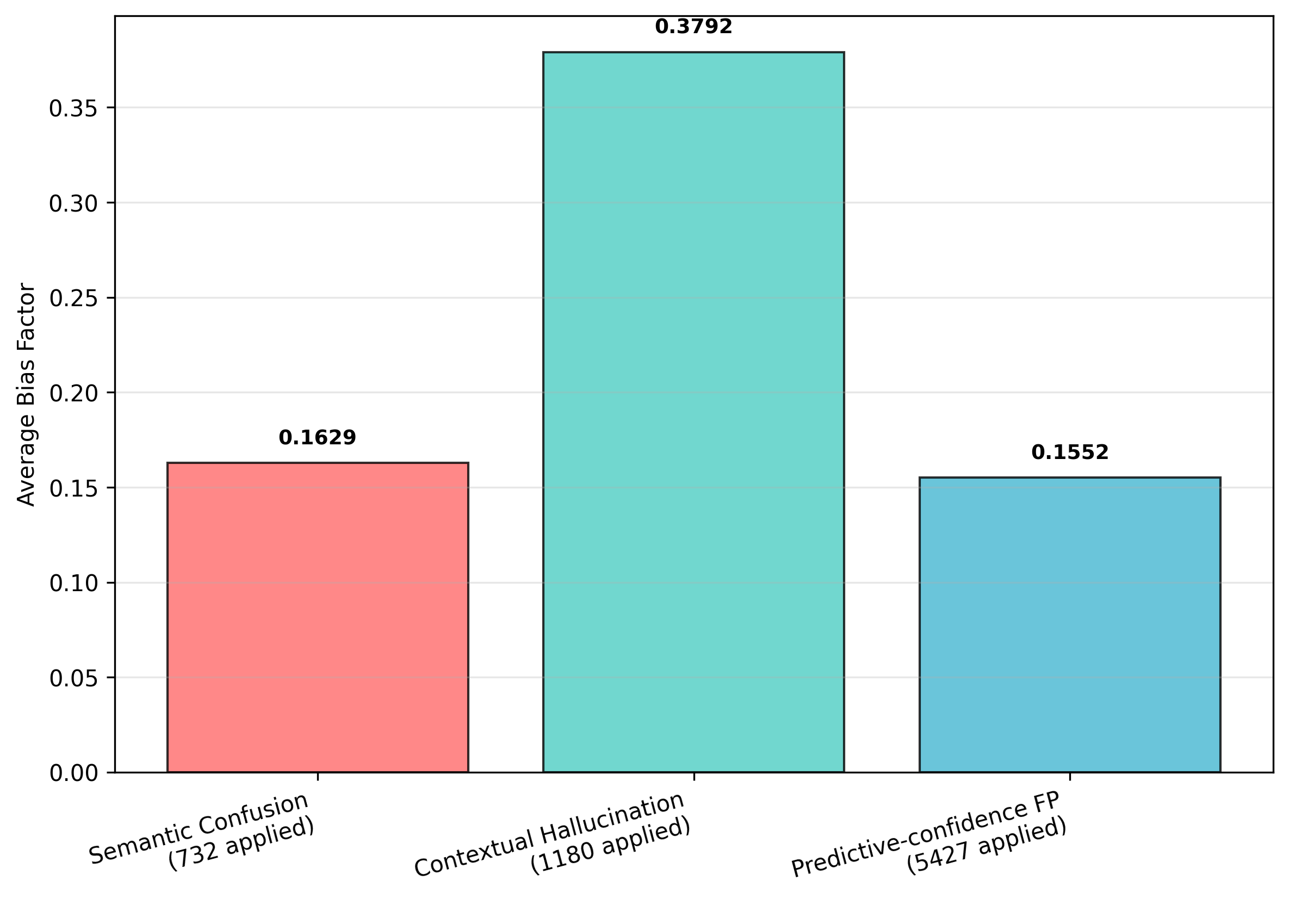}\\[0.2cm]
    \small{(e) Mean bias factor per mechanism}
\end{minipage}

\caption{Semantic confusion and hallucination mechanism patterns (L10; M10/H10 nearly identical in shape, differing mainly in scale).}
\label{fig:confusion_halluc_l10}
\end{figure}

Figure~\ref{fig:confusion_halluc_l10} shows the distributions and per-iteration evolution of the semantic confusion and the two hallucination pathways for the L10 variant. As with the instance-dependent factors, the M10 and H10 variants are nearly identical in shape and differ primarily in scale with the target noise severity, so we report the breakdown once. Hallucinations are injected through two additive pathways of Eq.~\ref{eq:hallucination}, shown separately here for diagnosis: \emph{contextual} co-occurrence false positives (weight $w_h$; panel~(b)) and \emph{predictive-confidence} false positives (the difficulty-model term $w_p$; panel~(c)); together they constitute the injected hallucination (false-positive) errors. Panels~(a),~(b),~(e) summarize only the \emph{applied} errors, whereas panel~(c) contrasts \emph{all} predictive-confidence attempts---the absent classes whose difficulty-model confidence exceeds $\tau_p$---with those actually applied; the probabilities pile up and are cut at ${\approx}20\%$ because this term saturates at its ceiling $w_p{=}0.2$ (L10) as the model confidence $\sigma_{M_t}\!\to\!1$.

\clearpage

\section{Confident-Learning Error Correction}
\label{app:correction_method}

This appendix specifies the correction step summarized in Section~\ref{sec:framework} (Phase~2). It adapts Confident Learning~\cite{northcutt2021confident} to the multi-label setting and adds a bounded, asymmetric review budget. We work over the $K=80$ COCO classes on the accumulated corpus of $n$ images at correction iteration $N$: $y_{ik}\in\{0,1\}$ is the assigned (noisy) label for image $i$ and class $k$, $g_{ik}$ the ground truth (used only by the oracle, never for flagging), $z_{ik}$ the model logit and $p_{ik}=\sigma(z_{ik})$ its predicted probability.

\subsection{Flagging Model and Early Learning}

At each iteration we train a \emph{fresh} short ResNetRS-50 (pretrained backbone, linear head) with the per-class binary cross-entropy loss
\begin{equation}
\mathcal{L}_{\mathrm{BCE}} = -\frac{1}{n_{\mathrm{tr}}K}\sum_{i,k}\big[y_{ik}\log p_{ik} + (1-y_{ik})\log(1-p_{ik})\big],
\end{equation}
using SGD (lr $0.01$, momentum $0.9$, weight decay $10^{-4}$). Confident Learning relies on \emph{early-learning} dynamics: a network first fits the broad, generalizable signal and only later memorizes label noise~\cite{liu2020early,arpit2017closer}. Overtraining inflates the per-class thresholds defined below and hides genuine errors, so the epoch count is sized adaptively from the training-set size via a fixed images-seen budget $B$,
\begin{equation}
E_N = \operatorname{clip}\!\Big(\operatorname{round}\!\big(B/n_{\mathrm{tr}}\big),\, E_{\min},\, E_{\max}\Big),
\end{equation}
with $B=100{,}000$, $E_{\min}=1$, $E_{\max}=5$; as the corpus grows, $E_N$ shrinks. The in-sample probabilities of this briefly trained model thus act as pseudo-out-of-sample confidences. We log the macro AUC-PR on train/val subsets each epoch to confirm the model stays in the early-learning regime.

\subsection{Per-Class Self-Confidence Thresholds}

Under sigmoid multi-label outputs the classes do not compete, so the softmax margin of classic Confident Learning and area-under-the-margin ranking~\cite{pleiss2020identifying} does not apply, and the assigned-label margin is blind to missing labels. We therefore treat each class as an independent binary problem. For class $k$ with labelled positives $\mathcal{P}_k=\{i:y_{ik}=1\}$, the self-confidence threshold is the model's mean probability over those positives:
\begin{equation}
t_k =
\begin{cases}
\dfrac{1}{|\mathcal{P}_k|}\displaystyle\sum_{i\in\mathcal{P}_k} p_{ik}, & |\mathcal{P}_k|>0,\\[2mm]
1, & |\mathcal{P}_k|=0 \quad(\text{flags nothing}).
\end{cases}
\end{equation}

\subsection{Candidate Errors and Suspiciousness}

With a symmetric guard band $m$ and a false-negative offset $\delta_{\mathrm{fn}}$, an entry is a candidate error when it lies on the wrong side of its class threshold:
\begin{align}
\mathrm{FN\text{-}cand}_{ik} &\iff y_{ik}=0 \,\wedge\, p_{ik} \ge t_k + m - \delta_{\mathrm{fn}},\\
\mathrm{FP\text{-}cand}_{ik} &\iff y_{ik}=1 \,\wedge\, p_{ik} < t_k - m.
\end{align}
The offset $\delta_{\mathrm{fn}}$ lowers the FN bar because missing labels are the harder, under-detected case: many sit just below $t_k$, so a symmetric rule never nominates them. Within each type we rank by suspiciousness, the signed distance past the (unshifted) threshold,
\begin{equation}
s_{ik} =
\begin{cases}
p_{ik} - t_k, & y_{ik}=0 \quad(\text{FN direction}),\\
t_k - p_{ik}, & y_{ik}=1 \quad(\text{FP direction}),
\end{cases}
\end{equation}
so higher $s_{ik}$ means more suspicious.

\subsection{Bounded, Asymmetric Review Budget}

A review budget caps the simulated human workload at a fraction $\rho$ of all $nK$ image--class positions. With candidate pool $C=|\mathrm{FN\text{-}cand}|+|\mathrm{FP\text{-}cand}|$,
\begin{equation}
b = \min\!\big(\lfloor \rho\,n\,K \rfloor,\; C\big),
\end{equation}
split between the two types with weights $w_{\mathrm{fn}}, w_{\mathrm{fp}}$,
\begin{equation}
\begin{aligned}
b_{\mathrm{fn}} &= \min\!\big(\lfloor w_{\mathrm{fn}} b\rfloor,\, |\mathrm{FN\text{-}cand}|\big),\\
b_{\mathrm{fp}} &= \min\!\big(\lfloor w_{\mathrm{fp}} b\rfloor,\, |\mathrm{FP\text{-}cand}|\big).
\end{aligned}
\end{equation}
Any unused budget spills over to the starved type (FN first, then FP), keeping the realized load near $b$. We then select the top-$b_{\mathrm{fn}}$ FN and top-$b_{\mathrm{fp}}$ FP candidates by $s_{ik}$ to form the flagged set $\mathcal{F}$. Weighting toward FN ($w_{\mathrm{fn}}>w_{\mathrm{fp}}$) prevents the more numerous spurious-label candidates from crowding out missing labels.

\subsection{Probabilistic Oracle Correction}

Only entries whose image has known ground truth are correctable, so we restrict $\mathcal{F}$ accordingly. Each flagged entry is reviewed and set to ground truth with a fixed oracle probability $q$, matching the probabilistic human review used throughout the simulation:
\begin{equation}
c_{ik} =
\begin{cases}
g_{ik}, & (i,k)\in\mathcal{F} \,\wedge\, u_{ik}<q,\quad u_{ik}\sim\mathcal{U}(0,1),\\
y_{ik}, & \text{otherwise}.
\end{cases}
\end{equation}
The corrected corpus becomes the previous corpus for iteration $N{+}1$; a fresh flagging model is trained every iteration, so early, high-noise data is repeatedly re-examined as the corpus grows and the flagger improves. Algorithm~\ref{alg:correction} summarizes one iteration and Table~\ref{tab:correction_params} lists the default parameters.

\begin{algorithm}[t]
\caption{Confident-learning correction (one iteration)}
\label{alg:correction}
\small
\begin{algorithmic}[1]
\State \textbf{Input:} noisy labels $Y$; oracle GT $G$; params $\rho, w_{\mathrm{fn}}, w_{\mathrm{fp}}, m, \delta_{\mathrm{fn}}, q, B, E_{\min}, E_{\max}$
\State $E \gets \operatorname{clip}(\operatorname{round}(B/n_{\mathrm{tr}}), E_{\min}, E_{\max})$
\State train short ResNetRS-50 (BCE, $E$ epochs); predict $p_{ik}=\sigma(z_{ik})$ over the full corpus
\State $t_k \gets \operatorname{mean}\{p_{ik} : y_{ik}=1\}$ \Comment{per-class self-confidence ($t_k{=}1$ if none)}
\State $\mathrm{FN}\text{-}c \gets \{y_{ik}{=}0,\, p_{ik}\!\ge\! t_k{+}m{-}\delta_{\mathrm{fn}}\}$;\ \ $\mathrm{FP}\text{-}c \gets \{y_{ik}{=}1,\, p_{ik}\!<\! t_k{-}m\}$
\State $b \gets \min(\lfloor\rho nK\rfloor,\ |\mathrm{FN}\text{-}c|{+}|\mathrm{FP}\text{-}c|)$; split $b_{\mathrm{fn}},b_{\mathrm{fp}}$ (spillover FN$\to$FP)
\State $\mathcal{F} \gets$ top-$b_{\mathrm{fn}}$ FN $\cup$ top-$b_{\mathrm{fp}}$ FP by suspiciousness $s_{ik}$
\ForAll{$(i,k)\in\mathcal{F}$ with GT available}
  \State $c_{ik} \gets g_{ik}$ with probability $q$, else $y_{ik}$
\EndFor
\State \textbf{Output:} corrected labels $C$
\end{algorithmic}
\end{algorithm}

\begin{table}[t]
\centering
\caption{Confident-learning correction parameters (defaults, shared across all variants).}
\label{tab:correction_params}
\footnotesize
\begin{tabular}{clc}
\toprule
\textbf{Symbol} & \textbf{Description} & \textbf{Value} \\
\midrule
\multicolumn{3}{l}{\textit{Flagging model}} \\
--- & Backbone (pretrained) & ResNetRS-50 \\
$B$ & Images-seen budget & 100{,}000 \\
$E_{\min}, E_{\max}$ & Epoch floor / cap & 1 / 5 \\
--- & SGD lr / momentum / wd & 0.01 / 0.9 / $10^{-4}$ \\
\midrule
\multicolumn{3}{l}{\textit{Flagging \& budget}} \\
$\rho$ & Review-budget fraction of $nK$ & 0.10 \\
$w_{\mathrm{fn}}$ & FN budget share & 0.6 \\
$w_{\mathrm{fp}}$ & FP budget share & 0.4 \\
$m$ & Guard band around $t_k$ & 0.0 \\
$\delta_{\mathrm{fn}}$ & FN threshold offset & 0.10 \\
\midrule
\multicolumn{3}{l}{\textit{Oracle}} \\
$q$ & Oracle correction probability & 0.80 \\
\bottomrule
\end{tabular}
\end{table}

\clearpage

\section{Error Correction Analysis}
\label{app:correction}

This appendix expands the correction results summarized in the main paper with complete per-iteration statistics for the three released structured-noise variants---L10, M10, and H10 (low, moderate, and high noise). For each variant we report three tables: the cumulative residual after correction (train/val/total positives, HR/MR counts, and error rate), the errors injected into each iteration's newly labeled batch before correction, and the cumulative before/after-correction reduction over the full corpus. The per-iteration, per-split \emph{image} counts are shared by all variants and are listed once in Sec.~\ref{app:image_counts}. Consistent with the main paper, the recursive correction loop lowers the cumulative corpus error rate from $12.5\%/16.2\%/22.6\%$ (L10/M10/H10) before any correction to $5.4\%/7.4\%/10.5\%$ after the final iteration, with the residual increasingly dominated by hard misses. Here ``before any correction'' is the iteration-1 incoming rate---the \emph{Total Before} count divided by the iteration-1 positives ($29{,}886$)---and ``after the final iteration'' is the iteration-11 \emph{Total After} count over the full-corpus positives ($285{,}966$); the per-iteration \emph{Total Before}/\emph{After} rows below give the complete trajectory in between. The correction parameters used throughout (review-budget fraction $\rho$, the FN/FP split, and oracle probability $q$) are those defined in Sec.~\ref{app:correction_method} (Table~\ref{tab:correction_params}).

\subsection{L10: 0.1 Initial Ratio, 1.0× Low Noise (11 iterations)}

\begin{table}[H]
\centering
\caption{L10 iteration summary: Cumulative errors after correction}
\label{tab:l10_summary_cumulative}
\footnotesize\setlength{\tabcolsep}{4pt}%
\begin{tabular}{@{}lccccccccccc@{}}
\toprule
& \multicolumn{11}{c}{\textbf{Iteration}} \\
\cmidrule(l){2-12}
\textbf{Metric} & \textbf{1} & \textbf{2} & \textbf{3} & \textbf{4} & \textbf{5} & \textbf{6} & \textbf{7} & \textbf{8} & \textbf{9} & \textbf{10} & \textbf{11} \\
\midrule
Train HR          & 243 & 386 & 499 & 535 & 507 & 540 & 627 & 708 & 776 & 779 & 701 \\
Train MR          & 1,735 & 3,082 & 4,239 & 5,579 & 6,094 & 6,935 & 8,052 & 9,347 & 10,966 & 11,754 & 11,618 \\
Train Pos.        & 23,912 & 50,080 & 74,992 & 102,069 & 117,325 & 136,179 & 157,502 & 181,722 & 209,055 & 225,095 & 228,786 \\
Train Error (\%)  & 8.27 & 6.92 & 6.32 & 5.99 & 5.63 & 5.49 & 5.51 & 5.53 & 5.62 & 5.57 & 5.38 \\
Val HR            & 44 & 79 & 103 & 140 & 135 & 151 & 155 & 188 & 194 & 189 & 175 \\
Val MR            & 460 & 759 & 1,075 & 1,409 & 1,524 & 1,784 & 2,057 & 2,335 & 2,766 & 2,932 & 2,869 \\
Val Pos.          & 5,974 & 12,451 & 18,754 & 25,556 & 29,340 & 34,098 & 39,495 & 45,456 & 52,285 & 56,273 & 57,180 \\
Val Error (\%)    & 8.44 & 6.73 & 6.28 & 6.06 & 5.65 & 5.67 & 5.60 & 5.55 & 5.66 & 5.55 & 5.32 \\
Total HR          & 287 & 465 & 602 & 675 & 642 & 691 & 782 & 896 & 970 & 968 & 876 \\
Total MR          & 2,195 & 3,841 & 5,314 & 6,988 & 7,618 & 8,719 & 10,109 & 11,682 & 13,732 & 14,686 & 14,487 \\
Total Pos.        & 29,886 & 62,531 & 93,746 & 127,625 & 146,665 & 170,277 & 196,997 & 227,178 & 261,340 & 281,368 & 285,966 \\
Total Error (\%)  & 8.30 & 6.89 & 6.31 & 6.00 & 5.63 & 5.53 & 5.53 & 5.54 & 5.63 & 5.56 & 5.37 \\
\bottomrule
\end{tabular}
\end{table}

\begin{table}[H]
\centering
\caption{L10: Errors introduced per iteration}
\label{tab:l10_errors_introduced}
\footnotesize\setlength{\tabcolsep}{4pt}%
\begin{tabular}{@{}lccccccccccc@{}}
\toprule
& \multicolumn{11}{c}{\textbf{Iteration}} \\
\cmidrule(l){2-12}
\textbf{Metric} & \textbf{1} & \textbf{2} & \textbf{3} & \textbf{4} & \textbf{5} & \textbf{6} & \textbf{7} & \textbf{8} & \textbf{9} & \textbf{10} & \textbf{11} \\
\midrule
Train HR  & 684 & 764 & 750 & 748 & 405 & 476 & 610 & 625 & 730 & 423 & 160 \\
Train MR  & 2,318 & 2,519 & 2,299 & 2,461 & 1,415 & 1,814 & 2,021 & 2,310 & 2,709 & 1,534 & 308 \\
Val HR    & 153 & 190 & 187 & 214 & 123 & 137 & 124 & 159 & 164 & 106 & 38 \\
Val MR    & 589 & 605 & 595 & 625 & 356 & 470 & 495 & 534 & 693 & 342 & 62 \\
Total HR  & 837 & 954 & 937 & 962 & 528 & 613 & 734 & 784 & 894 & 529 & 198 \\
Total MR  & 2,907 & 3,124 & 2,894 & 3,086 & 1,771 & 2,284 & 2,516 & 2,844 & 3,402 & 1,876 & 370 \\
HR (\%)   & 2.80 & 2.92 & 3.00 & 2.84 & 2.77 & 2.60 & 2.75 & 2.60 & 2.62 & 2.64 & 4.31 \\
MR (\%)   & 9.73 & 9.57 & 9.27 & 9.11 & 9.30 & 9.67 & 9.42 & 9.42 & 9.96 & 9.37 & 8.05 \\
\bottomrule
\end{tabular}
\end{table}

\begin{table}[H]
\centering
\caption{L10: Cumulative errors before and after correction (total corpus)}
\label{tab:l10_cumulative_correction}
\footnotesize\setlength{\tabcolsep}{4pt}%
\begin{tabular}{@{}lccccccccccc@{}}
\toprule
& \multicolumn{11}{c}{\textbf{Iteration}} \\
\cmidrule(l){2-12}
\textbf{Metric} & \textbf{1} & \textbf{2} & \textbf{3} & \textbf{4} & \textbf{5} & \textbf{6} & \textbf{7} & \textbf{8} & \textbf{9} & \textbf{10} & \textbf{11} \\
\midrule
HR Before     & 837 & 1,241 & 1,402 & 1,564 & 1,203 & 1,255 & 1,425 & 1,566 & 1,790 & 1,499 & 1,166 \\
MR Before     & 2,907 & 5,319 & 6,735 & 8,400 & 8,759 & 9,902 & 11,235 & 12,953 & 15,084 & 15,608 & 15,056 \\
HR After      & 287 & 465 & 602 & 675 & 642 & 691 & 782 & 896 & 970 & 968 & 876 \\
MR After      & 2,195 & 3,841 & 5,314 & 6,988 & 7,618 & 8,719 & 10,109 & 11,682 & 13,732 & 14,686 & 14,487 \\
Total Before  & 3,744 & 6,560 & 8,137 & 9,964 & 9,962 & 11,157 & 12,660 & 14,519 & 16,874 & 17,107 & 16,222 \\
Total After   & 2,482 & 4,306 & 5,916 & 7,663 & 8,260 & 9,410 & 10,891 & 12,578 & 14,702 & 15,654 & 15,363 \\
HR Red. (\%)  & 65.7 & 62.5 & 57.1 & 56.8 & 46.6 & 44.9 & 45.1 & 42.8 & 45.8 & 35.4 & 24.9 \\
MR Red. (\%)  & 24.5 & 27.8 & 21.1 & 16.8 & 13.0 & 11.9 & 10.0 & 9.8 & 9.0 & 5.9 & 3.8 \\
\bottomrule
\end{tabular}
\end{table}

\subsection{M10: 0.1 Initial Ratio, \textasciitilde 1.4× Moderate Noise (11 iterations)}

\begin{table}[H]
\centering
\caption{M10 iteration summary: Cumulative errors after correction}
\label{tab:m10_summary_cumulative}
\footnotesize\setlength{\tabcolsep}{4pt}%
\begin{tabular}{@{}lccccccccccc@{}}
\toprule
& \multicolumn{11}{c}{\textbf{Iteration}} \\
\cmidrule(l){2-12}
\textbf{Metric} & \textbf{1} & \textbf{2} & \textbf{3} & \textbf{4} & \textbf{5} & \textbf{6} & \textbf{7} & \textbf{8} & \textbf{9} & \textbf{10} & \textbf{11} \\
\midrule
Train HR          & 300 & 478 & 586 & 664 & 680 & 741 & 846 & 909 & 1,032 & 986 & 873 \\
Train MR          & 2,300 & 4,218 & 5,895 & 7,866 & 8,508 & 9,828 & 11,345 & 13,072 & 15,257 & 16,290 & 16,064 \\
Train Pos.        & 23,912 & 50,080 & 74,992 & 102,069 & 117,325 & 136,179 & 157,502 & 181,722 & 209,055 & 225,095 & 228,786 \\
Train Error (\%)  & 10.87 & 9.38 & 8.64 & 8.36 & 7.83 & 7.76 & 7.74 & 7.69 & 7.79 & 7.67 & 7.40 \\
Val HR            & 75 & 117 & 141 & 177 & 156 & 173 & 193 & 220 & 243 & 244 & 202 \\
Val MR            & 545 & 1,018 & 1,464 & 1,997 & 2,149 & 2,468 & 2,903 & 3,306 & 3,820 & 4,052 & 4,015 \\
Val Pos.          & 5,974 & 12,451 & 18,754 & 25,556 & 29,340 & 34,098 & 39,495 & 45,456 & 52,285 & 56,273 & 57,180 \\
Val Error (\%)    & 10.38 & 9.12 & 8.56 & 8.51 & 7.86 & 7.75 & 7.84 & 7.76 & 7.77 & 7.63 & 7.37 \\
Total HR          & 375 & 595 & 727 & 841 & 836 & 914 & 1,039 & 1,129 & 1,275 & 1,230 & 1,075 \\
Total MR          & 2,845 & 5,236 & 7,359 & 9,863 & 10,657 & 12,296 & 14,248 & 16,378 & 19,077 & 20,342 & 20,079 \\
Total Pos.        & 29,886 & 62,531 & 93,746 & 127,625 & 146,665 & 170,277 & 196,997 & 227,178 & 261,340 & 281,368 & 285,966 \\
Total Error (\%)  & 10.77 & 9.32 & 8.63 & 8.39 & 7.84 & 7.76 & 7.76 & 7.71 & 7.79 & 7.67 & 7.40 \\
\bottomrule
\end{tabular}
\end{table}

\begin{table}[H]
\centering
\caption{M10: Errors introduced per iteration}
\label{tab:m10_errors_introduced}
\footnotesize\setlength{\tabcolsep}{4pt}%
\begin{tabular}{@{}lccccccccccc@{}}
\toprule
& \multicolumn{11}{c}{\textbf{Iteration}} \\
\cmidrule(l){2-12}
\textbf{Metric} & \textbf{1} & \textbf{2} & \textbf{3} & \textbf{4} & \textbf{5} & \textbf{6} & \textbf{7} & \textbf{8} & \textbf{9} & \textbf{10} & \textbf{11} \\
\midrule
Train HR  & 890 & 1,063 & 996 & 1,054 & 642 & 721 & 800 & 922 & 1,030 & 600 & 202 \\
Train MR  & 2,998 & 3,504 & 3,104 & 3,466 & 1,989 & 2,506 & 2,750 & 3,092 & 3,654 & 2,046 & 427 \\
Val HR    & 222 & 279 & 235 & 274 & 143 & 167 & 179 & 221 & 249 & 159 & 41 \\
Val MR    & 729 & 855 & 809 & 911 & 480 & 614 & 755 & 755 & 865 & 494 & 105 \\
Total HR  & 1,112 & 1,342 & 1,231 & 1,328 & 785 & 888 & 979 & 1,143 & 1,279 & 759 & 243 \\
Total MR  & 3,727 & 4,359 & 3,913 & 4,377 & 2,469 & 3,120 & 3,505 & 3,847 & 4,519 & 2,540 & 532 \\
HR (\%)   & 3.72 & 4.11 & 3.94 & 3.92 & 4.12 & 3.76 & 3.66 & 3.79 & 3.74 & 3.79 & 5.28 \\
MR (\%)   & 12.47 & 13.35 & 12.54 & 12.92 & 12.97 & 13.21 & 13.12 & 12.75 & 13.23 & 12.68 & 11.57 \\
\bottomrule
\end{tabular}
\end{table}

\begin{table}[H]
\centering
\caption{M10: Cumulative errors before and after correction (total corpus)}
\label{tab:m10_cumulative_correction}
\footnotesize\setlength{\tabcolsep}{4pt}%
\begin{tabular}{@{}lccccccccccc@{}}
\toprule
& \multicolumn{11}{c}{\textbf{Iteration}} \\
\cmidrule(l){2-12}
\textbf{Metric} & \textbf{1} & \textbf{2} & \textbf{3} & \textbf{4} & \textbf{5} & \textbf{6} & \textbf{7} & \textbf{8} & \textbf{9} & \textbf{10} & \textbf{11} \\
\midrule
HR Before     & 1,112 & 1,717 & 1,826 & 2,055 & 1,626 & 1,724 & 1,893 & 2,182 & 2,408 & 2,034 & 1,473 \\
MR Before     & 3,727 & 7,204 & 9,149 & 11,736 & 12,332 & 13,777 & 15,801 & 18,095 & 20,897 & 21,617 & 20,874 \\
HR After      & 375 & 595 & 727 & 841 & 836 & 914 & 1,039 & 1,129 & 1,275 & 1,230 & 1,075 \\
MR After      & 2,845 & 5,236 & 7,359 & 9,863 & 10,657 & 12,296 & 14,248 & 16,378 & 19,077 & 20,342 & 20,079 \\
Total Before  & 4,839 & 8,921 & 10,975 & 13,791 & 13,958 & 15,501 & 17,694 & 20,277 & 23,305 & 23,651 & 22,347 \\
Total After   & 3,220 & 5,831 & 8,086 & 10,704 & 11,493 & 13,210 & 15,287 & 17,507 & 20,352 & 21,572 & 21,154 \\
HR Red. (\%)  & 66.3 & 65.3 & 60.2 & 59.1 & 48.6 & 47.0 & 45.1 & 48.3 & 47.1 & 39.5 & 27.0 \\
MR Red. (\%)  & 23.7 & 27.3 & 19.6 & 16.0 & 13.6 & 10.7 & 9.8 & 9.5 & 8.7 & 5.9 & 3.8 \\
\bottomrule
\end{tabular}
\end{table}

\subsection{H10: 0.1 Initial Ratio, \textasciitilde 2× High Noise (11 iterations)}

\begin{table}[H]
\centering
\caption{H10 iteration summary: Cumulative errors after correction}
\label{tab:h10_summary_cumulative}
\footnotesize\setlength{\tabcolsep}{4pt}%
\begin{tabular}{@{}lccccccccccc@{}}
\toprule
& \multicolumn{11}{c}{\textbf{Iteration}} \\
\cmidrule(l){2-12}
\textbf{Metric} & \textbf{1} & \textbf{2} & \textbf{3} & \textbf{4} & \textbf{5} & \textbf{6} & \textbf{7} & \textbf{8} & \textbf{9} & \textbf{10} & \textbf{11} \\
\midrule
Train HR          & 480 & 702 & 831 & 977 & 902 & 1,023 & 1,186 & 1,314 & 1,479 & 1,420 & 1,284 \\
Train MR          & 3,186 & 5,716 & 8,260 & 11,031 & 12,220 & 14,012 & 16,168 & 18,642 & 21,568 & 22,877 & 22,725 \\
Train Pos.        & 23,912 & 50,080 & 74,992 & 102,069 & 117,325 & 136,179 & 157,502 & 181,722 & 209,055 & 225,095 & 228,786 \\
Train Error (\%)  & 15.33 & 12.82 & 12.12 & 11.76 & 11.18 & 11.04 & 11.02 & 10.98 & 11.02 & 10.79 & 10.49 \\
Val HR            & 107 & 170 & 172 & 225 & 226 & 257 & 270 & 317 & 361 & 342 & 317 \\
Val MR            & 817 & 1,444 & 2,081 & 2,745 & 3,024 & 3,488 & 3,985 & 4,622 & 5,332 & 5,654 & 5,606 \\
Val Pos.          & 5,974 & 12,451 & 18,754 & 25,556 & 29,340 & 34,098 & 39,495 & 45,456 & 52,285 & 56,273 & 57,180 \\
Val Error (\%)    & 15.47 & 12.96 & 12.01 & 11.62 & 11.08 & 10.98 & 10.77 & 10.87 & 10.89 & 10.66 & 10.36 \\
Total HR          & 587 & 872 & 1,003 & 1,202 & 1,128 & 1,280 & 1,456 & 1,631 & 1,840 & 1,762 & 1,601 \\
Total MR          & 4,003 & 7,160 & 10,341 & 13,776 & 15,244 & 17,500 & 20,153 & 23,264 & 26,900 & 28,531 & 28,331 \\
Total Pos.        & 29,886 & 62,531 & 93,746 & 127,625 & 146,665 & 170,277 & 196,997 & 227,178 & 261,340 & 281,368 & 285,966 \\
Total Error (\%)  & 15.36 & 12.84 & 12.10 & 11.74 & 11.16 & 11.03 & 10.97 & 10.96 & 11.00 & 10.77 & 10.47 \\
\bottomrule
\end{tabular}
\end{table}

\begin{table}[H]
\centering
\caption{H10: Errors introduced per iteration}
\label{tab:h10_errors_introduced}
\footnotesize\setlength{\tabcolsep}{4pt}%
\begin{tabular}{@{}lccccccccccc@{}}
\toprule
& \multicolumn{11}{c}{\textbf{Iteration}} \\
\cmidrule(l){2-12}
\textbf{Metric} & \textbf{1} & \textbf{2} & \textbf{3} & \textbf{4} & \textbf{5} & \textbf{6} & \textbf{7} & \textbf{8} & \textbf{9} & \textbf{10} & \textbf{11} \\
\midrule
Train HR  & 1,359 & 1,493 & 1,310 & 1,461 & 790 & 1,029 & 1,174 & 1,244 & 1,483 & 862 & 293 \\
Train MR  & 4,044 & 4,420 & 4,275 & 4,549 & 2,710 & 3,351 & 3,689 & 4,188 & 4,677 & 2,725 & 595 \\
Val HR    & 323 & 413 & 341 & 367 & 215 & 282 & 265 & 330 & 373 & 190 & 76 \\
Val MR    & 1,035 & 1,094 & 1,060 & 1,157 & 628 & 870 & 926 & 1,030 & 1,154 & 665 & 137 \\
Total HR  & 1,682 & 1,906 & 1,651 & 1,828 & 1,005 & 1,311 & 1,439 & 1,574 & 1,856 & 1,052 & 369 \\
Total MR  & 5,079 & 5,514 & 5,335 & 5,706 & 3,338 & 4,221 & 4,615 & 5,218 & 5,831 & 3,390 & 732 \\
HR (\%)   & 5.63 & 5.84 & 5.29 & 5.40 & 5.28 & 5.55 & 5.39 & 5.22 & 5.43 & 5.25 & 8.03 \\
MR (\%)   & 16.99 & 16.89 & 17.09 & 16.84 & 17.53 & 17.88 & 17.27 & 17.29 & 17.07 & 16.93 & 15.92 \\
\bottomrule
\end{tabular}
\end{table}

\begin{table}[H]
\centering
\caption{H10: Cumulative errors before and after correction (total corpus)}
\label{tab:h10_cumulative_correction}
\footnotesize\setlength{\tabcolsep}{4pt}%
\begin{tabular}{@{}lccccccccccc@{}}
\toprule
& \multicolumn{11}{c}{\textbf{Iteration}} \\
\cmidrule(l){2-12}
\textbf{Metric} & \textbf{1} & \textbf{2} & \textbf{3} & \textbf{4} & \textbf{5} & \textbf{6} & \textbf{7} & \textbf{8} & \textbf{9} & \textbf{10} & \textbf{11} \\
\midrule
HR Before     & 1,682 & 2,493 & 2,523 & 2,831 & 2,207 & 2,439 & 2,719 & 3,030 & 3,487 & 2,892 & 2,131 \\
MR Before     & 5,079 & 9,517 & 12,495 & 16,047 & 17,114 & 19,465 & 22,115 & 25,371 & 29,095 & 30,290 & 29,263 \\
HR After      & 587 & 872 & 1,003 & 1,202 & 1,128 & 1,280 & 1,456 & 1,631 & 1,840 & 1,762 & 1,601 \\
MR After      & 4,003 & 7,160 & 10,341 & 13,776 & 15,244 & 17,500 & 20,153 & 23,264 & 26,900 & 28,531 & 28,331 \\
Total Before  & 6,761 & 12,010 & 15,018 & 18,878 & 19,321 & 21,904 & 24,834 & 28,401 & 32,582 & 33,182 & 31,394 \\
Total After   & 4,590 & 8,032 & 11,344 & 14,978 & 16,372 & 18,780 & 21,609 & 24,895 & 28,740 & 30,293 & 29,932 \\
HR Red. (\%)  & 65.1 & 65.0 & 60.2 & 57.5 & 48.9 & 47.5 & 46.5 & 46.2 & 47.2 & 39.1 & 24.9 \\
MR Red. (\%)  & 21.2 & 24.8 & 17.2 & 14.2 & 10.9 & 10.1 & 8.9 & 8.3 & 7.5 & 5.8 & 3.2 \\
\bottomrule
\end{tabular}
\end{table}

\clearpage

\subsection{Correction Methodology}

The correction step flags likely errors with a confident-learning criterion~\cite{northcutt2021confident} adapted to the multi-label setting and applies probabilistic oracle review; see Sec.~\ref{app:correction_method} for the complete formulation, algorithm, and parameters.

\subsection{Correction Effectiveness Visualization}

\begin{figure}[t]
\centering
\begin{minipage}{0.48\linewidth}
    \centering
    \includegraphics[width=\linewidth]{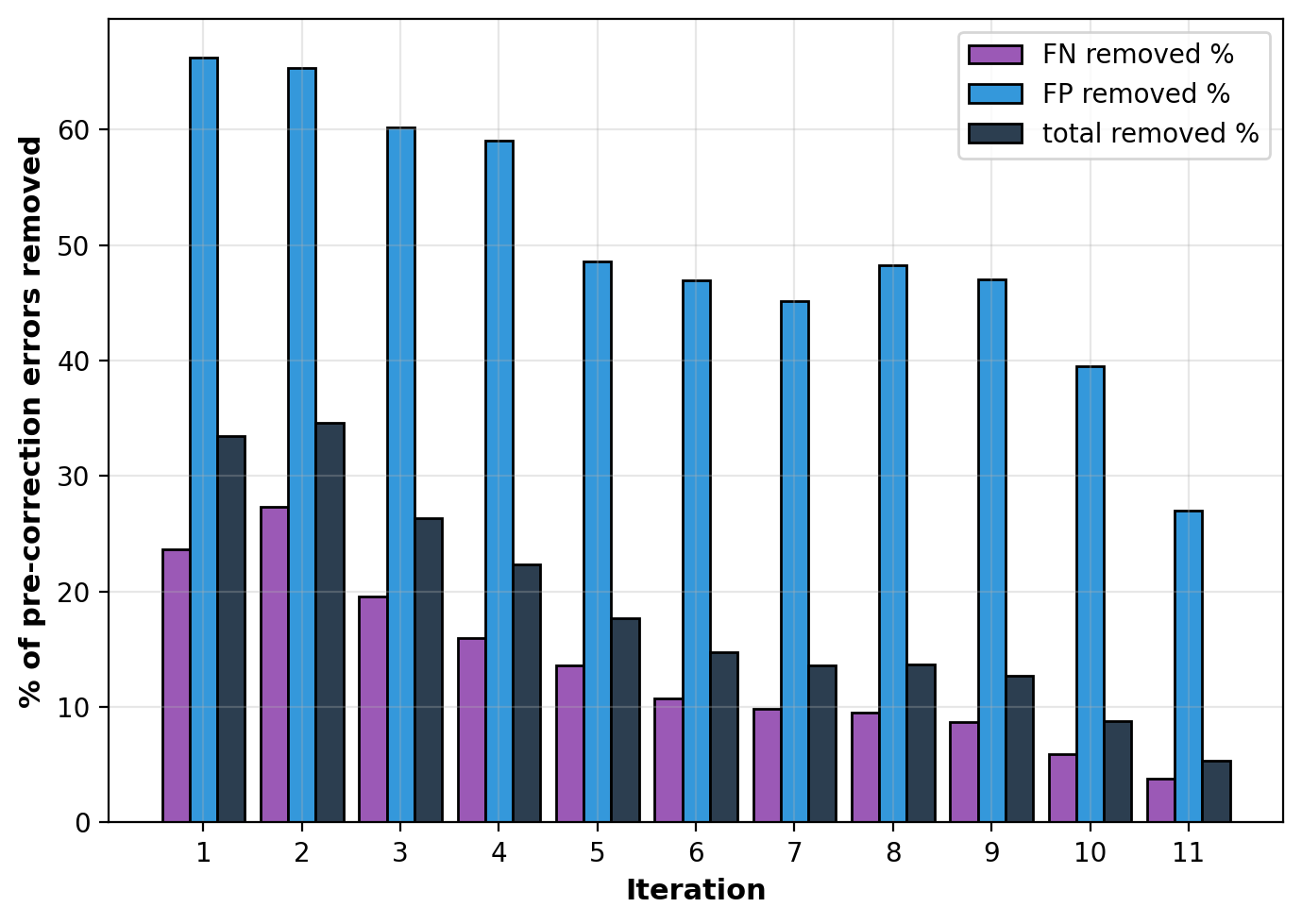}
\end{minipage}\hfill
\begin{minipage}{0.48\linewidth}
    \centering
    \includegraphics[width=\linewidth]{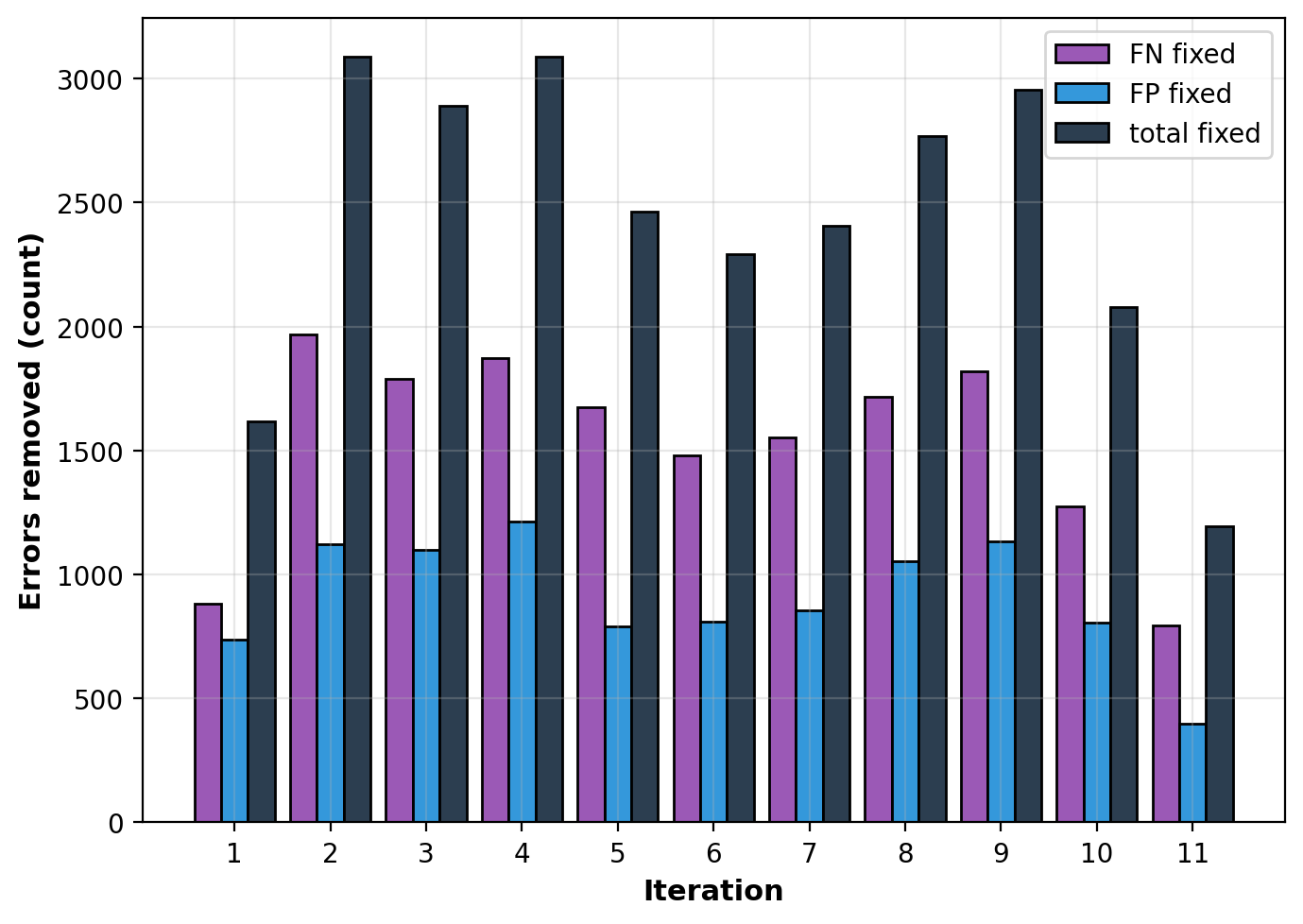}
\end{minipage}
\caption{Correction effectiveness: percentage and absolute reductions (M10)}
\label{fig:correction_reductions}
\end{figure}

\begin{figure}[t]
\centering
\begin{minipage}{0.48\linewidth}
    \centering
    \includegraphics[width=\linewidth]{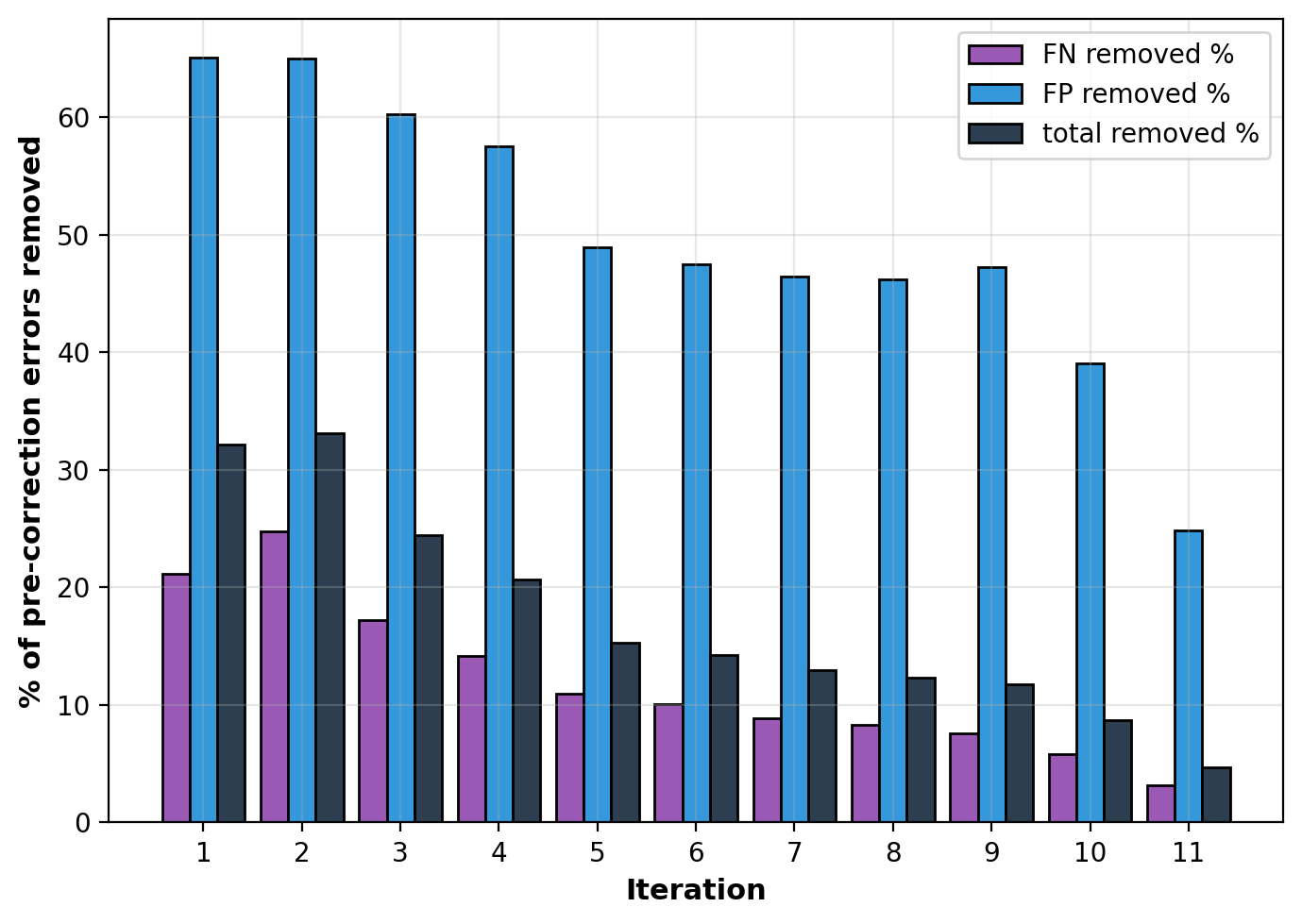}
\end{minipage}\hfill
\begin{minipage}{0.48\linewidth}
    \centering
    \includegraphics[width=\linewidth]{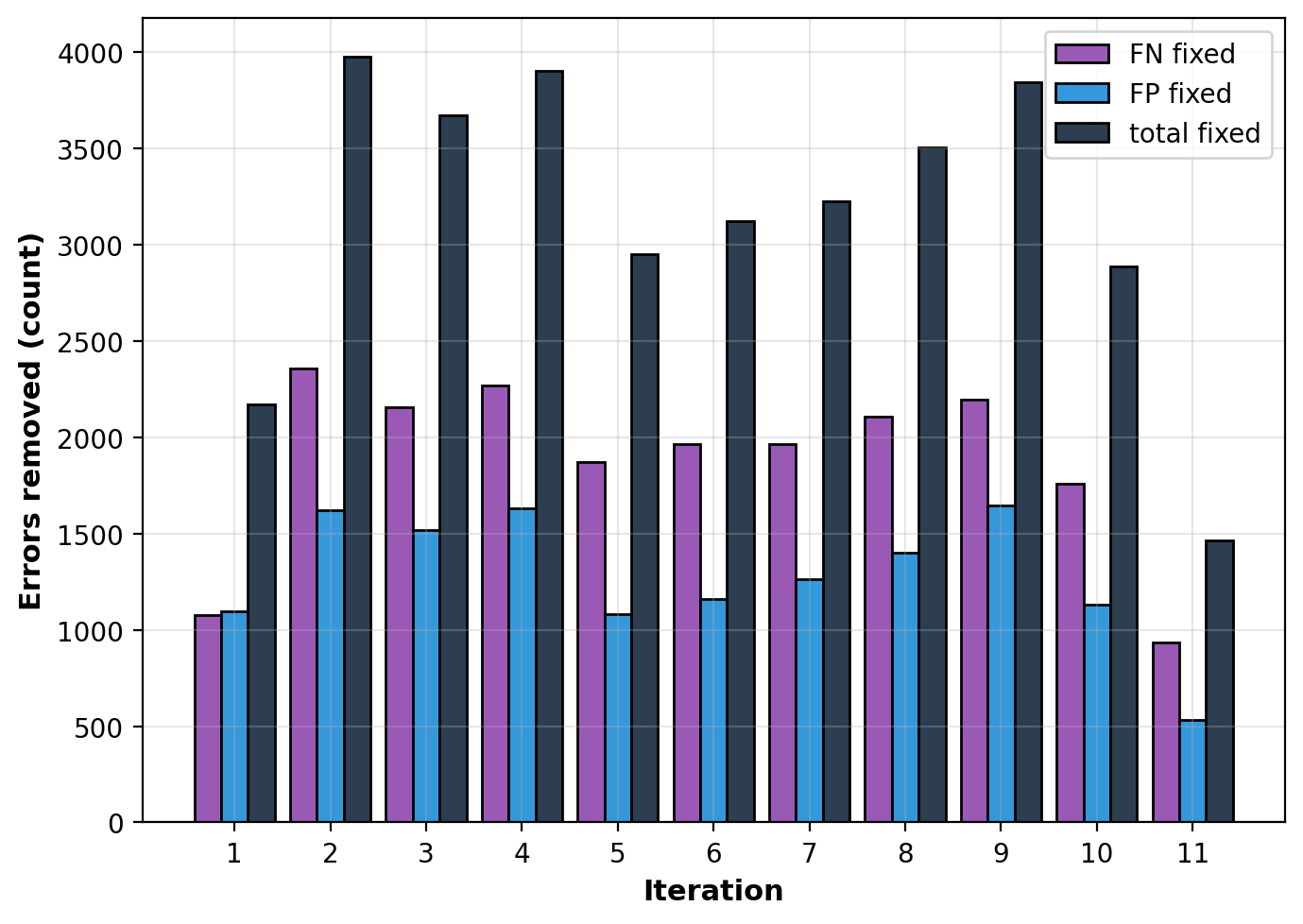}
\end{minipage}
\caption{Correction effectiveness: percentage and absolute reductions (H10)}
\label{fig:correction_reductions_h10}
\end{figure}

Figures~\ref{fig:correction_reductions} and~\ref{fig:correction_reductions_h10} show the percentage and absolute reductions achieved through correction for the M10 and H10 variants, respectively.

\subsection{Error Rate Evolution Across All Variants}

\begin{figure}[t]
    \centering
\begin{minipage}{0.32\linewidth}
    \centering
    \includegraphics[width=\linewidth]{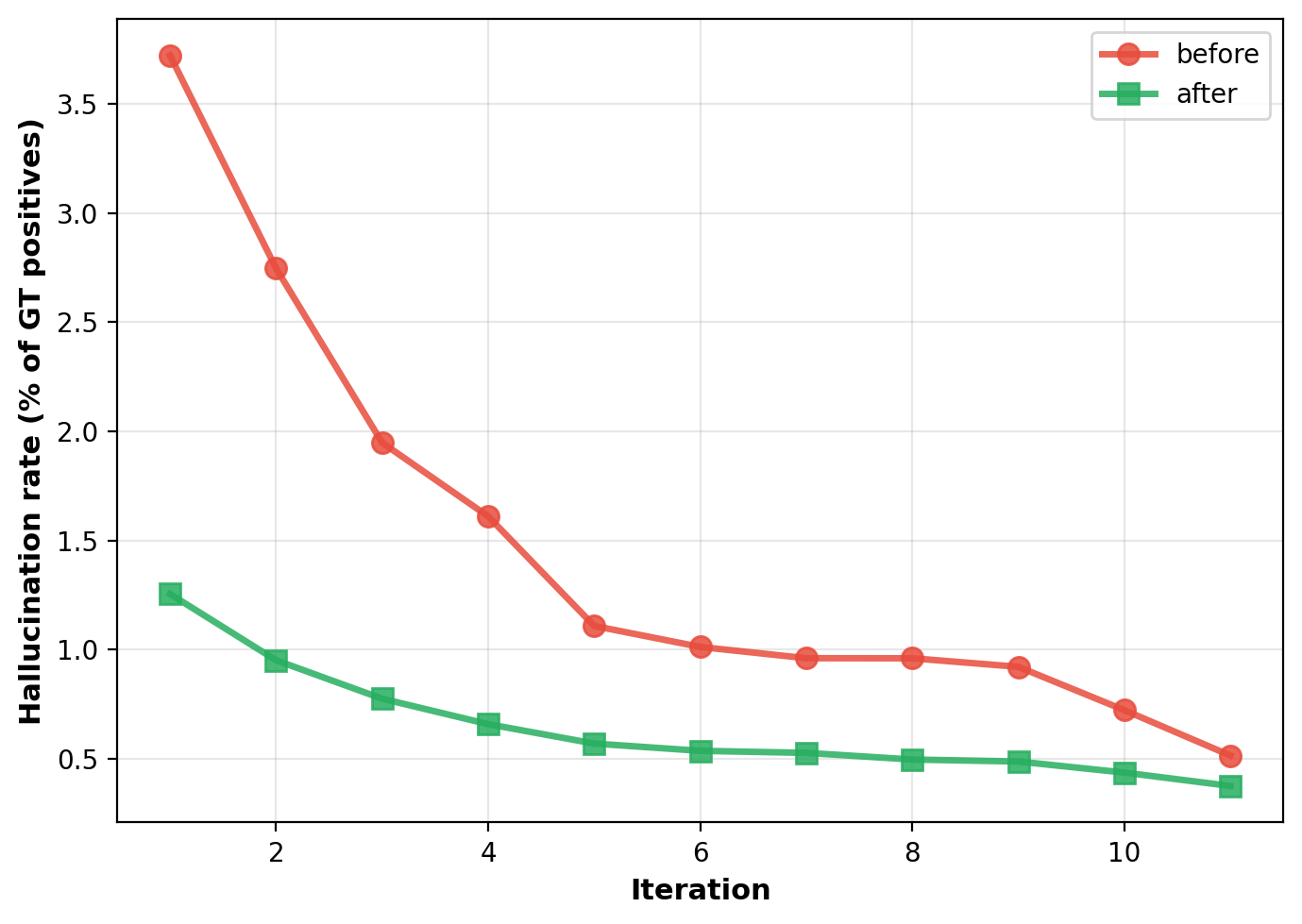}
\end{minipage}\hfill
\begin{minipage}{0.32\linewidth}
    \centering
    \includegraphics[width=\linewidth]{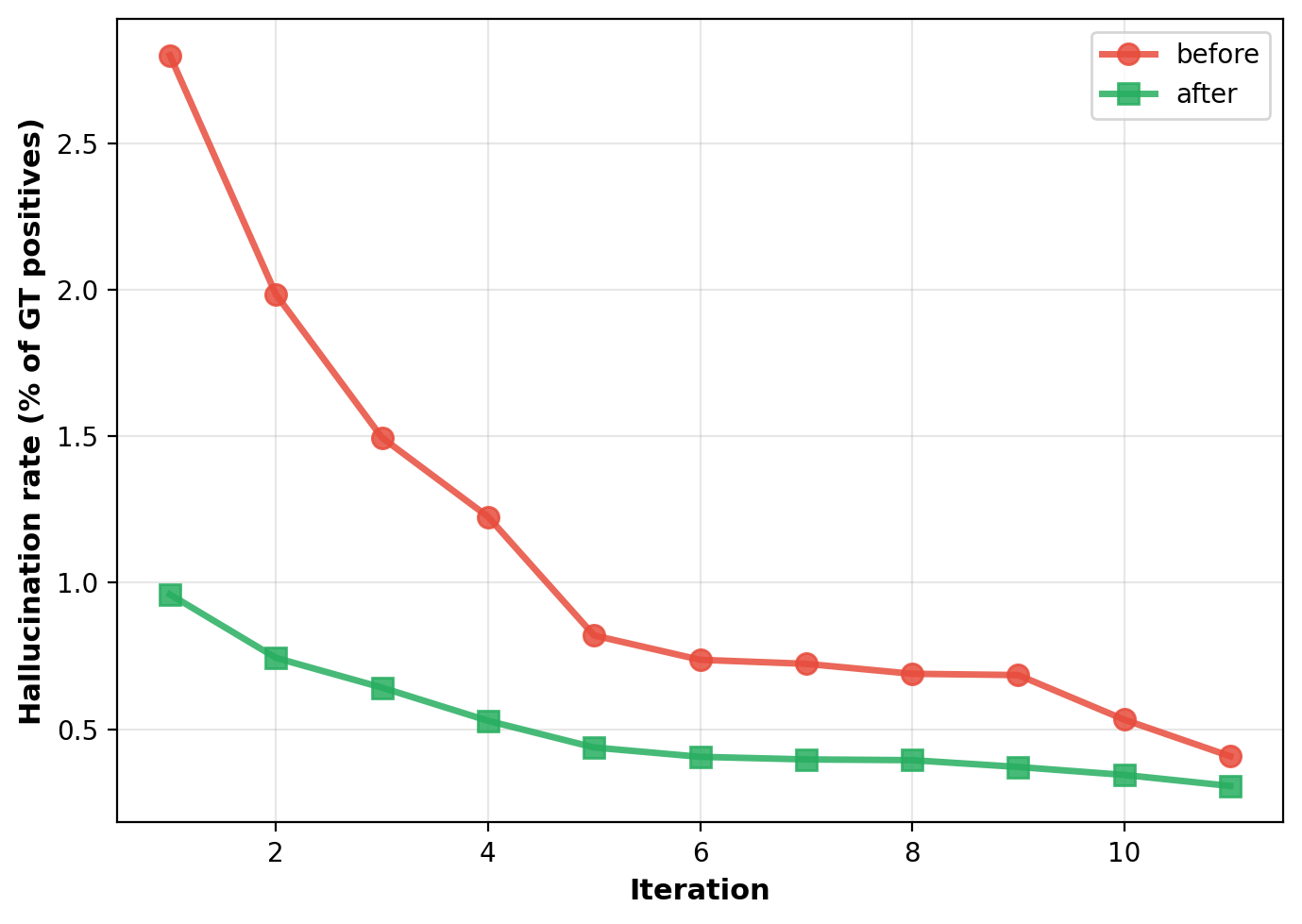}
\end{minipage}\hfill
\begin{minipage}{0.32\linewidth}
    \centering
    \includegraphics[width=\linewidth]{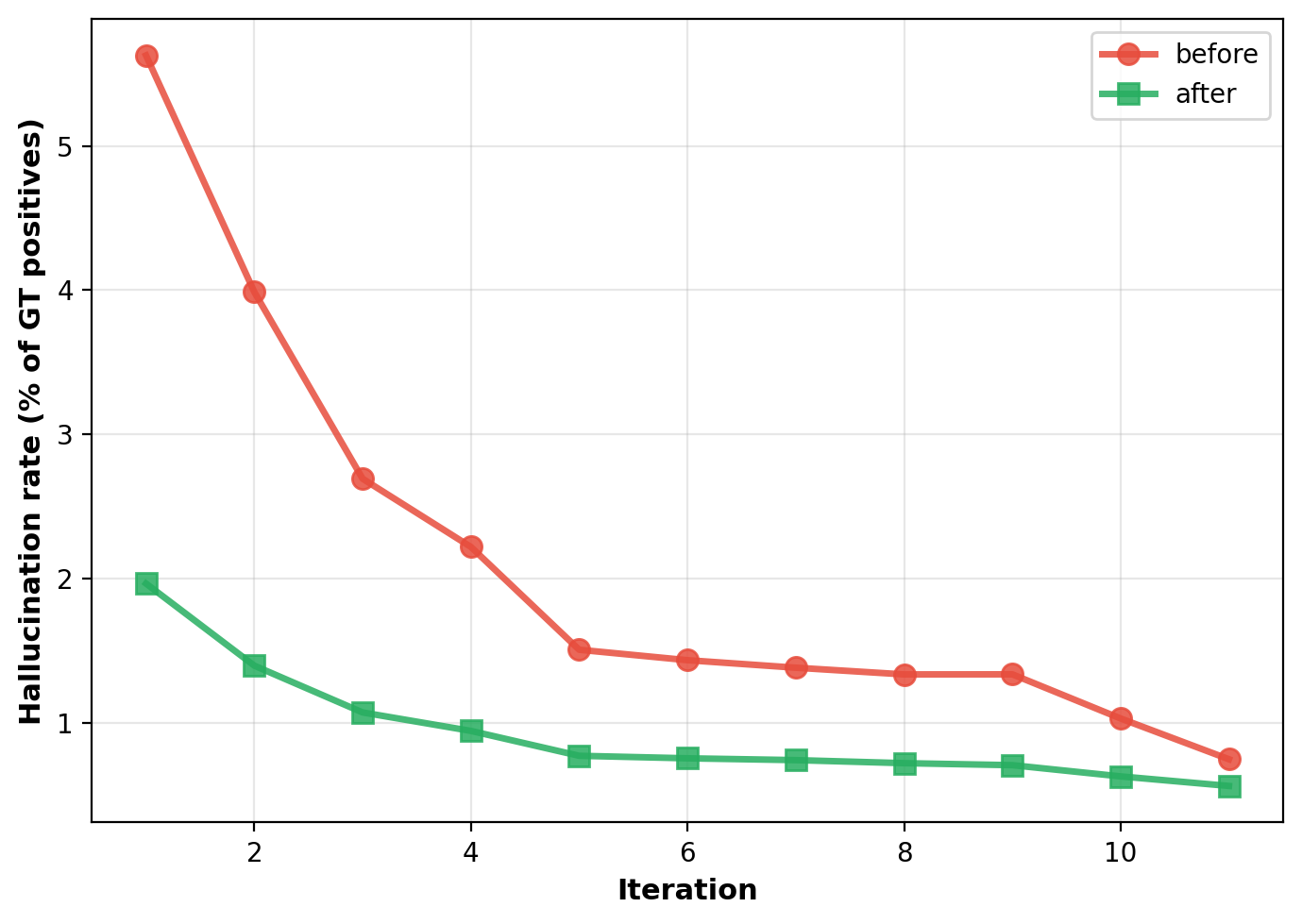}
\end{minipage}
\caption{Hallucination rate evolution: (left) M10, (middle) L10, (right) H10}
\label{fig:hr_evolution_all}
\end{figure}

Figure~\ref{fig:hr_evolution_all} shows hallucination rate evolution for the noise variants, demonstrating how noise severity affects error dynamics.

\begin{figure}[t]
\centering
\begin{minipage}{0.32\linewidth}
    \centering
    \includegraphics[width=\linewidth]{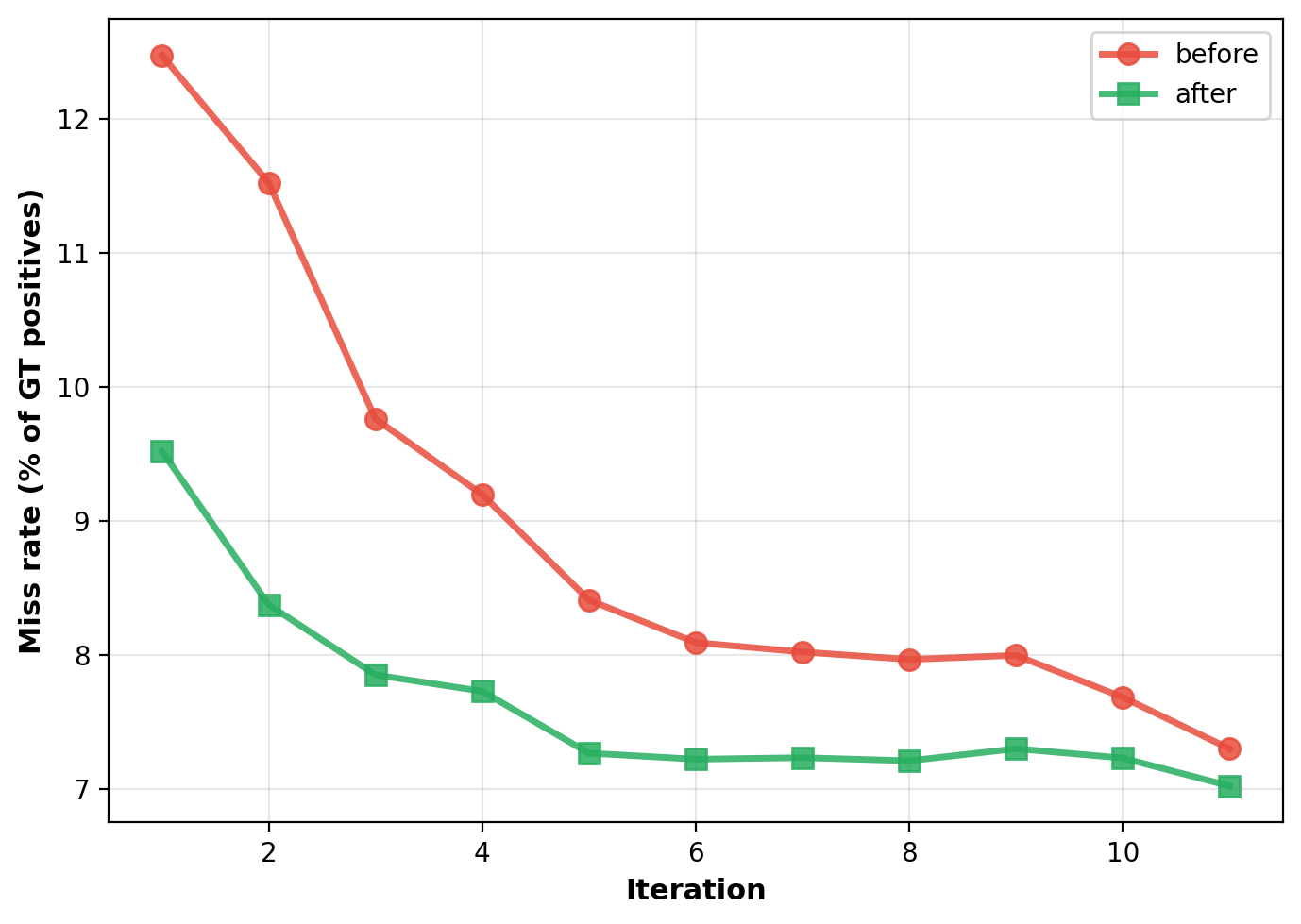}
\end{minipage}\hfill
\begin{minipage}{0.32\linewidth}
    \centering
    \includegraphics[width=\linewidth]{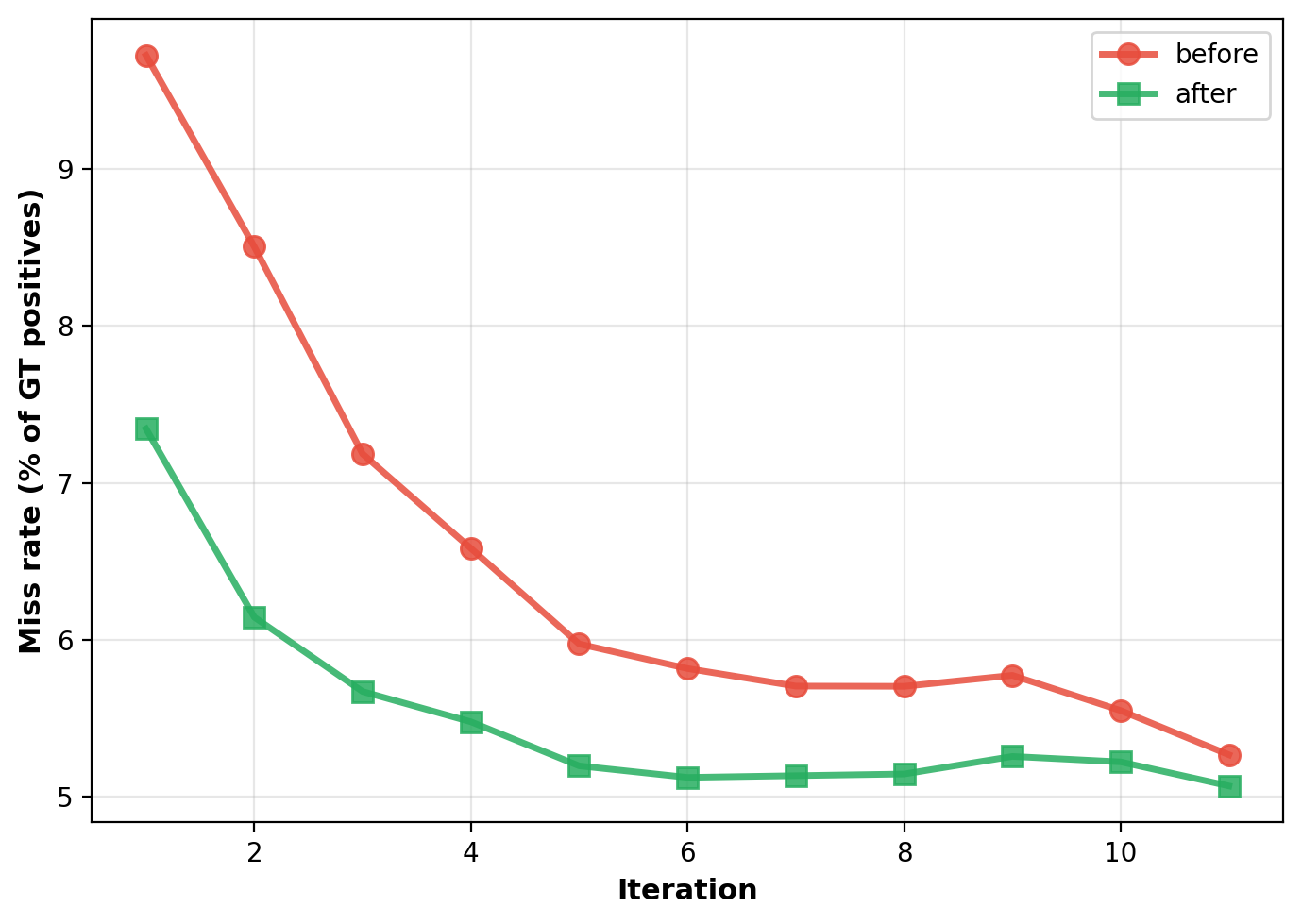}
\end{minipage}\hfill
\begin{minipage}{0.32\linewidth}
    \centering
    \includegraphics[width=\linewidth]{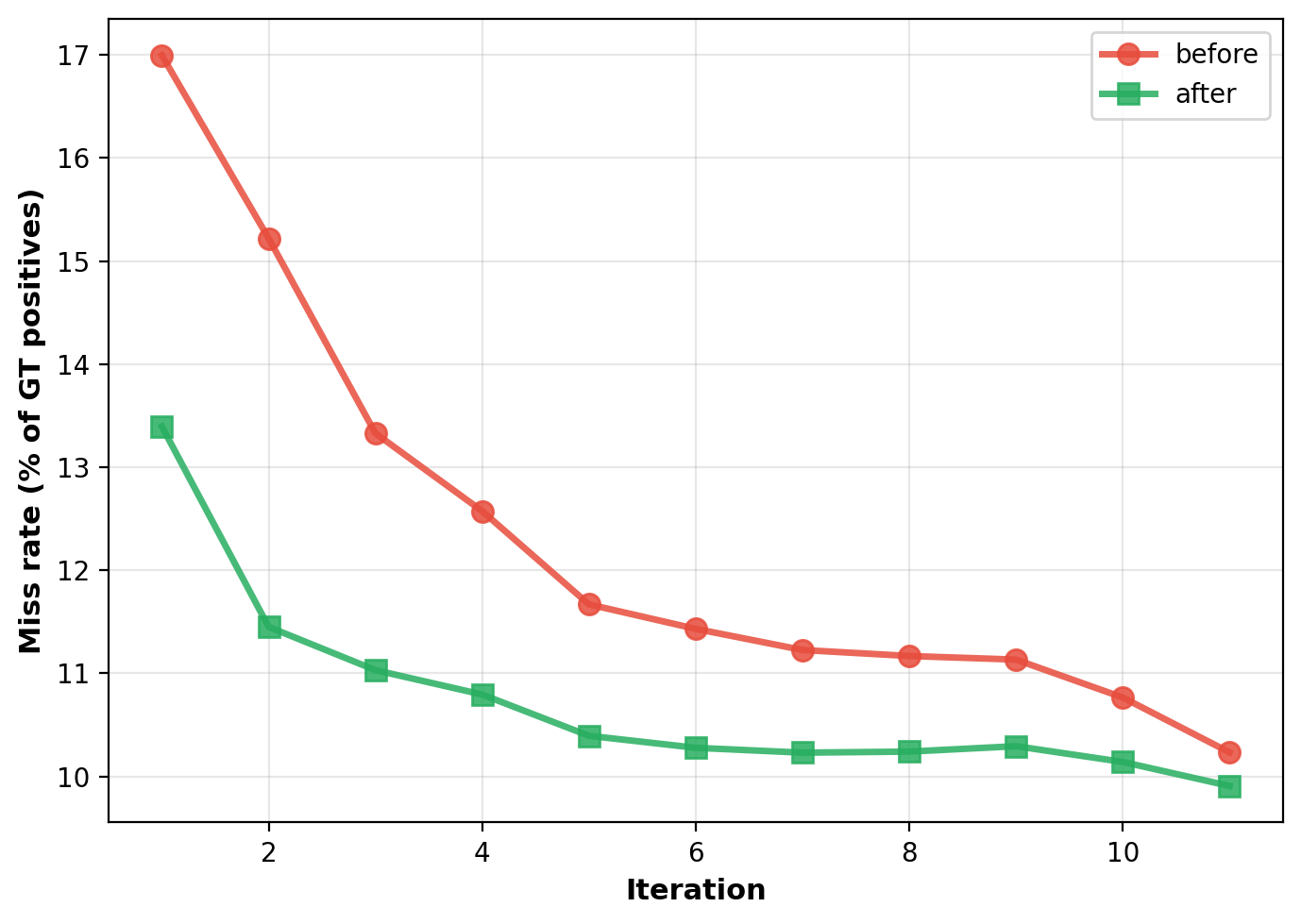}
\end{minipage}
\caption{Miss rate evolution: (left) M10, (middle) L10, (right) H10}
\label{fig:mr_evolution_all}
\end{figure}

Figure~\ref{fig:mr_evolution_all} shows miss rate evolution for the variants.

\begin{figure}[t]
    \centering
\begin{minipage}{0.32\linewidth}
    \centering
    \includegraphics[width=\linewidth]{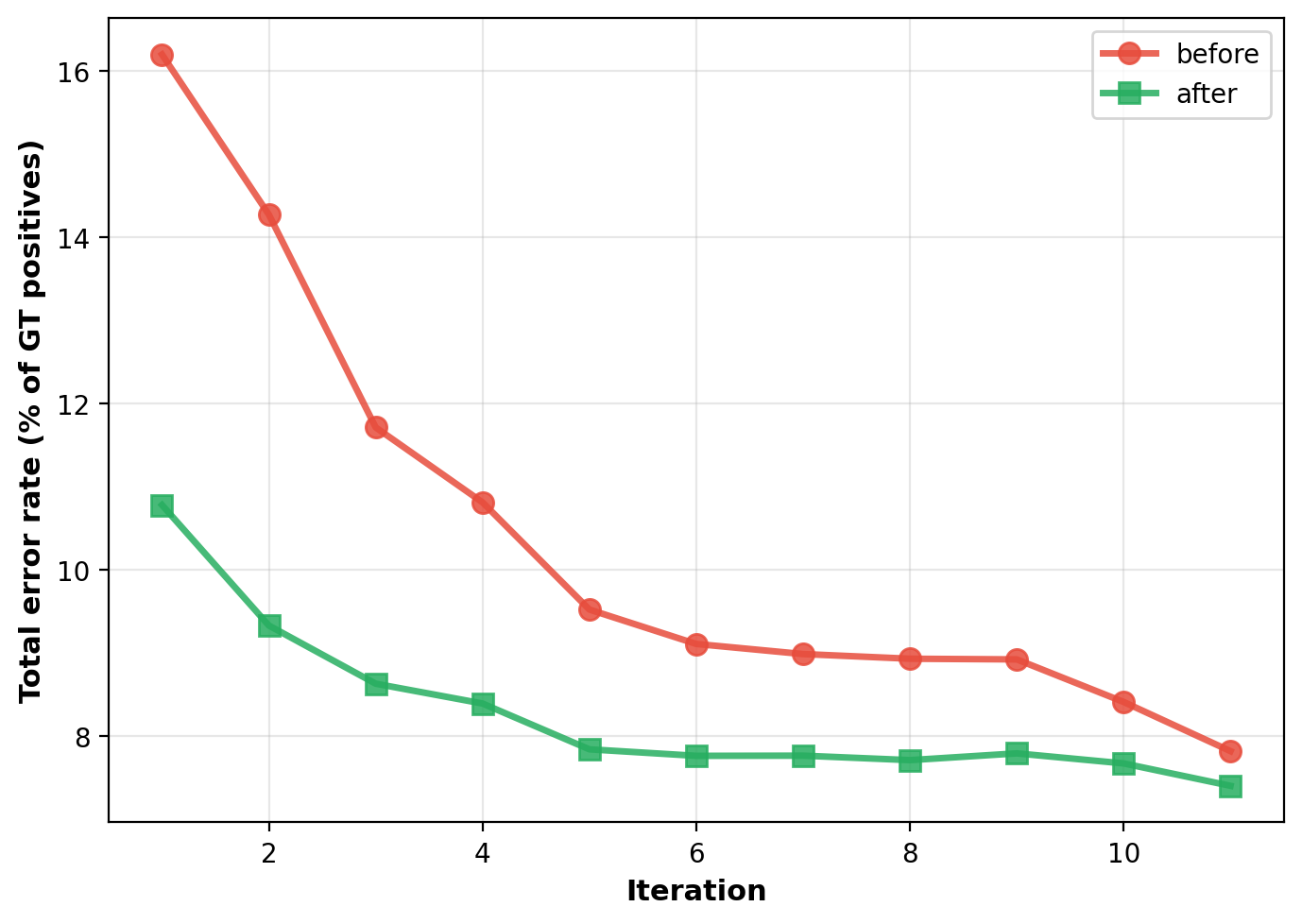}
\end{minipage}\hfill
\begin{minipage}{0.32\linewidth}
    \centering
    \includegraphics[width=\linewidth]{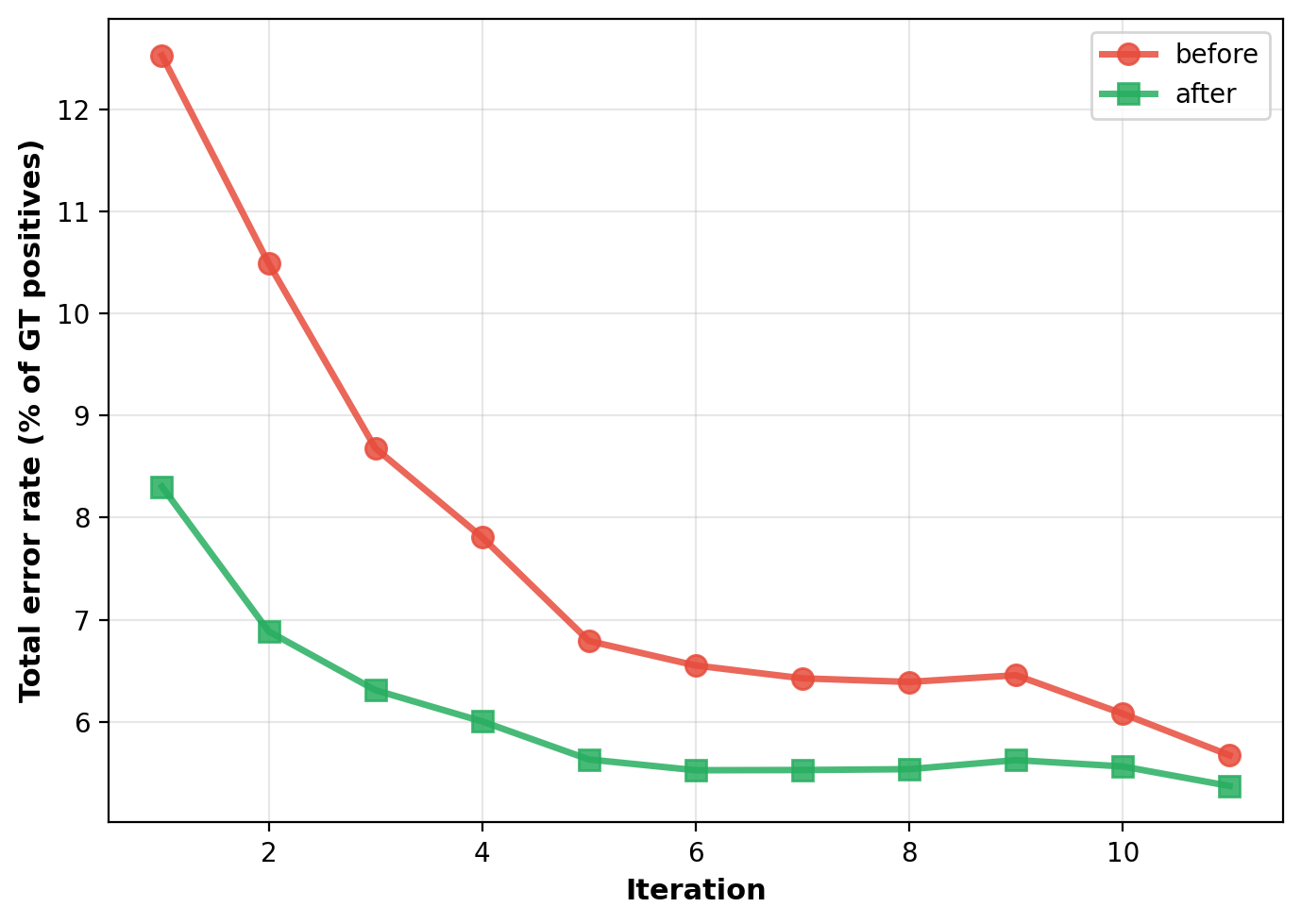}
\end{minipage}\hfill
\begin{minipage}{0.32\linewidth}
    \centering
    \includegraphics[width=\linewidth]{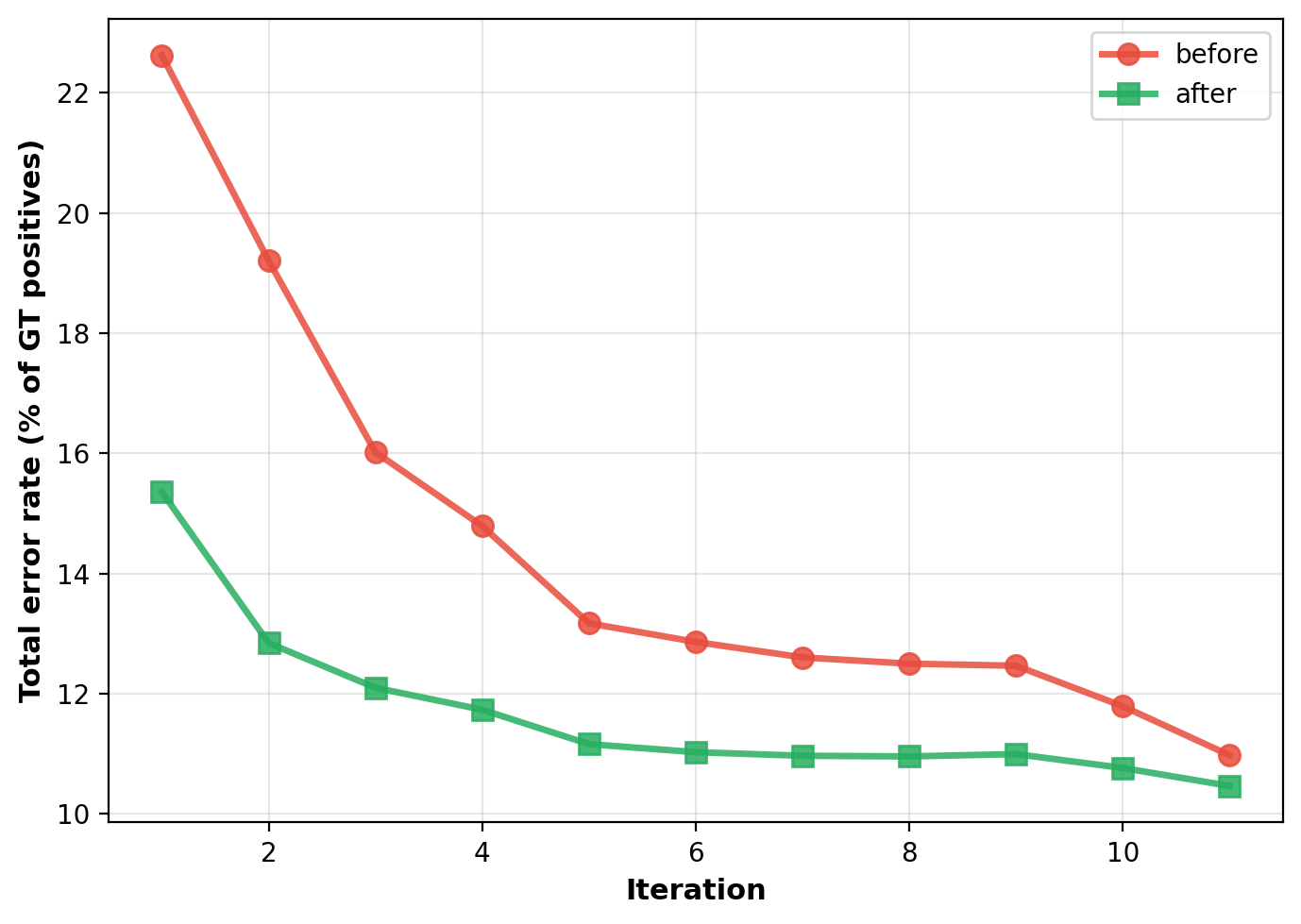}
\end{minipage}
\caption{Combined error rates (HR + MR): (left) M10, (middle) L10, (right) H10}
\label{fig:combined_error_all}
\end{figure}

Figure~\ref{fig:combined_error_all} presents the combined error rates (HR + MR) for the variants.

\subsection{Per-Iteration Correction Dynamics}

\begin{figure}[t]
\centering
\begin{minipage}{0.48\linewidth}
    \centering
    \includegraphics[width=\linewidth]{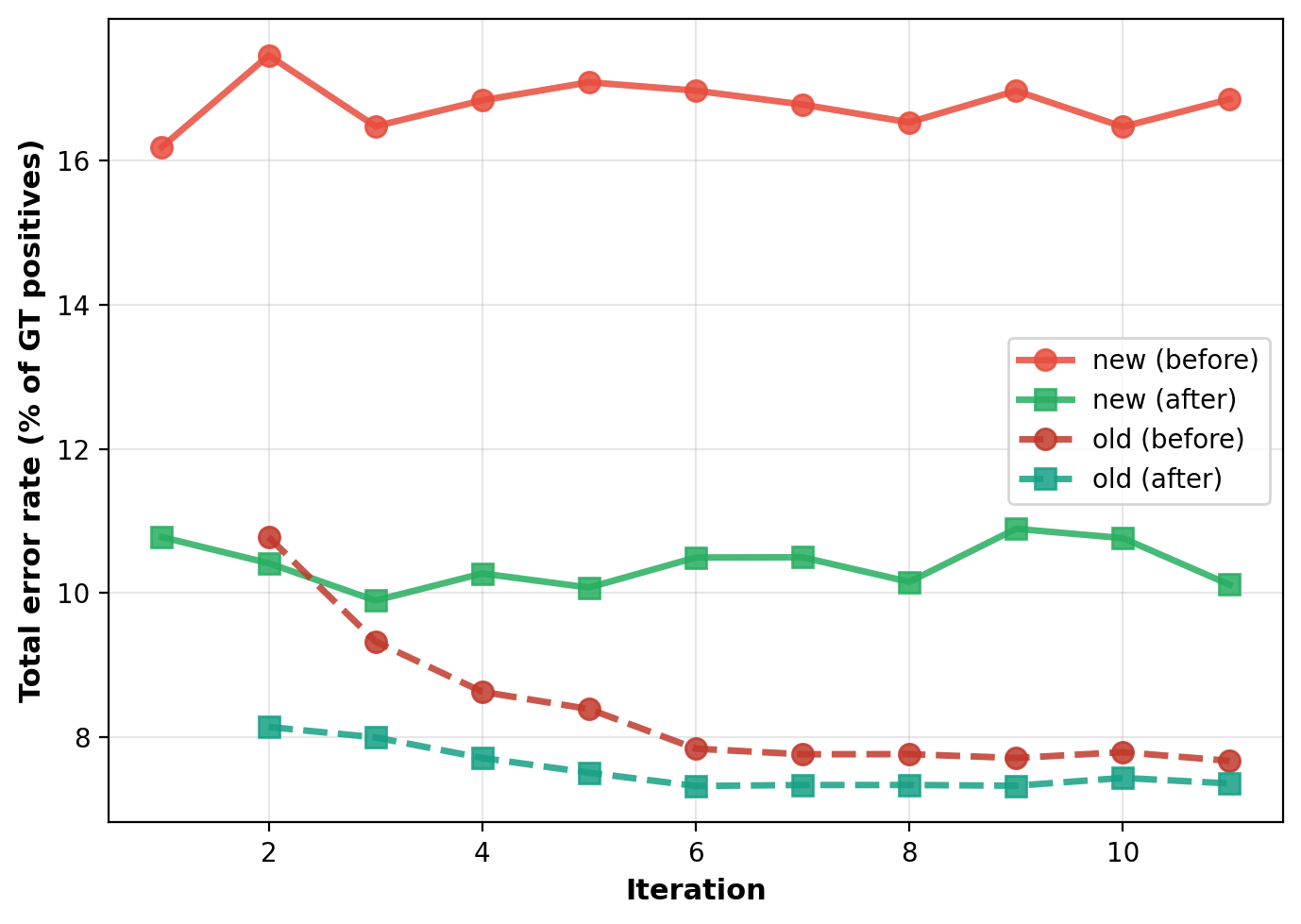}
\end{minipage}\hfill
\begin{minipage}{0.48\linewidth}
    \centering
    \includegraphics[width=\linewidth]{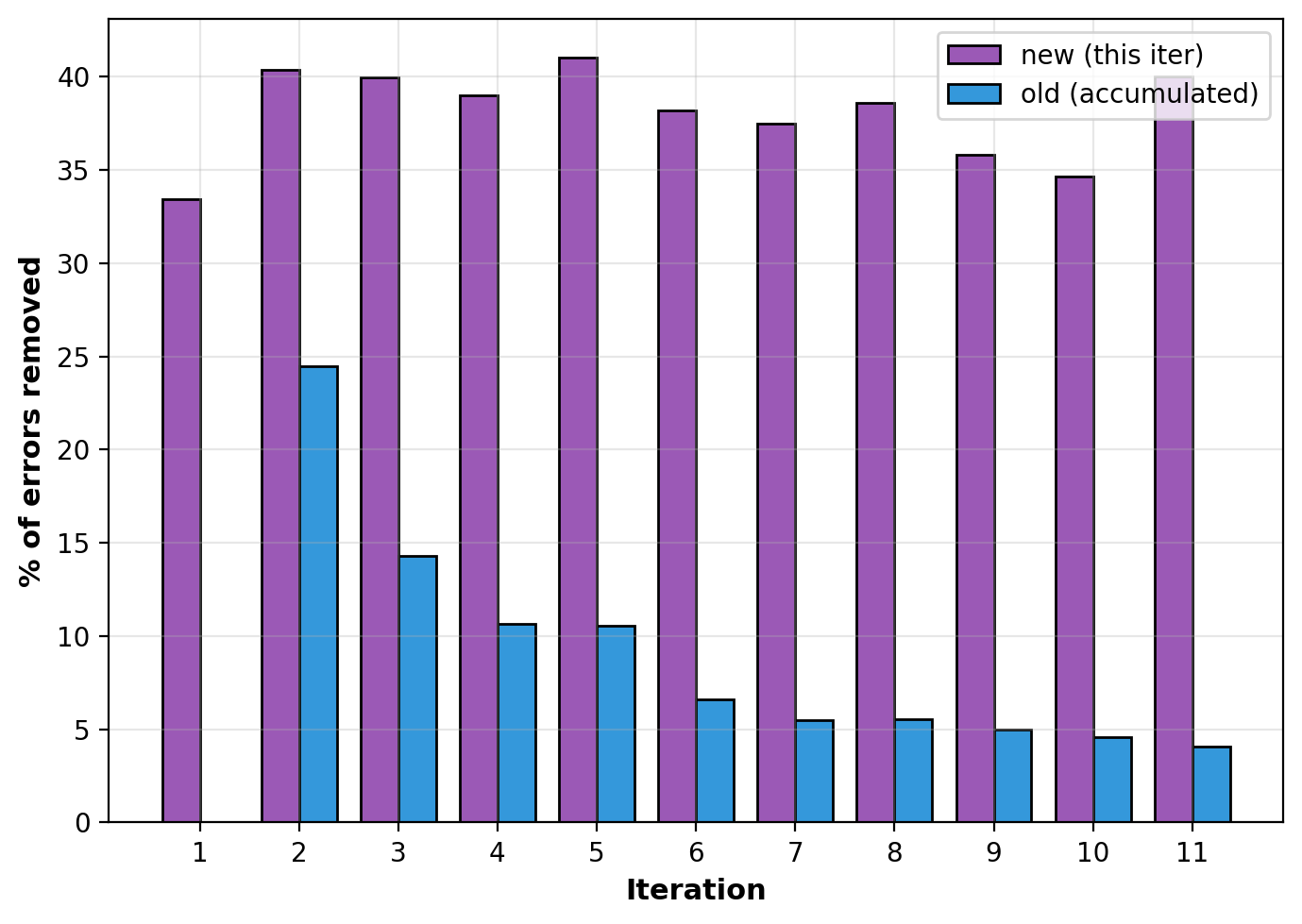}
\end{minipage}
\caption{Correction on newly added vs.\ previously seen data per iteration (M10): residual error rate (left) and relative reduction (right).}
\label{fig:newold_dynamics}
\end{figure}

\begin{figure}[t]
\centering
\begin{minipage}{0.48\linewidth}
    \centering
    \includegraphics[width=\linewidth]{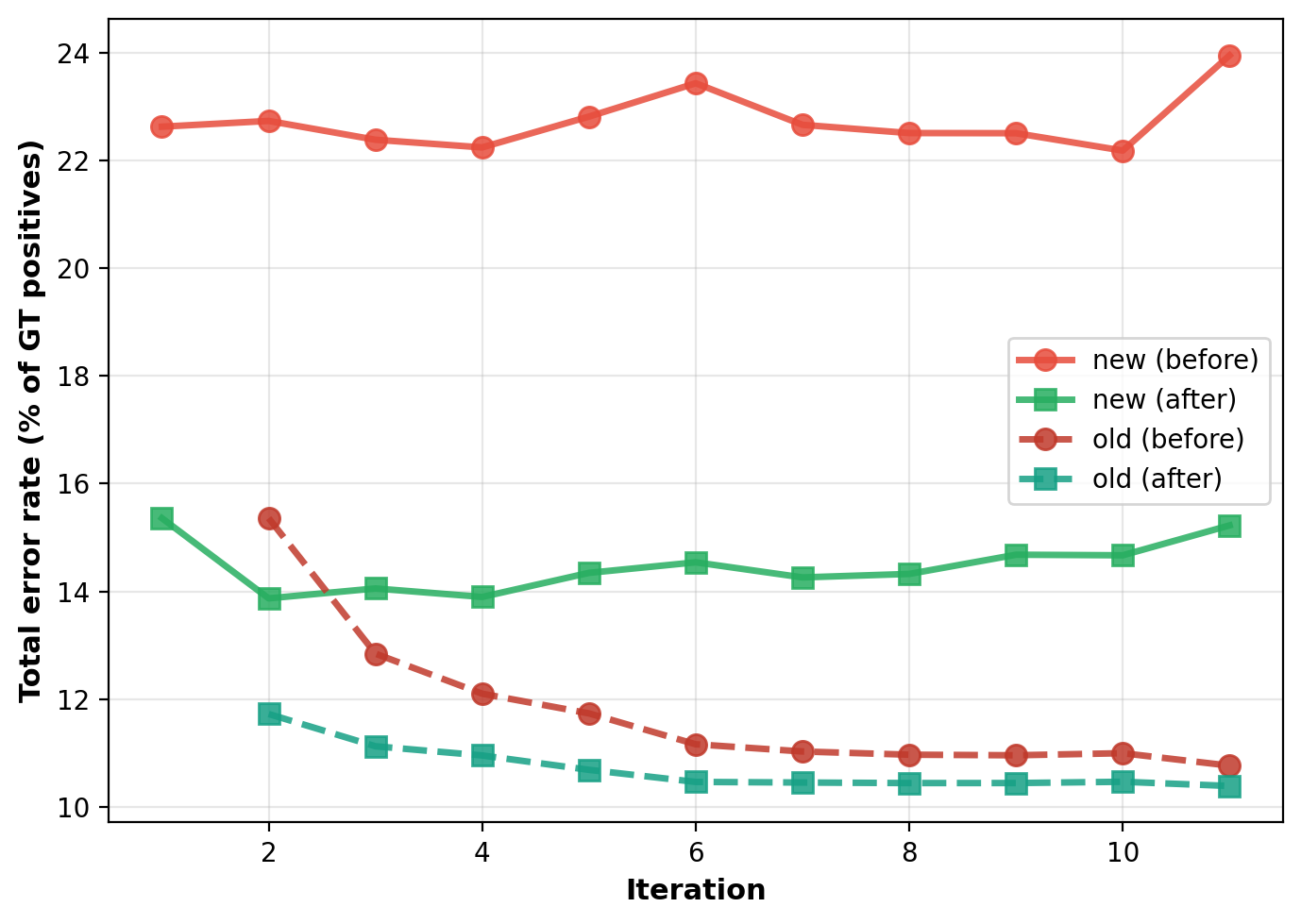}
\end{minipage}\hfill
\begin{minipage}{0.48\linewidth}
    \centering
    \includegraphics[width=\linewidth]{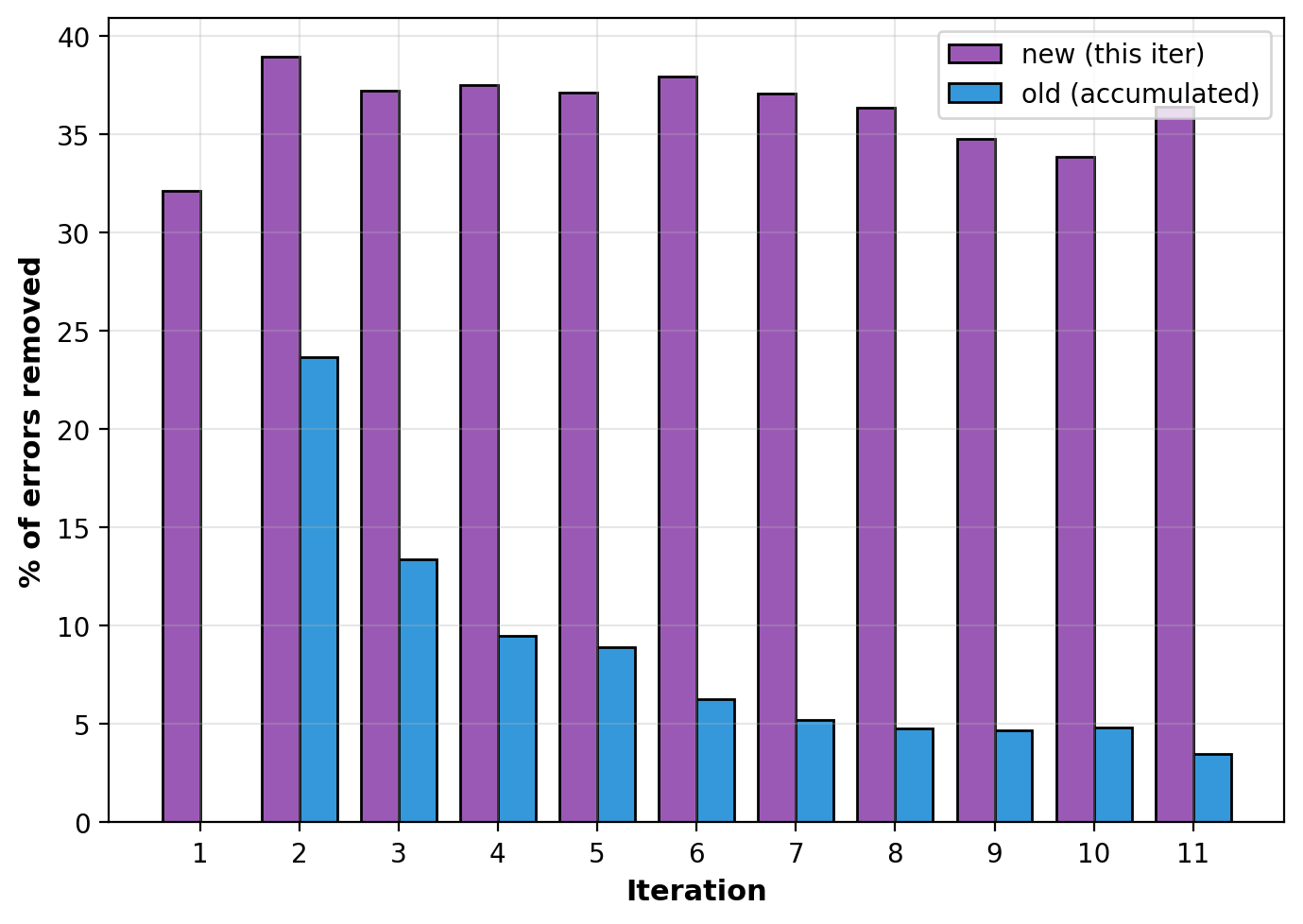}
\end{minipage}
\caption{Correction on newly added vs.\ previously seen data per iteration (H10): residual error rate (left) and relative reduction (right).}
\label{fig:newold_dynamics_h10}
\end{figure}

Beyond the cumulative corpus rates, two per-iteration views clarify how correction behaves as the corpus grows. Figures~\ref{fig:newold_dynamics} and~\ref{fig:newold_dynamics_h10} split each iteration's corpus into \emph{newly added} versus \emph{previously seen} data and report the post-correction error rate and the relative reduction on each, for M10 and H10. Newly added batches carry the freshly injected errors and are corrected most aggressively, while previously seen data is re-examined and further cleaned as the flagger improves.

\begin{figure}[t]
\centering
\begin{minipage}{0.48\linewidth}
    \centering
    \includegraphics[width=\linewidth]{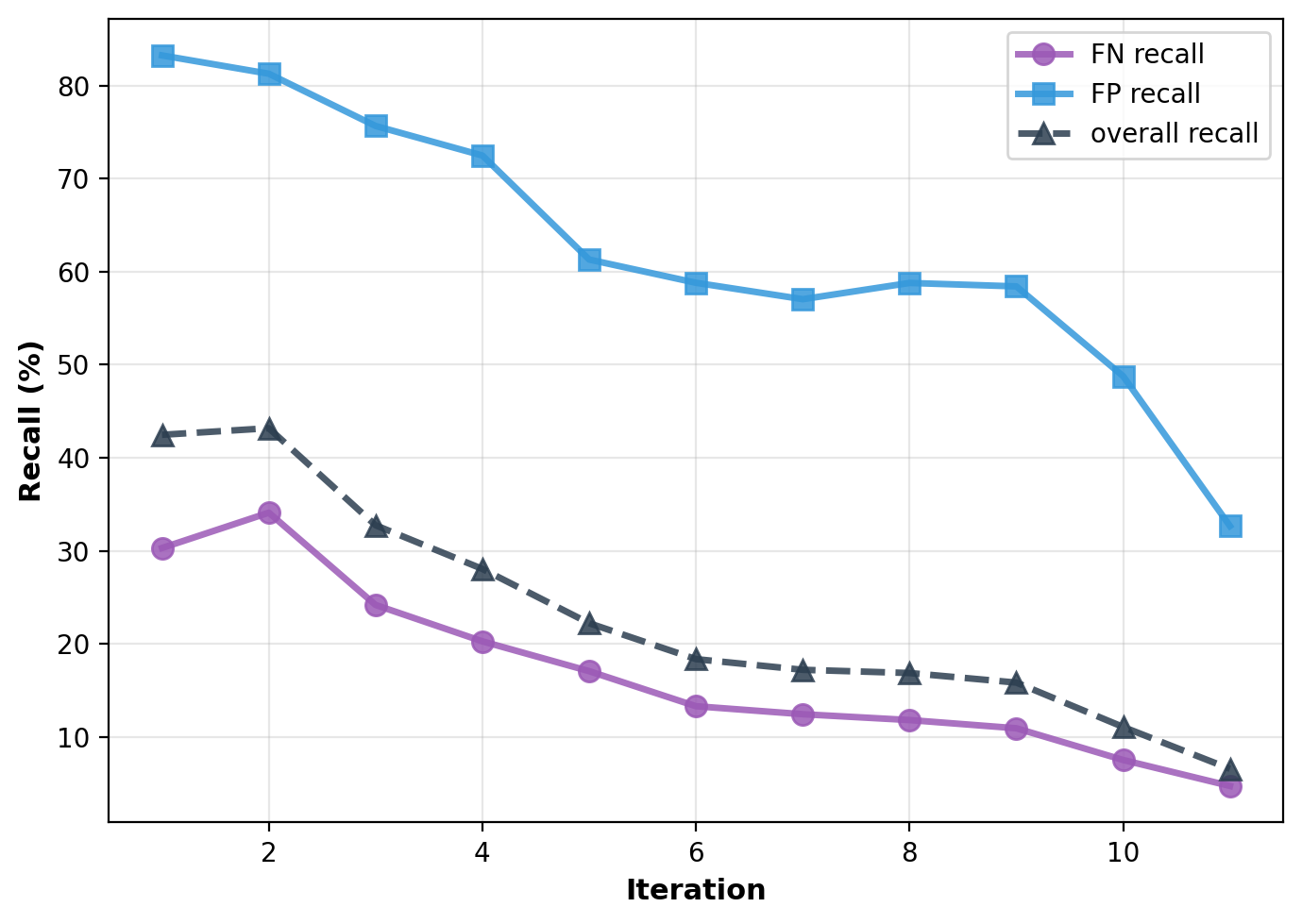}
\end{minipage}\hfill
\begin{minipage}{0.48\linewidth}
    \centering
    \includegraphics[width=\linewidth]{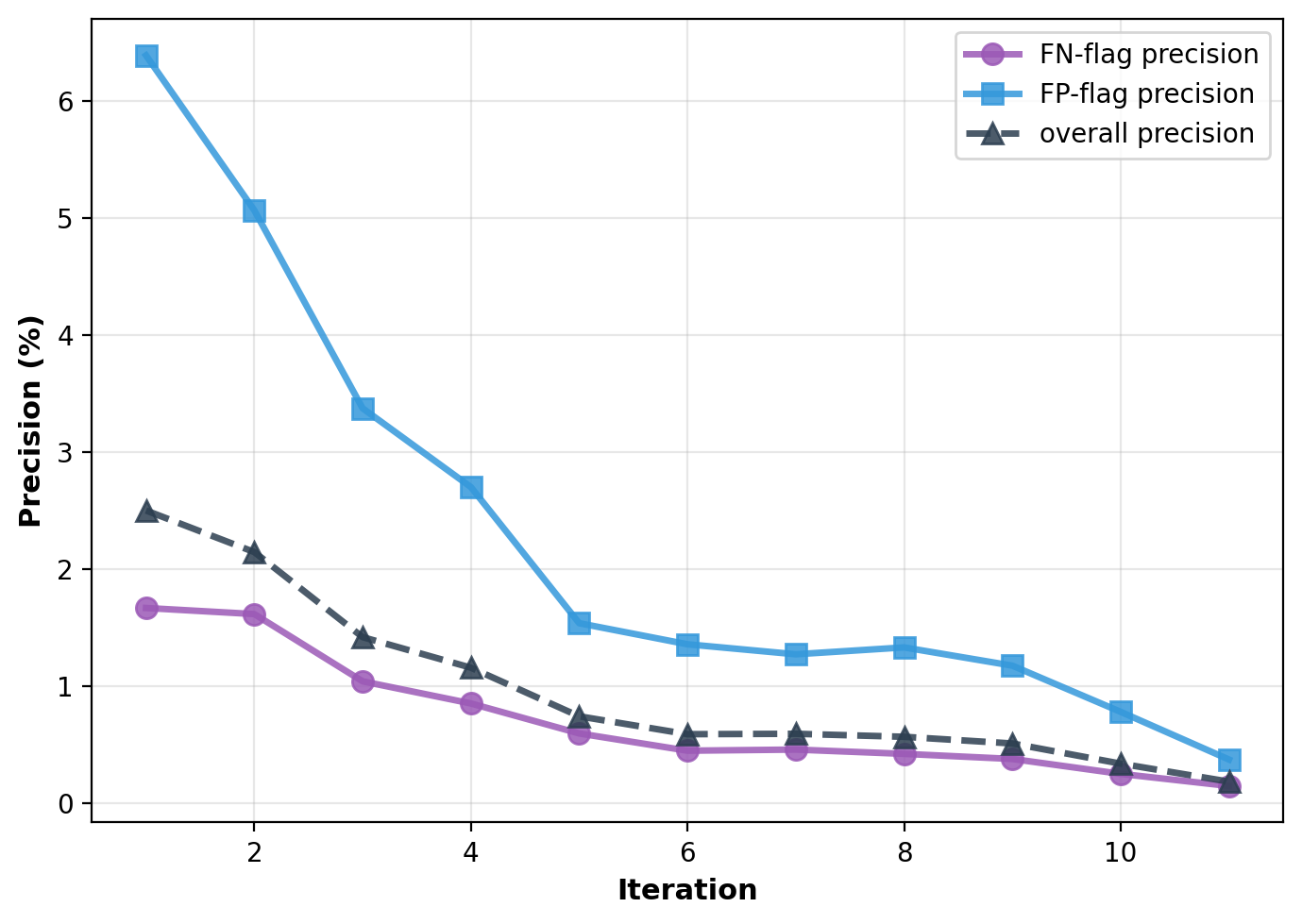}
\end{minipage}
\caption{Per-iteration flagging quality (M10): flag recall (left) and flag precision (right).}
\label{fig:flagging_dynamics}
\end{figure}

\begin{figure}[t]
\centering
\begin{minipage}{0.48\linewidth}
    \centering
    \includegraphics[width=\linewidth]{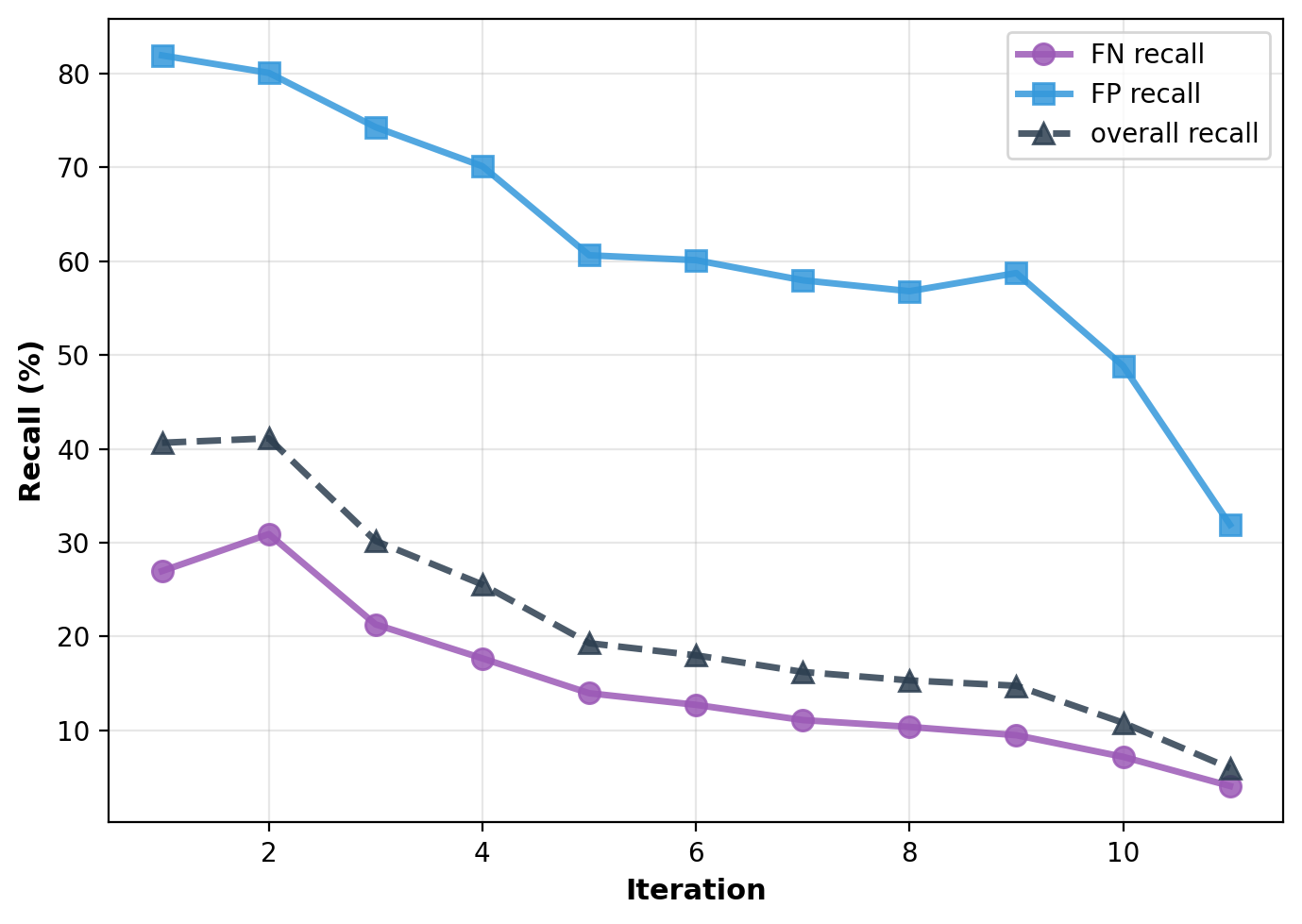}
\end{minipage}\hfill
\begin{minipage}{0.48\linewidth}
    \centering
    \includegraphics[width=\linewidth]{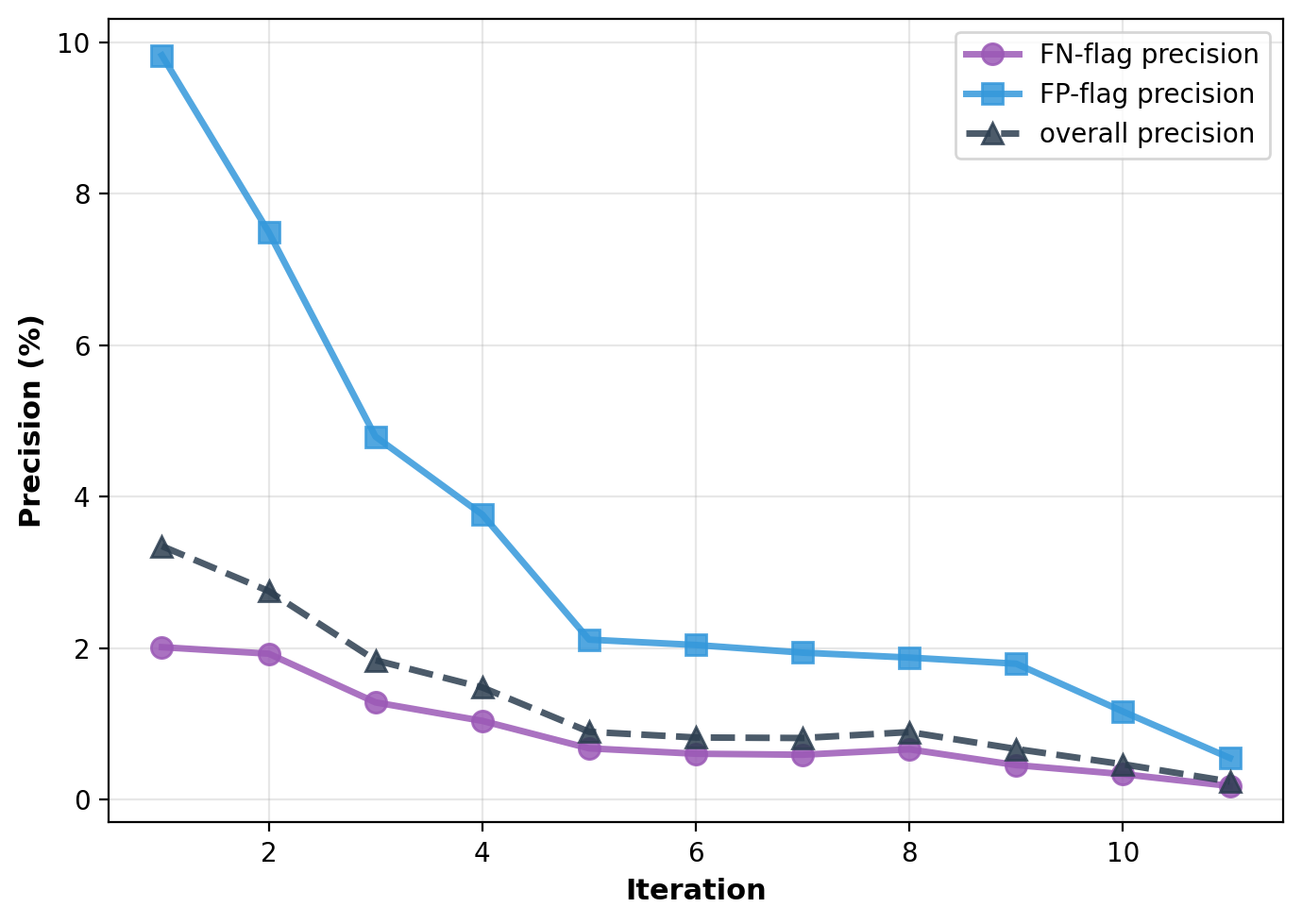}
\end{minipage}
\caption{Per-iteration flagging quality (H10): flag recall (left) and flag precision (right).}
\label{fig:flagging_dynamics_h10}
\end{figure}

The flagger's own detection quality per iteration is shown in Figures~\ref{fig:flagging_dynamics} and~\ref{fig:flagging_dynamics_h10}: flag recall (fraction of true errors caught) and flag precision (fraction of flags that are genuine errors), for M10 and H10. Recall decays as the residual becomes dominated by hard, model-consistent misses, while precision stays high throughout.

\subsection{Key Observations}

Hallucination detection is far more effective than miss detection, owing to the clearer confidence signal for spurious labels: in the early iterations the recursive loop removes ${\sim}65$--$66\%$ of the cumulative hallucinations but only ${\sim}21$--$25\%$ of the cumulative misses (Tables~\ref{tab:l10_cumulative_correction},~\ref{tab:m10_cumulative_correction},~\ref{tab:h10_cumulative_correction}). Both reduction rates shrink over iterations as the residual concentrates in hard, model-consistent misses---by the final iteration only ${\sim}25\%$ of hallucinations and ${\sim}3$--$4\%$ of misses are removed---so the surviving error becomes increasingly miss-dominated (${>}90\%$ MR) at every severity. This is consistent with the main-paper finding that structured, instance-dependent misses look plausible to a confidence-based reviewer and evade correction.

\clearpage

\section{Additional Ablations: Correction Strength and Error Factors}
\label{app:ablation_extra}

This section collects the ablations that vary the correction process and the noise-generating factors, complemented by the structured-vs-random comparison of Sec.~\ref{app:struct_vs_rand}.

\subsection{Correction Strength ($q$) and Iteration Size}
\begin{figure}[t]
\centering
\includegraphics[width=\linewidth]{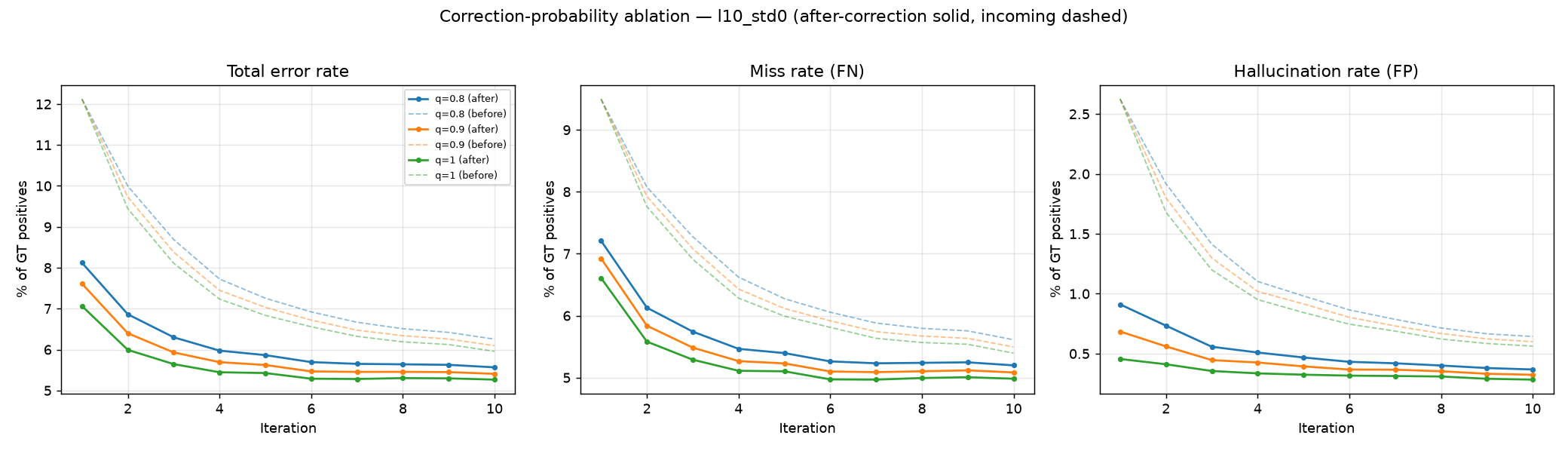}\\[2pt]
\includegraphics[width=\linewidth]{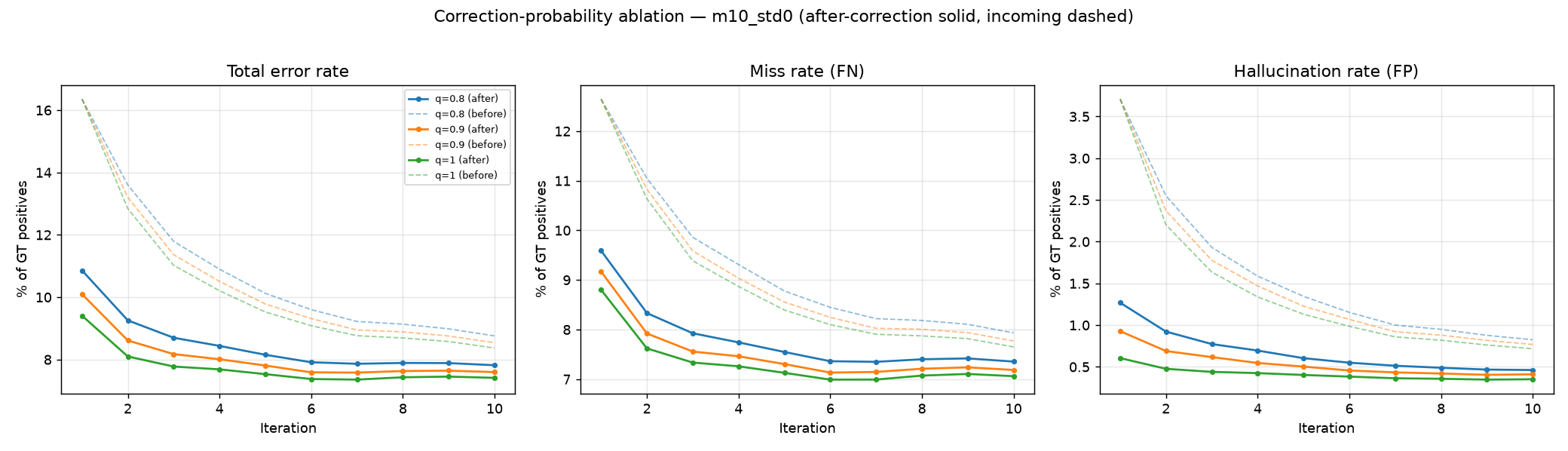}\\[2pt]
\includegraphics[width=\linewidth]{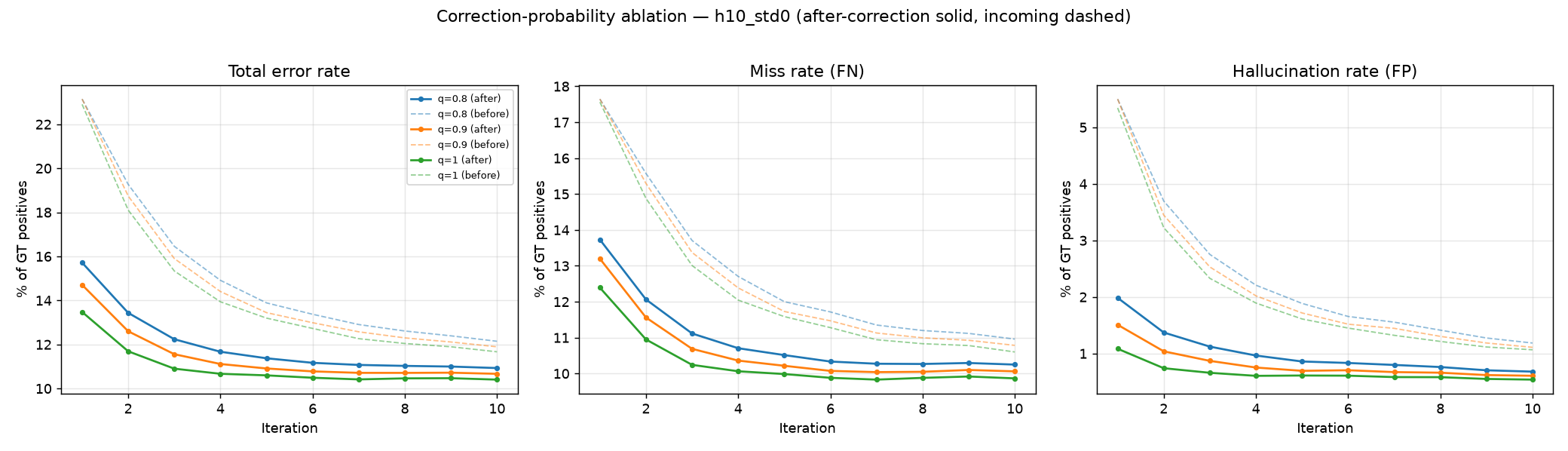}
\caption{Accumulated error rate across iterations under $q\in\{0.8,0.9,1.0\}$ for L10 (top), M10 (middle), and H10 (bottom). Solid $=$ after correction, dashed $=$ incoming (before correction); each row shows total error (left), miss/FN rate (center), and hallucination/FP rate (right). A higher review probability converges to a lower residual, but all settings converge and the gap between $q{=}0.8$ and the oracle stays small and is concentrated in the miss channel.}
\label{fig:q_error}
\end{figure}

We re-run the correction loop on clones of the released noisy datasets with the simulated human-review probability set to $q\in\{0.8,0.9,1.0\}$, holding the injected errors fixed (the noise-generation stage is not re-run) so that only their \emph{removal} differs. To isolate the effect of $q$ from sampling variance we use the deterministic ($\varsigma{=}0$, no size jitter) variant of each severity, at both $5\%$ and $10\%$ equal-size increments. Table~\ref{tab:q_sweep} reports the final-iteration residual error rates and Figure~\ref{fig:q_error} the full per-iteration trajectories. Higher $q$ lowers the converged residual monotonically, but the effect is modest and scales with base severity ($\sim$0.3\,pp on L to $\sim$0.5\,pp on H between the oracle and the default reviewer); the residual is dominated by misses throughout ($>90\%$ of it in every cell), and the loop converges under all settings rather than diverging when review is imperfect. The same table contrasts the two schedules at matched full-pool coverage ($5\%$ over $20$ iterations vs.\ $10\%$ over $10$): halving the per-round batch lowers the converged residual by $\sim$0.4--0.9\,pp (growing with severity; e.g.\ H: $10.05$ vs.\ $10.93\%$ at $q{=}0.8$), as the smaller, more frequent batches re-examine the accumulating corpus about twice as often.

\begin{table}[t]
\centering\small
\caption{Correction-strength and iteration-size ablation: final-iteration residual \emph{total} error rate (\% of GT positives) after correction, for review probability $q\in\{0.8,0.9,1.0\}$, on the deterministic ($\varsigma{=}0$) variants. Each severity appears at both $5\%$ (20 iterations) and $10\%$ (10 iterations) equal-size increments, at matched full-pool coverage. Higher $q$ (more reliable review) lowers the residual monotonically, and the smaller $5\%$ batch ends $\sim$0.4--0.9\,pp cleaner than the $10\%$ one; missed labels account for $>90\%$ of the residual in every cell.}
\label{tab:q_sweep}
\begin{tabular}{l ccc}
\toprule
Variant & $q{=}0.8$ & $q{=}0.9$ & $q{=}1.0$ \\
\midrule
L5  & 5.11 & 5.00 & 4.90 \\
L10 & 5.57 & 5.41 & 5.27 \\
M5  & 7.18 & 7.02 & 6.89 \\
M10 & 7.82 & 7.60 & 7.41 \\
H5  & 10.05 & 9.83 & 9.65 \\
H10 & 10.93 & 10.67 & 10.40 \\
\bottomrule
\end{tabular}
\end{table}

\subsection{Error-Generating Mechanism at Matched Error Counts}
\label{app:factor_ablation}
To measure how detectable each error-generating mechanism is under recursive correction---independent of how many errors it produces---we hold the per-iteration false-negative/false-positive budget fixed and vary only \emph{how} those errors are placed. The ablation therefore targets the two count-based error types---misses (false negatives) and hallucinations (false positives); semantic confusion, a coupled remove--add slip rather than an independent count, is folded into these totals rather than treated as a separate arm. Reusing the exact-count injection path used for the matched random-noise variants (Sec.~\ref{app:struct_vs_rand}), we distribute the \emph{same} number of errors per iteration, split, and class under three strategies: \textsc{random} (uniform), \textsc{math} (weighted by the structural factors alone---semantic co-occurrence for hallucinations, object geometry for misses), and \textsc{model} (weighted by the predictive-confidence/difficulty model). Because the injected counts are identical across arms, differences in detectability and residual error isolate the effect of \emph{placement}, not volume; the \textsc{model} arm reuses the corresponding structured variant's difficulty-model checkpoints.

\begin{figure}[t]
\centering
\includegraphics[width=\linewidth]{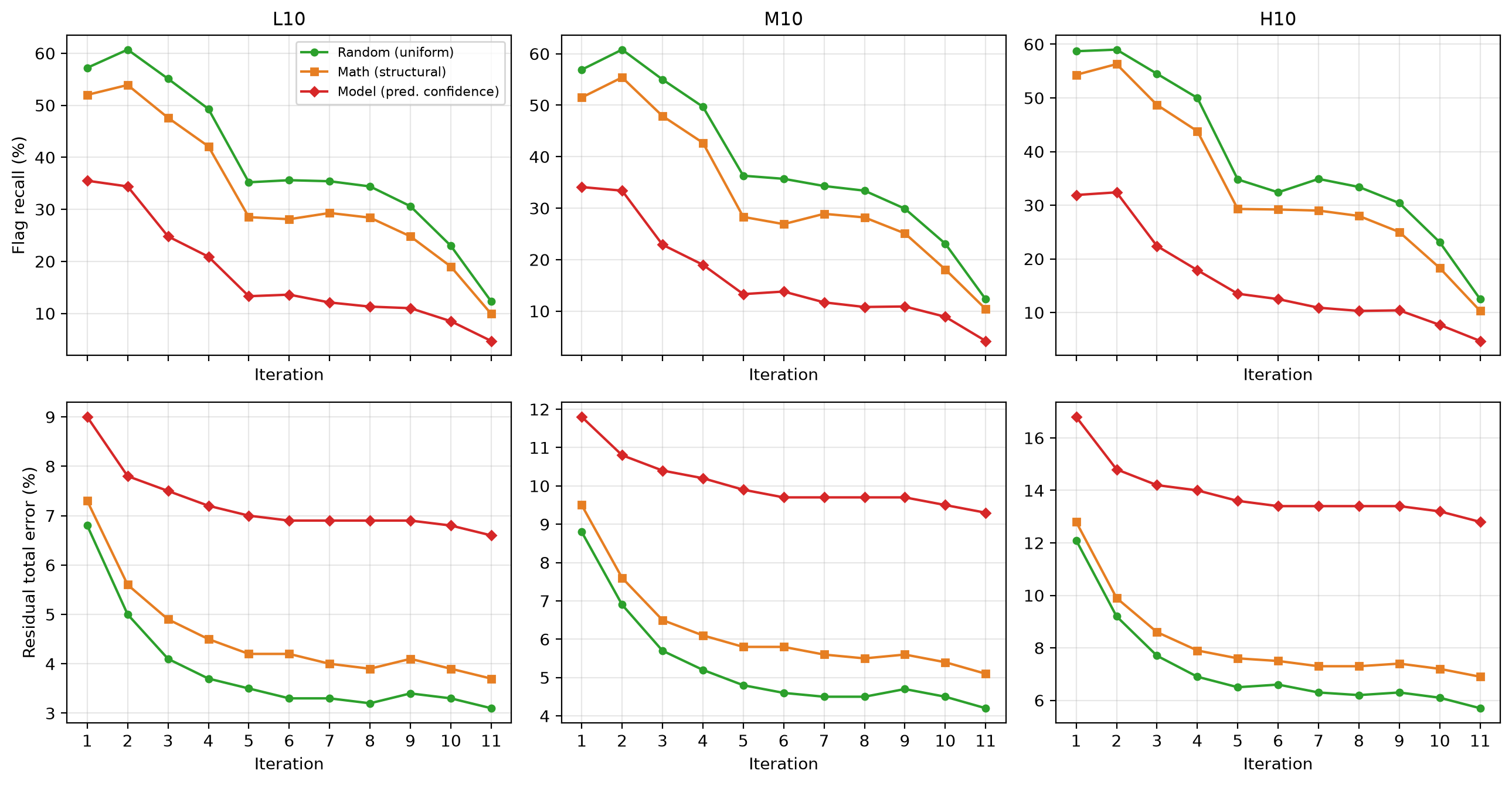}
\caption{Matched-count error-generating-mechanism ablation. Top: whole-corpus flag recall (detectability) across iterations; bottom: residual total error rate after correction. Columns are severity (L10/M10/H10). At identical injected error counts per iteration/split/class, difficulty follows $\textsc{random}<\textsc{math}<\textsc{model}$ everywhere: predictive-confidence placement roughly halves detection recall and roughly doubles the converged residual relative to uniform noise, with structural placement in between.}
\label{fig:factor_ablation}
\end{figure}

Figure~\ref{fig:factor_ablation} and Table~\ref{tab:factor_ablation} show a consistent difficulty ladder $\textsc{random}<\textsc{math}<\textsc{model}$ at every severity and iteration. Structural placement is modestly harder to clean than uniform noise (first-iteration flag recall ${\sim}58\%{\rightarrow}{\sim}53\%$; converged residual ${\sim}20\%$ higher), while predictive-confidence placement is markedly harder: first-iteration recall roughly halves (${\sim}58\%{\rightarrow}{\sim}33\%$) and the final-iteration residual roughly doubles ($2.1$--$2.2\times$ the uniform-noise residual). The gap is dominated by the miss channel---false-positive (hallucination) recall stays high ($>90\%$) for \textsc{random}/\textsc{math} but falls to ${\sim}78\%$ (iter~1) for \textsc{model}, and false-negative recall collapses from ${\sim}46\%$ to ${\sim}17$--$22\%$---because model-weighted misses land on objects the flagger itself scores low, producing no confidence-margin anomaly for a single-model reviewer to exploit~\cite{northcutt2021confident}.

\begin{table}[t]
\centering\small\setlength{\tabcolsep}{4pt}
\caption{Matched-count mechanism ablation: first-iteration flag recall (detectability, higher is easier) and final-iteration (iter~11) residual total error after correction (lower is better), for the three placement strategies at identical injected error counts. Predictive-confidence (\textsc{model}) placement is consistently the hardest to detect and leaves ${\sim}2\times$ the residual of uniform \textsc{random} noise.}
\label{tab:factor_ablation}
\begin{tabular}{l ccc c ccc}
\toprule
& \multicolumn{3}{c}{Flag recall, iter~1 (\%)} & & \multicolumn{3}{c}{Residual, iter~11 (\%)} \\
\cmidrule(lr){2-4}\cmidrule(lr){6-8}
Variant & Rand. & Math & Model & & Rand. & Math & Model \\
\midrule
L10 & 57.2 & 52.0 & 35.5 & & 3.1 & 3.7 & 6.6 \\
M10 & 56.9 & 51.5 & 34.1 & & 4.2 & 5.1 & 9.3 \\
H10 & 58.7 & 54.3 & 31.9 & & 5.7 & 6.9 & 12.8 \\
\bottomrule
\end{tabular}
\end{table}

\clearpage

\section{Structured vs.\ Random Noise}
\label{app:struct_vs_rand}

This section reports the full comparison between the structured (instance-dependent) noise generated by COCO-HITL and matched-intensity random label noise, both under the standard correction loop and in a never-corrected baseline. For each structured variant (L10, M10, H10) the matched-random counterpart (L10-R, M10-R, H10-R) injects the identical per-iteration false-negative and false-positive counts but selects the affected image--class pairs uniformly at random, so the two differ only in \emph{where} errors fall, not \emph{how many}. All models follow the main-paper protocol (three seeds, 224×224 resolution); reported curves are seed averages.

\subsection{Denoising Trajectories Under Correction}
\begin{figure}[t]
\centering
\begin{minipage}{0.32\linewidth}\centering\includegraphics[width=\linewidth]{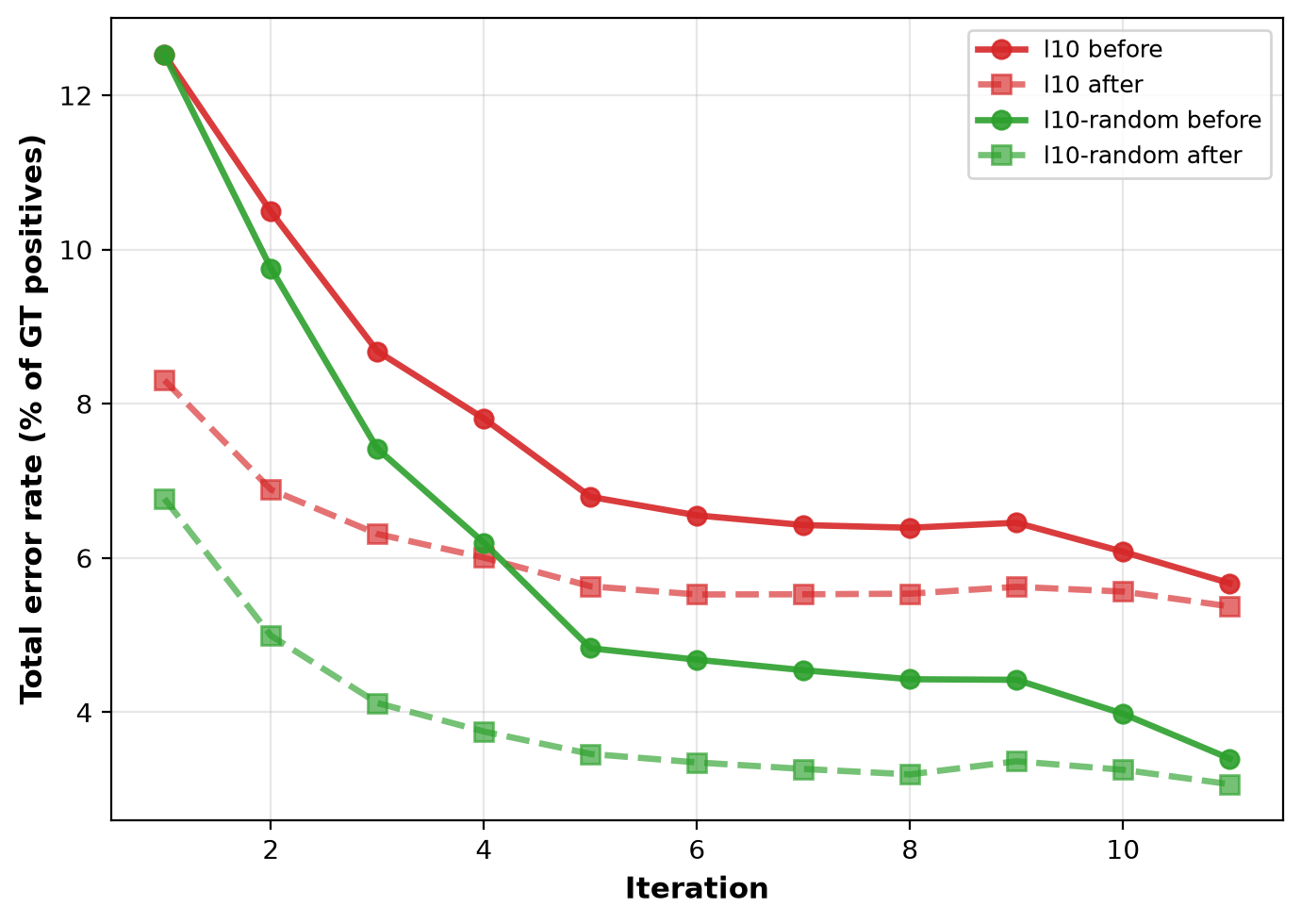}\end{minipage}\hfill
\begin{minipage}{0.32\linewidth}\centering\includegraphics[width=\linewidth]{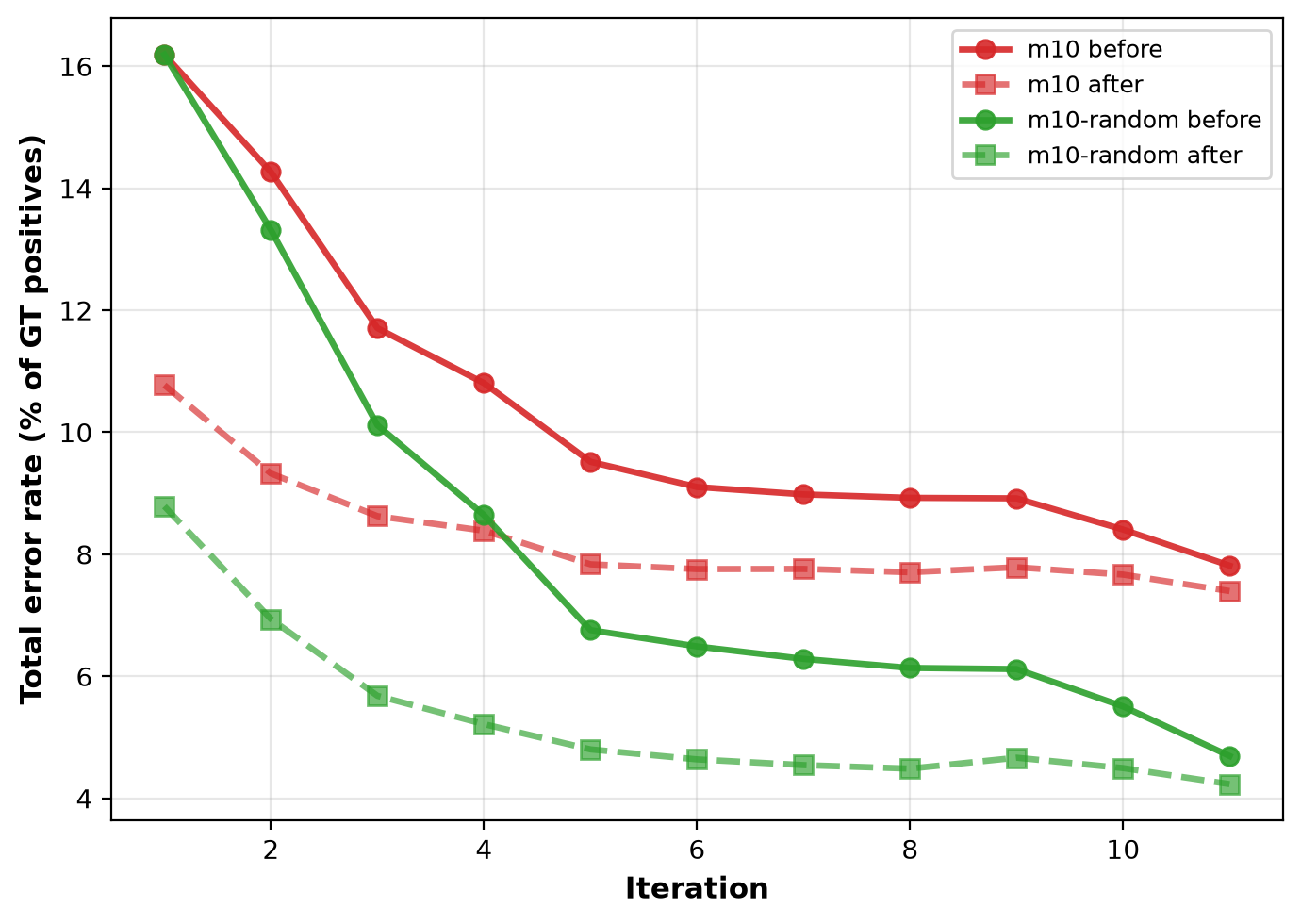}\end{minipage}\hfill
\begin{minipage}{0.32\linewidth}\centering\includegraphics[width=\linewidth]{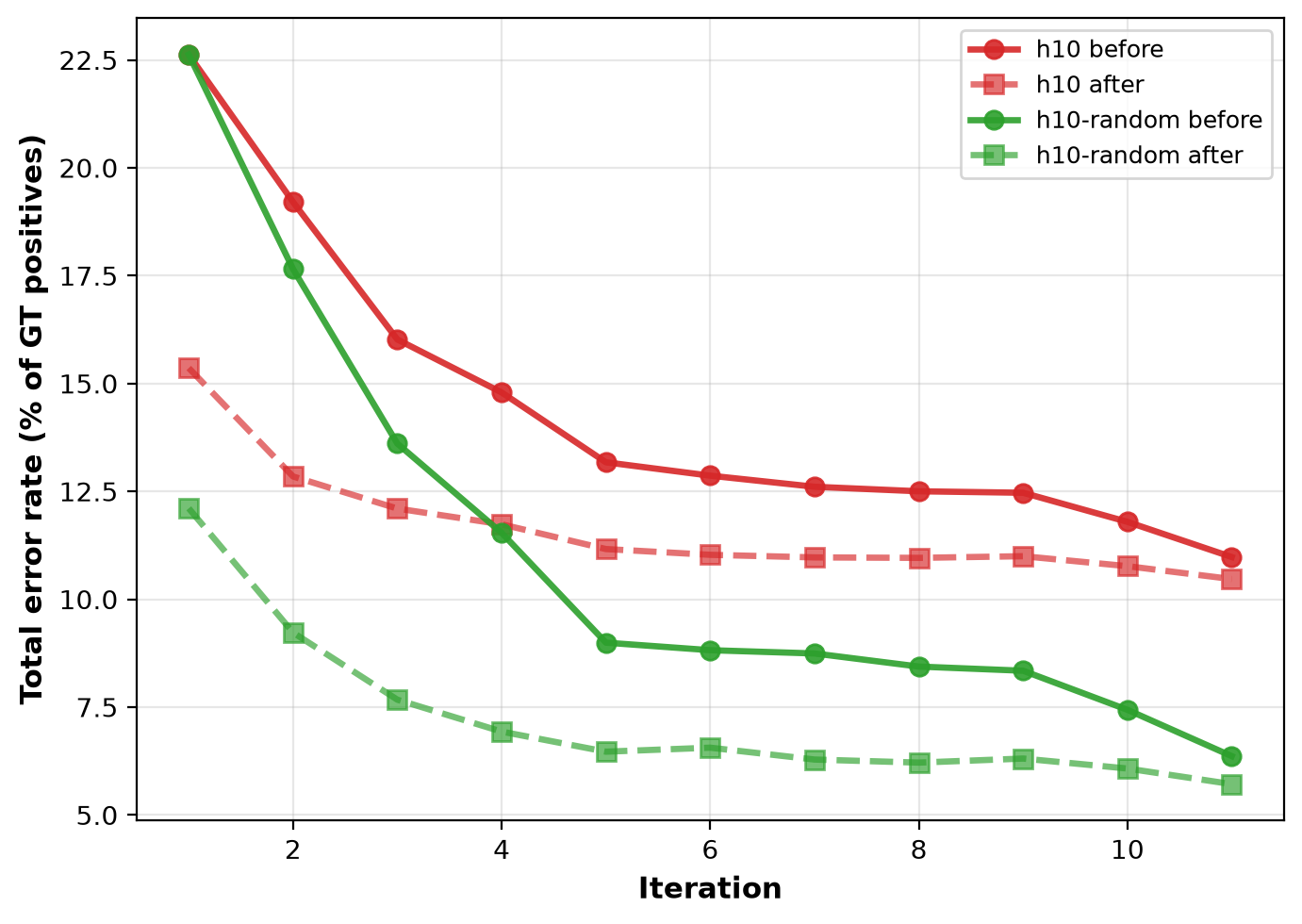}\end{minipage}
\caption{Total corpus error rate before (solid) and after (dashed) correction, structured (red) vs.\ matched-random (green) noise: (left) L10 vs.\ L10-R, (middle) M10 vs.\ M10-R, (right) H10 vs.\ H10-R. Both start from identical injected counts, but random errors are flagged and removed faster, so the matched-random datasets reach a lower post-correction error rate.}
\label{fig:svr_residual}
\end{figure}

Figure~\ref{fig:svr_residual} contrasts residual error per iteration for structured vs.\ matched-random noise after correction, at each severity. Although both start from identical injected counts, random errors---inconsistent with the model's confident predictions---are flagged and removed faster~\cite{northcutt2021confident}, so the matched-random datasets reach lower residual error within a few iterations.

\subsection{Test mAP: Structured vs.\ Random}
\begin{figure}[t]
\centering
\begin{minipage}{0.48\linewidth}\centering\includegraphics[width=\linewidth]{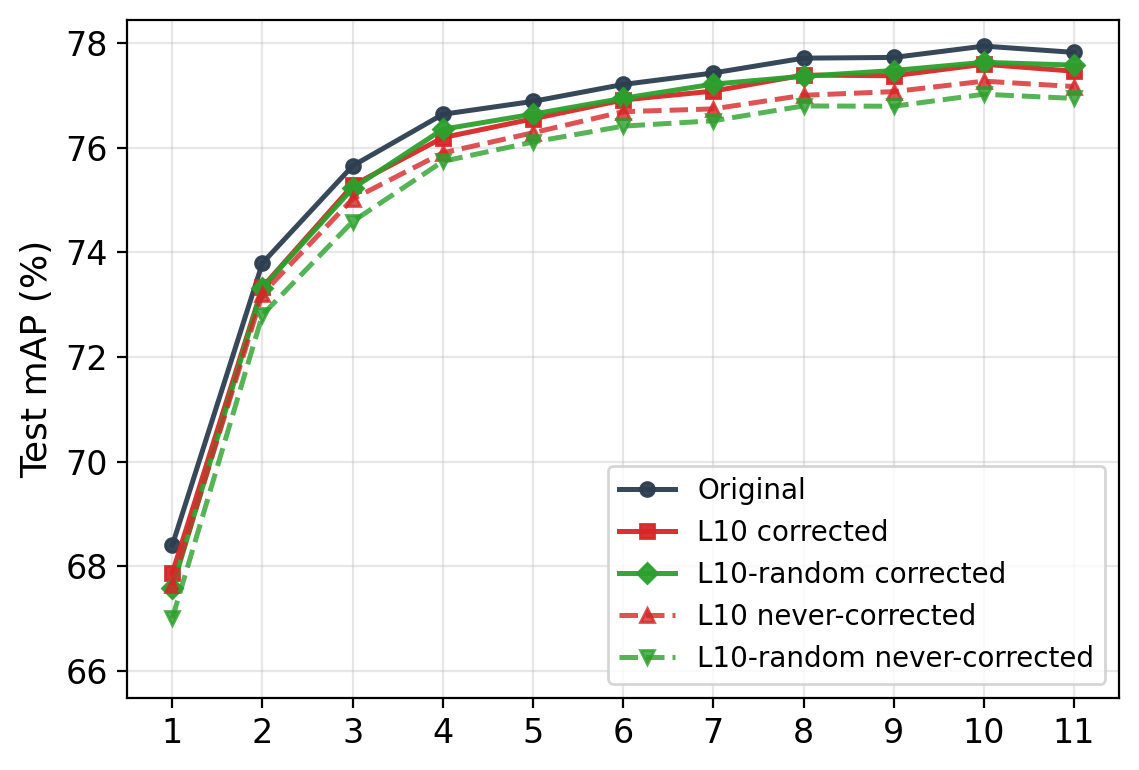}\\[0.1cm]\small{(a) ResNetRS-50, L10}\end{minipage}\hfill
\begin{minipage}{0.48\linewidth}\centering\includegraphics[width=\linewidth]{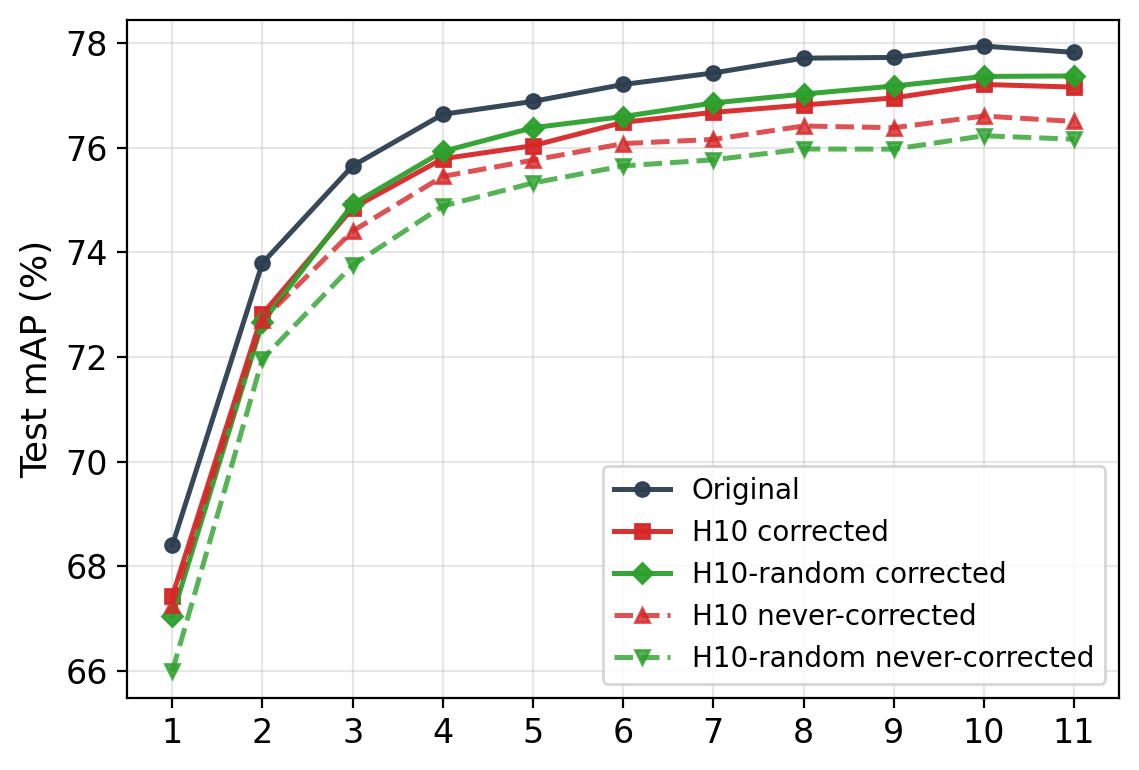}\\[0.1cm]\small{(b) ResNetRS-50, H10}\end{minipage}

\vspace{0.2cm}

\begin{minipage}{0.48\linewidth}\centering\includegraphics[width=\linewidth]{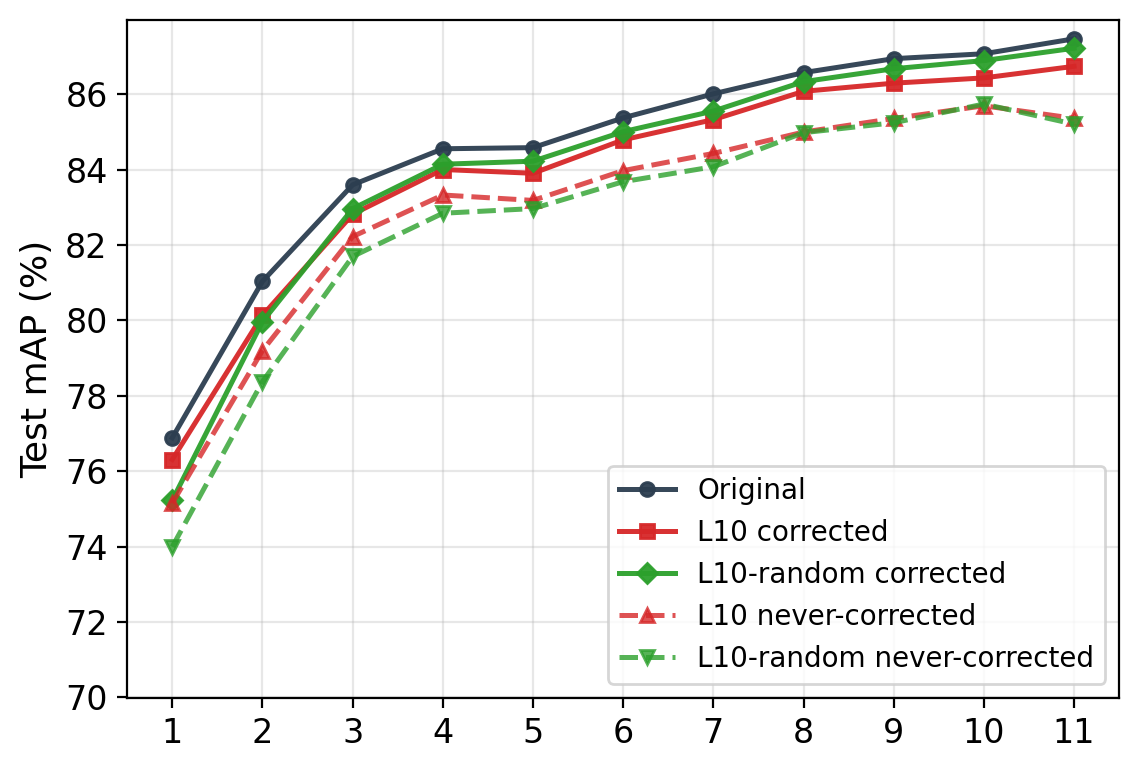}\\[0.1cm]\small{(c) ViT-Large, L10}\end{minipage}\hfill
\begin{minipage}{0.48\linewidth}\centering\includegraphics[width=\linewidth]{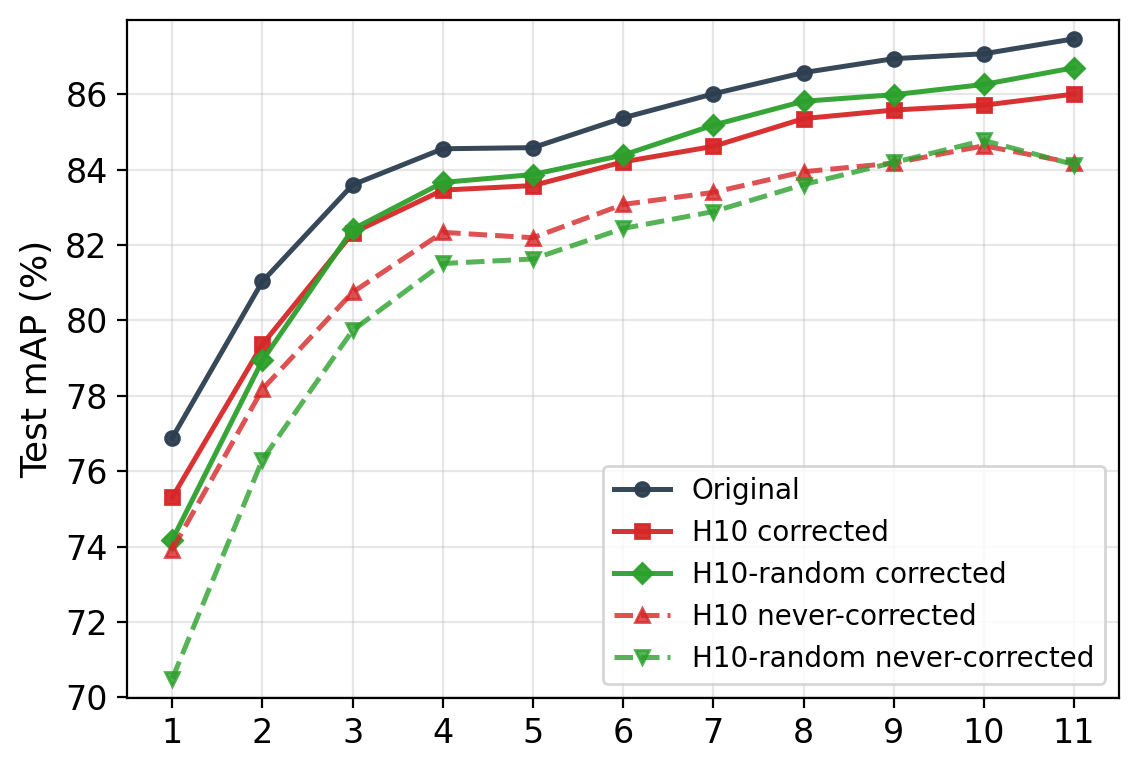}\\[0.1cm]\small{(d) ViT-Large, H10}\end{minipage}
\caption{Test mAP for structured (red) vs.\ matched-random (green) noise, per architecture (rows) at the two extreme severities L10/H10 (columns); corrected runs are solid, never-corrected dashed, and the clean Original is the black upper bound. Under correction, random noise is more disruptive early but is overtaken once removed; without correction the structured model leads for most of the schedule, confirming that structured errors are the harder-to-remove component.}
\label{fig:svr_map_corr}
\end{figure}

Figure~\ref{fig:svr_map_corr} shows test mAP across iterations for models trained on structured vs.\ matched-random data, for both architectures at the two extreme severities (L10, H10); M10 lies between the two and is omitted from the figure for readability. Corrected runs are solid, never-corrected dashed, and the clean Original is the black upper bound. Under correction, random noise is more disruptive in the first iterations but is overtaken once it is removed; without correction the structured model instead leads for most of the schedule, since its errors are the harder-to-flag component. The complete per-iteration mAP trajectories for all three severities and their matched-random counterparts---both architectures, corrected and never-corrected---are tabulated in Sec.~\ref{app:results} (Tables~\ref{tab:permap_resnet_corr}--\ref{tab:permap_vit_never}).

\subsection{No-Correction Baseline}
The never-corrected curves in Figure~\ref{fig:svr_map_corr} (dashed) give the worst-case reference in which errors accumulate without any correction. Structured noise dominates for most of the schedule, with random noise catching up in the later iterations as accumulated data averages out the independent random component~\cite{rolnick2018deeplearningrobustmassive}; the gap between the never-corrected baseline and its corrected version (dashed vs.\ solid) is largest for random noise, underscoring how much of the random component the review loop removes.

\clearpage

\section{Experimental Results: Complete Test mAP Tables}
\label{app:results}

\subsection{Downstream Training Details}
All downstream models use $224{\times}224$ input, binary cross-entropy loss, label smoothing~\cite{szegedy2015rethinkinginceptionarchitecturecomputer} of $0.1$, random horizontal flip and color jitter, and early stopping after 5 epochs without validation-mAP improvement. ViT-Large uses AdamW~\cite{loshchilov2019decoupledweightdecayregularization} ($\text{lr}{=}2\text{e-}5$, weight decay $1\text{e-}3$) with cosine annealing over 50 epochs; ResNetRS-50 uses SGDW~\cite{loshchilov2019decoupledweightdecayregularization} ($\text{lr}{=}0.075$, weight decay $1\text{e-}4$) with cosine annealing over 100 epochs. Each variant is trained on all 11 iterations of the 10\% first-iteration schedule, alongside the clean Original (upper bound) and matched-random (lower bound) corpora, with results averaged over 3 seeds.

\subsection{Test mAP Results Across All Variants}

\begin{figure}[t]
\centering
\begin{minipage}{0.48\linewidth}\centering\includegraphics[width=\linewidth]{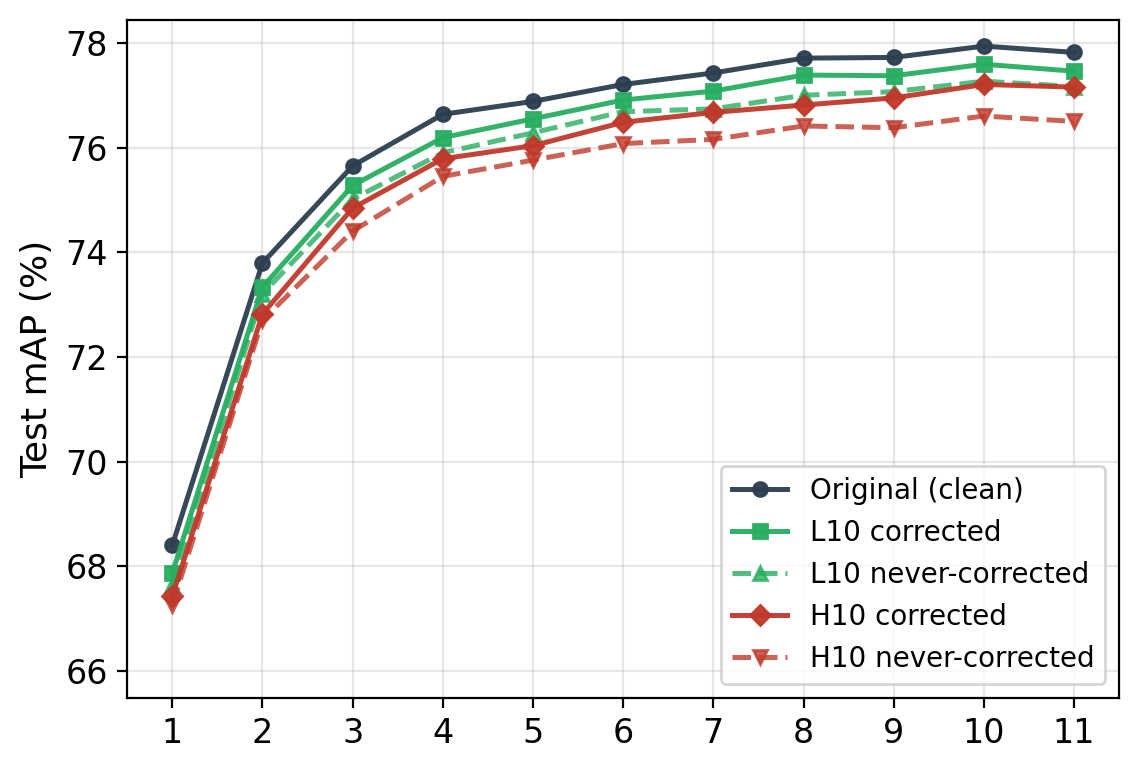}\\[0.1cm]\small{(a) ResNetRS-50}\end{minipage}\hfill
\begin{minipage}{0.48\linewidth}\centering\includegraphics[width=\linewidth]{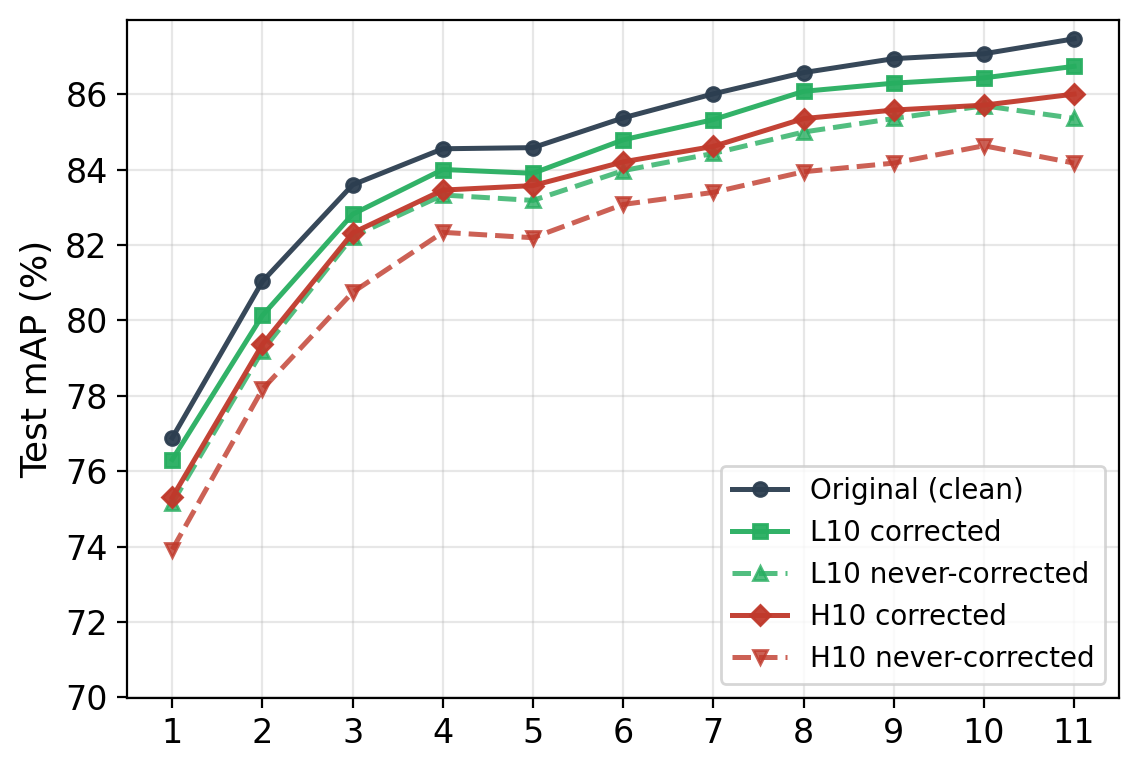}\\[0.1cm]\small{(b) ViT-Large}\end{minipage}
\caption{Downstream test mAP across the 11 iterations for both architectures. Each panel shows the clean Original upper bound (black) and the two extreme severities L10 (green) and H10 (red), with corrected runs solid and never-corrected runs dashed. Correction recovers most of the label-noise gap at every iteration, and the gap it closes widens with severity; M10 falls between the two shown levels (Table~\ref{tab:results_absolute}) and is omitted for clarity.}
\label{fig:map_results}
\end{figure}

Tables~\ref{tab:results_absolute} and~\ref{tab:results_deltas} report the final-iteration mAP for every variant, while Figure~\ref{fig:map_results} plots the full per-iteration trajectories for the two extreme severities of each architecture.

\begin{table}[H]
\centering
\small
\caption{Downstream test mAP (\%) at the final iteration (iter 11), mean $\pm$ std over 3 seeds. `Corrected' applies the confident-learning correction loop; `Never-corr.'\ leaves the noisy labels untouched.}
\label{tab:results_absolute}
\begin{tabular}{ll cc}
\toprule
Arch. & Variant & Corrected & Never-corr. \\
\midrule
ResNet-RS50 & Original & 77.82 $\pm$ 0.02 & -- \\
 & L10 & 77.46 $\pm$ 0.08 & 77.17 $\pm$ 0.04 \\
 & M10 & 77.42 $\pm$ 0.03 & 76.87 $\pm$ 0.05 \\
 & H10 & 77.16 $\pm$ 0.05 & 76.50 $\pm$ 0.09 \\
 & L10-random & 77.58 $\pm$ 0.02 & 76.94 $\pm$ 0.06 \\
 & M10-random & 77.44 $\pm$ 0.01 & 76.60 $\pm$ 0.05 \\
 & H10-random & 77.37 $\pm$ 0.07 & 76.16 $\pm$ 0.04 \\
\midrule
ViT-Large & Original & 87.47 $\pm$ 0.51 & -- \\
 & L10 & 86.74 $\pm$ 0.70 & 85.36 $\pm$ 0.52 \\
 & M10 & 86.45 $\pm$ 0.62 & 84.75 $\pm$ 0.39 \\
 & H10 & 86.00 $\pm$ 0.63 & 84.17 $\pm$ 0.35 \\
 & L10-random & 87.22 $\pm$ 0.66 & 85.20 $\pm$ 0.66 \\
 & M10-random & 86.93 $\pm$ 0.65 & 84.76 $\pm$ 0.63 \\
 & H10-random & 86.70 $\pm$ 0.84 & 84.13 $\pm$ 0.81 \\
\bottomrule
\end{tabular}
\end{table}

\begin{table}[H]
\centering
\small
\caption{Paired differences (\%) at the final iteration, mean $\pm$ std over 3 seeds (computed per seed, then averaged). $\Delta_{\text{deg}}=$ Original$-$variant (label-noise cost); $\Delta_{\text{s$-$r}}=$ structured$-$random counterpart; $\Delta_{\text{corr}}=$ corrected$-$never-corrected (correction gain). Sign column: seeds agreeing in sign.}
\label{tab:results_deltas}
\begin{tabular}{ll ccc}
\toprule
Arch. & Var. & $\Delta_{\text{deg}}$ (corr.) & $\Delta_{\text{s$-$r}}$ (corr.) & $\Delta_{\text{corr}}$ \\
\midrule
ResNet-RS50 & L10 & 0.36 $\pm$ 0.06 (3/3) & -0.12 $\pm$ 0.07 (3/3) & 0.29 $\pm$ 0.12 (3/3) \\
 & M10 & 0.40 $\pm$ 0.02 (3/3) & -0.01 $\pm$ 0.04 (2/3) & 0.56 $\pm$ 0.04 (3/3) \\
 & H10 & 0.66 $\pm$ 0.03 (3/3) & -0.21 $\pm$ 0.05 (3/3) & 0.66 $\pm$ 0.05 (3/3) \\
 & L10-random & 0.24 $\pm$ 0.03 (3/3) & -- & 0.64 $\pm$ 0.08 (3/3) \\
 & M10-random & 0.39 $\pm$ 0.03 (3/3) & -- & 0.84 $\pm$ 0.06 (3/3) \\
 & H10-random & 0.45 $\pm$ 0.06 (3/3) & -- & 1.21 $\pm$ 0.10 (3/3) \\
\midrule
ViT-Large & L10 & 0.73 $\pm$ 0.20 (3/3) & -0.48 $\pm$ 0.22 (3/3) & 1.38 $\pm$ 1.22 (3/3) \\
 & M10 & 1.01 $\pm$ 0.18 (3/3) & -0.48 $\pm$ 0.36 (3/3) & 1.71 $\pm$ 1.00 (3/3) \\
 & H10 & 1.47 $\pm$ 0.24 (3/3) & -0.70 $\pm$ 0.24 (3/3) & 1.83 $\pm$ 0.97 (3/3) \\
 & L10-random & 0.25 $\pm$ 0.20 (3/3) & -- & 2.01 $\pm$ 1.21 (3/3) \\
 & M10-random & 0.54 $\pm$ 0.23 (3/3) & -- & 2.17 $\pm$ 1.08 (3/3) \\
 & H10-random & 0.77 $\pm$ 0.36 (3/3) & -- & 2.57 $\pm$ 1.64 (3/3) \\
\bottomrule
\end{tabular}
\end{table}

\subsection{Per-Iteration Test mAP Trajectories}

Tables~\ref{tab:permap_resnet_corr}--\ref{tab:permap_vit_never} give the complete per-iteration test mAP for every variant---both architectures, all three severities, and their matched-random counterparts (\hbox{-R})---under both the correction loop and the never-corrected baseline. These are the full numeric trajectories summarized by the curves in Figures~\ref{fig:map_results} and~\ref{fig:svr_map_corr}.

\begin{table}[H]
\centering
\caption{ResNetRS-50 per-iteration test mAP (\%), corrected (mean over 3 seeds).}
\label{tab:permap_resnet_corr}
\footnotesize\setlength{\tabcolsep}{4pt}%
\begin{tabular}{@{}lccccccccccc@{}}
\toprule
& \multicolumn{11}{c}{\textbf{Iteration}} \\
\cmidrule(l){2-12}
\textbf{Variant} & \textbf{1} & \textbf{2} & \textbf{3} & \textbf{4} & \textbf{5} & \textbf{6} & \textbf{7} & \textbf{8} & \textbf{9} & \textbf{10} & \textbf{11} \\
\midrule
Original & 68.40 & 73.80 & 75.65 & 76.64 & 76.89 & 77.21 & 77.43 & 77.71 & 77.73 & 77.94 & 77.82 \\
L10 & 67.87 & 73.34 & 75.28 & 76.19 & 76.55 & 76.91 & 77.08 & 77.39 & 77.38 & 77.60 & 77.46 \\
M10 & 67.71 & 73.14 & 75.08 & 76.06 & 76.37 & 76.79 & 76.94 & 77.20 & 77.19 & 77.47 & 77.42 \\
H10 & 67.43 & 72.82 & 74.85 & 75.79 & 76.04 & 76.49 & 76.68 & 76.82 & 76.95 & 77.21 & 77.16 \\
L10-R & 67.58 & 73.33 & 75.22 & 76.35 & 76.64 & 76.95 & 77.22 & 77.37 & 77.48 & 77.63 & 77.58 \\
M10-R & 67.41 & 73.10 & 75.11 & 76.08 & 76.50 & 76.83 & 77.07 & 77.29 & 77.32 & 77.58 & 77.44 \\
H10-R & 67.05 & 72.66 & 74.92 & 75.93 & 76.38 & 76.60 & 76.86 & 77.03 & 77.18 & 77.36 & 77.37 \\
\bottomrule
\end{tabular}
\end{table}

\begin{table}[H]
\centering
\caption{ResNetRS-50 per-iteration test mAP (\%), never-corrected (mean over 3 seeds).}
\label{tab:permap_resnet_never}
\footnotesize\setlength{\tabcolsep}{4pt}%
\begin{tabular}{@{}lccccccccccc@{}}
\toprule
& \multicolumn{11}{c}{\textbf{Iteration}} \\
\cmidrule(l){2-12}
\textbf{Variant} & \textbf{1} & \textbf{2} & \textbf{3} & \textbf{4} & \textbf{5} & \textbf{6} & \textbf{7} & \textbf{8} & \textbf{9} & \textbf{10} & \textbf{11} \\
\midrule
L10 & 67.64 & 73.21 & 75.02 & 75.90 & 76.29 & 76.69 & 76.74 & 77.00 & 77.07 & 77.27 & 77.17 \\
M10 & 67.52 & 72.86 & 74.74 & 75.64 & 76.09 & 76.44 & 76.52 & 76.73 & 76.76 & 76.91 & 76.87 \\
H10 & 67.26 & 72.70 & 74.41 & 75.45 & 75.76 & 76.08 & 76.16 & 76.42 & 76.38 & 76.61 & 76.50 \\
L10-R & 67.00 & 72.81 & 74.59 & 75.74 & 76.11 & 76.41 & 76.52 & 76.80 & 76.79 & 77.02 & 76.94 \\
M10-R & 66.69 & 72.47 & 74.29 & 75.42 & 75.82 & 76.13 & 76.25 & 76.46 & 76.44 & 76.74 & 76.60 \\
H10-R & 65.99 & 71.96 & 73.76 & 74.89 & 75.33 & 75.65 & 75.77 & 75.98 & 75.97 & 76.23 & 76.16 \\
\bottomrule
\end{tabular}
\end{table}

\begin{table}[H]
\centering
\caption{ViT-Large per-iteration test mAP (\%), corrected (mean over 3 seeds).}
\label{tab:permap_vit_corr}
\footnotesize\setlength{\tabcolsep}{4pt}%
\begin{tabular}{@{}lccccccccccc@{}}
\toprule
& \multicolumn{11}{c}{\textbf{Iteration}} \\
\cmidrule(l){2-12}
\textbf{Variant} & \textbf{1} & \textbf{2} & \textbf{3} & \textbf{4} & \textbf{5} & \textbf{6} & \textbf{7} & \textbf{8} & \textbf{9} & \textbf{10} & \textbf{11} \\
\midrule
Original & 76.88 & 81.03 & 83.59 & 84.55 & 84.58 & 85.37 & 86.01 & 86.57 & 86.94 & 87.07 & 87.47 \\
L10 & 76.31 & 80.13 & 82.81 & 84.00 & 83.90 & 84.79 & 85.32 & 86.07 & 86.29 & 86.43 & 86.74 \\
M10 & 75.84 & 79.68 & 82.65 & 83.71 & 83.85 & 84.52 & 85.17 & 85.75 & 86.05 & 86.14 & 86.45 \\
H10 & 75.30 & 79.36 & 82.32 & 83.45 & 83.57 & 84.20 & 84.61 & 85.35 & 85.58 & 85.71 & 86.00 \\
L10-R & 75.23 & 79.96 & 82.96 & 84.14 & 84.22 & 85.00 & 85.55 & 86.33 & 86.67 & 86.89 & 87.22 \\
M10-R & 74.95 & 79.53 & 82.74 & 83.95 & 83.99 & 84.71 & 85.39 & 86.16 & 86.51 & 86.73 & 86.93 \\
H10-R & 74.18 & 78.94 & 82.41 & 83.66 & 83.87 & 84.38 & 85.18 & 85.81 & 85.98 & 86.26 & 86.70 \\
\bottomrule
\end{tabular}
\end{table}

\begin{table}[H]
\centering
\caption{ViT-Large per-iteration test mAP (\%), never-corrected (mean over 3 seeds).}
\label{tab:permap_vit_never}
\footnotesize\setlength{\tabcolsep}{4pt}%
\begin{tabular}{@{}lccccccccccc@{}}
\toprule
& \multicolumn{11}{c}{\textbf{Iteration}} \\
\cmidrule(l){2-12}
\textbf{Variant} & \textbf{1} & \textbf{2} & \textbf{3} & \textbf{4} & \textbf{5} & \textbf{6} & \textbf{7} & \textbf{8} & \textbf{9} & \textbf{10} & \textbf{11} \\
\midrule
L10 & 75.15 & 79.20 & 82.22 & 83.32 & 83.18 & 83.97 & 84.43 & 84.99 & 85.35 & 85.69 & 85.36 \\
M10 & 74.52 & 78.53 & 81.43 & 82.83 & 82.94 & 83.65 & 83.87 & 84.58 & 84.77 & 85.42 & 84.75 \\
H10 & 73.92 & 78.17 & 80.74 & 82.33 & 82.19 & 83.07 & 83.39 & 83.94 & 84.17 & 84.63 & 84.17 \\
L10-R & 73.99 & 78.37 & 81.69 & 82.84 & 82.96 & 83.68 & 84.07 & 84.98 & 85.24 & 85.74 & 85.20 \\
M10-R & 72.39 & 77.56 & 80.66 & 82.16 & 82.26 & 83.04 & 83.52 & 84.42 & 84.66 & 85.32 & 84.76 \\
H10-R & 70.49 & 76.31 & 79.73 & 81.51 & 81.63 & 82.44 & 82.88 & 83.60 & 84.19 & 84.77 & 84.13 \\
\bottomrule
\end{tabular}
\end{table}

\subsection{Cross-Variant Performance Comparison}

\textbf{Architecture robustness.} At matched noise, ViT-Large attains higher absolute mAP than ResNetRS-50 but degrades more in relative terms (Table~\ref{tab:results_absolute}): its final-iteration $\Delta_{\text{deg}}$ grows from $0.73$ (L10) to $1.47$ (H10), versus $0.36$ to $0.66$ for ResNetRS-50 (Table~\ref{tab:results_deltas}).

\textbf{Noise impact.} Degradation scales monotonically with severity for both architectures, and the correction loop recovers a large share of it: the correction gain $\Delta_{\text{corr}}$ exceeds the residual degradation for every variant, and is consistently larger for the matched-random variants than for their structured counterparts, confirming that structured errors are the harder-to-remove component. All paired differences agree in sign across the three seeds.

\end{document}